\documentclass[10pt,letterpaper]{article}
\usepackage[letterpaper,hmargin=0.78in,top=0.9in,bottom=0.91in,
            headheight=14pt,headsep=17pt,footskip=28pt]{geometry}
\usepackage[T1]{fontenc}
\usepackage{amsmath,amsthm}
\usepackage{times,newtxmath}
\usepackage{microtype}
\usepackage{graphicx,booktabs,array,tabularx,placeins}
\usepackage{caption}
\usepackage{enumitem}
\usepackage{fancyhdr}
\usepackage{titlesec}
\titleformat{\section}{\large\bfseries\raggedright}{\thesection}{.7em}{}
\titleformat{\subsection}{\normalsize\bfseries\raggedright}{\thesubsection}{.65em}{}
\titlespacing*{\section}{0pt}{13pt plus 2pt minus 2pt}{6pt}
\titlespacing*{\subsection}{0pt}{10pt plus 1pt minus 1pt}{5pt}
\usepackage{xcolor}
\usepackage[authoryear,round]{natbib}
\usepackage{hyperref}
\usepackage{bookmark}
\definecolor{linkblue}{HTML}{1B4D78}
\hypersetup{
  pdftitle={Safe but Not Certified: The Calibration Cost of a Risk-Controlled Stopping Policy},
  pdfauthor={Yuexin Wu and Vasile Rus},
  pdfsubject={Calibration of risk-controlled stopping policies},
  pdfkeywords={risk control, sequential testing, selective prediction, stopping policies},
  colorlinks=true,linkcolor=linkblue,citecolor=linkblue,urlcolor=linkblue,
  bookmarksnumbered=true,bookmarksopen=false,pdfdisplaydoctitle=true
}
\setlist{topsep=4pt,itemsep=3pt,parsep=0pt,leftmargin=1.7em}
\theoremstyle{plain}
\newtheorem{theorem}{Theorem}[section]
\newtheorem{proposition}[theorem]{Proposition}
\newtheorem{lemma}[theorem]{Lemma}
\newtheorem{corollary}[theorem]{Corollary}
\theoremstyle{definition}

\theoremstyle{remark}
\newtheorem{remark}[theorem]{Remark}

\newcommand{\Ex}{\mathbb{E}}          
\newcommand{\kl}{\mathrm{kl}}         
\newcommand{\KL}{\mathrm{KL}}         
\newcommand{\nullset}{\mathcal{N}}    

\newenvironment{thmparts}
  {\begin{enumerate}%
   \setlength{\itemsep}{2pt}\setlength{\parsep}{2pt}}
  {\end{enumerate}}

\title{Safe but Not Certified:\\[4pt]
  {\fontsize{17.5}{21}\selectfont The Calibration Cost of a Risk-Controlled Stopping Policy}}
\author{%
  \begin{tabular}{@{}c@{\hspace{3.5em}}c@{}}
    Yuexin Wu & Vasile Rus \\[1pt]
    {\normalsize\href{mailto:ywu10@memphis.edu}{\textsf{ywu10@memphis.edu}}} &
    {\normalsize\href{mailto:vrus@memphis.edu}{\textsf{vrus@memphis.edu}}}
  \end{tabular}%
}
\date{}
\makeatletter
\renewcommand{\maketitle}{%
  \thispagestyle{plain}%
  \begingroup\centering
    {\fontsize{23}{26}\selectfont\bfseries \@title\par}%
    \vspace{11pt}%
    {\fontsize{12.5}{15}\selectfont\@author\par}%
    \vspace{9pt}%
  \endgroup
}
\makeatother
\renewenvironment{abstract}
  {\begin{list}{}{\setlength{\leftmargin}{1.65em}\setlength{\rightmargin}{1.65em}%
   \setlength{\topsep}{0pt}\setlength{\parsep}{0pt}}\item[]\fontsize{9.5}{11.5}\selectfont
   {\centering\bfseries\abstractname\par}\vspace{5pt}\noindent\ignorespaces}
  {\end{list}\vspace{4pt}}

\begin{document}
\twocolumn[{%
\begin{minipage}{\textwidth}
\maketitle
\begin{abstract}
A test that rarely certifies unsafe stopping policies can also fail to certify safe ones.
In a clinical replay with 367 cases, the same exact test certifies the cheapest safe deterministic rule with probability 0.10, another deterministic rule with 0.85, and a randomized policy with 0.86.
We derive the information $I$ per case against violations of the risk or coverage target.
For strictly safe policies with nondegenerate outcomes and $0<I<\infty$, the optimal mean time to almost-sure certification is asymptotic to $\log(1/\delta)/I$ as the false certification limit $\delta$ vanishes.
Across 40 clinical policies, Hoeffding--Bentkus tests needed a median of 1.43 times as many cases as the exact test for 90\% power.
For randomized policies, complete episodes reveal what every rule would have done. Near a binding constraint, information increases by a factor of about $1/(1-s)$ when rule selection accounts for a fraction $s$ of the variance in that constraint's score.
In the clinical replay, complete episodes reduced mean certification time from 406 to 375 cases under sequential betting, yet the exact outcome test was more powerful at 367 cases.
In a controlled example with known restrictions on joint outcomes, complete episodes achieved 97.2\% power at 150 cases, above the 94.6\% bound for every valid test seeing only the selected rule and its outcome.
\end{abstract}

\vspace{7pt}
\end{minipage}
}]
\thispagestyle{plain}
\clubpenalty=10000
\section{Introduction}\label{sec:intro}

A model cascade can answer now or run another model \citep{schuster2022calm,jazbec2024fast}. A selective classifier can abstain \citep{geifman2017}, and a clinical agent can diagnose, order another test, or defer to a clinician \citep{hager2024,baniharouni2026}. We call the rule that makes these decisions a \emph{stopping policy}. Its coverage $C$ is the fraction of cases it answers. Its selective risk $R$ is the fraction of its answers that are wrong. We call a policy safe if $R\le\alpha$ and $C\ge\gamma$.

\begin{figure*}[!t]
\centering
\includegraphics[width=\linewidth]{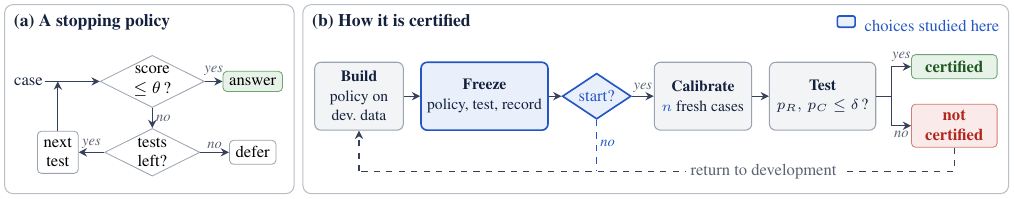}
\caption{(a) A stopping policy answers when the estimated error probability is at most $\theta$. Otherwise it orders another test or defers if it has already run $h$ tests. (b) In a single-look design, the policy, test and record are fixed before calibration. Both risk and coverage must pass on $n$ fresh cases \citep{wu2026cros}. Blue highlights the choices we study, including whether to start calibration (Remark~\ref{main:dev}). After a failed test, reusing the cases to test a revised policy requires accounting for the additional test.}
\label{fig:background}
\end{figure*}

How can we certify a policy before deployment? Following Learn then Test \citep{angelopoulos2025ltt} and CROS \citep{wu2026cros}, we select a policy on development data, freeze it, and test it on fresh calibration cases (Figure~\ref{fig:background}). A valid test certifies an unsafe policy with probability at most $\delta$. A safe policy, however, may still fail to pass.

\begin{figure}[!t]
\centering
\includegraphics[width=\columnwidth]{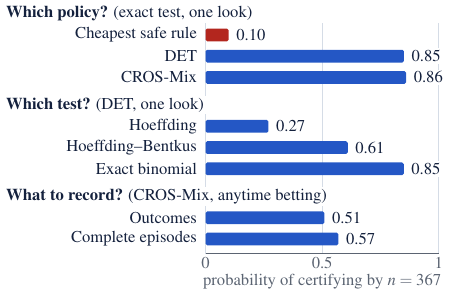}
\caption{Certification by case 367 on the same clinical population (P1834, $\delta=0.05$). Each panel changes one choice. The first two give exact one-look powers. The last uses continuous monitoring (SE 0.011). The cheapest safe rule is the population optimum among 130 deterministic policies (Section~\ref{sec:experiments}).}
\label{fig:range}
\end{figure}

At 367 cases, switching from the cheapest safe rule to DET raises exact power from 0.10 to 0.85 (Figure~\ref{fig:range}). Using Hoeffding--Bentkus $p$-values for DET lowers it to 0.61. CROS-Mix draws one rule per case. Under sequential betting, recording all rules' outcomes raises its chance of certification by case 367 from 0.51 to 0.57.

CROS recommends simulating joint power before calibration \citep[pp.~23--24]{wu2026cros}. When all rules follow the same sequence of tests, one complete case lets us replay each rule. CROS averages these outcomes for descriptive comparisons, but its binomial test uses only the rule drawn. Can the same averages be used to issue a valid certificate? More generally, what is the best performance any test can achieve with each kind of record?

We measure the information $I$ in one recorded case by the infimum of the KL divergence from its true law to its law under any allowed unsafe distribution. Suppose we record only whether the policy answered and whether it was wrong. Allowing all laws on these outcomes gives
\[
 I_{\min}=\min\{C\,\kl(R\|\alpha),\kl(C\|\gamma)\},
\]
where $\kl$ denotes binary relative entropy. For $0<R<\alpha$, $\gamma<C<1$ and $0<I<\infty$, a betting test certifies almost surely with mean time
\begin{equation}\label{eq:ledger}
\Ex_P[N]\;\sim\;\frac{\log(1/\delta)}{I}
\qquad(\delta\to0),
\end{equation}
which is optimal among valid procedures that certify almost surely. At fixed $n$, power $1-\beta>\delta$ requires $nI\ge\kl(1-\beta\|\delta)$. The policy, the record and the allowed unsafe laws determine $I$. The test determines how efficiently it uses that information (Table~\ref{tab:decisions}).

\begin{table*}[!t]
\caption{Planning a certification study. Examples use the clinical replay at $(\alpha,\gamma,\delta)=(0.25,0.70,0.05)$ (Section~\ref{sec:experiments}). We write $L=\log(1/\delta)$ and $n_{90}$ for the first sample size at which one-look power reaches 90\%.}
\label{tab:decisions}
\centering\small
\setlength{\tabcolsep}{4.5pt}
\renewcommand{\arraystretch}{1.14}
\begin{tabularx}{\linewidth}{@{}
  >{\raggedright\arraybackslash}p{.125\linewidth}
  >{\raggedright\arraybackslash}p{.19\linewidth}
  >{\raggedright\arraybackslash}X
  >{\raggedright\arraybackslash}p{.30\linewidth}@{}}
\toprule
Question & Starting point & What the analysis adds & Clinical example\\
\midrule
How many cases?
 & Simulate power under assumed risks and coverages \citep{wu2026cros}.
 & Under almost-sure certification, $L/I_{\min}$ is the optimal mean to first order for an interior deterministic policy. We also bound fixed-$n$ power (Theorem~\ref{main:single}).
 & For DET, $L/I_{\min}=297$. The exact test has $n_{90}=431$.\\
\addlinespace[4pt]
Which policy?
 & Choose the cheapest policy meeting preset margins.
 & If a binding constraint can be violated, power is at most $\delta$. We use $n$ to set design margins and decide when to start (Corollary~\ref{main:design}, Remark~\ref{main:dev}).
 & At $n=367$ on P1834, the exact test has power 0.10 for the cheapest safe rule and 0.85 for DET.\\
\addlinespace[4pt]
Which test?
 & Hoeffding--Bentkus $p$-values for a bounded loss.
 & For an interior policy the exact test needs fewer cases to verify risk to first order (Proposition~\ref{main:hb}).
 & For DET, $n_{90}$ is 431 with the exact test, 658 with Hoeffding--Bentkus and 986 with Hoeffding.\\
\addlinespace[4pt]
What to record?
 & The outcome of the rule that was selected.
 & We give rates and lower bounds by record type and quantify the gain from averaging over random rule choices (Theorem~\ref{main:rand}, Propositions~\ref{main:outcomes} and~\ref{main:share}).
 & With anytime betting, complete episodes reduce the mean for CROS-Mix from 406 to 375 cases.\\
\bottomrule
\end{tabularx}
\end{table*}

On finite observation spaces, general theory already identifies the optimal rate with a KL infimum and proves attainability \citep[Theorems~4.5 and~5.7]{degenne2026rates}. We calculate this rate for joint risk and coverage and show how to use it in four decisions.
\begin{itemize}
\setlength{\itemsep}{1pt}
\setlength{\topsep}{2pt}
\item For ordinary logs we derive the two terms in $I_{\min}$, give a test using only answer and error counts, and distinguish mean stopping time from power at a fixed budget (Section~\ref{sec:rate}).
\item We derive necessary safety margins for a given budget and quantify how development sample size affects the decision to start calibration (Section~\ref{sec:policy}).
\item We show why generic Hoeffding--Bentkus calibration requires more cases to test risk, even with the same records (Section~\ref{sec:test}).
\item For randomized policies we give tests for each record, characterize strict improvements, and relate their size to the variance due to random rule selection. At a fixed budget we exhibit a complete-record test that exceeds the power bound for every test observing only the selected rule and its outcome (Section~\ref{sec:data}).
\end{itemize}

\clubpenalty=6000
\section{Setup}\label{sec:setup}

An \emph{episode} $Z=(X_0,Y,O_1,\dots,O_H)$ consists of one case's input, reference label and potential results of $H$ tests. Cases are i.i.d.\ from an unknown distribution $P$.
The fixed prediction system (\emph{backbone}) takes the history $S_t$ after $t$ tests, returns an answer $\hat Y_t$, and chooses the next test.
A \emph{policy} uses $S_t$ to answer, continue, or defer. In a cascade each test runs the next model.
The \emph{common path} assumption means stopping never changes the next test, so a complete $Z$ lets us replay any such stopping rule.
A randomized policy uses a fresh draw from a known distribution on each case, independent of the episodes. In a finite \emph{mixture} it selects one deterministic \emph{rule} $\pi_k$ with probability $w_k$ for $k=1,\ldots,K$.
Write $D=1$ for an answer and $W=1$ for a wrong answer. Deferral sets $D=W=0$. The cost $G\in[0,B]$ includes any deferral penalty.
Across cases, coverage, selective risk and mean cost are
\begin{equation*}
C=P(D{=}1),\quad R=P(W{=}1\mid D{=}1),\quad \mathrm{cost}=\Ex[G].
\end{equation*}
For targets $\alpha,\gamma\in(0,1)$, a policy is \emph{safe} if $R\le\alpha$ and $C\ge\gamma$. At $C=0$ the policy is unsafe and $R$ is undefined. A \emph{frozen} policy is fixed before calibration.

A certification procedure observes the specified record of each calibration case, stops at a stopping time $\tau$ and outputs $\psi\in\{0,1\}$. The decision $\psi=1$ certifies the policy. A fixed-sample procedure has $\tau=n$.
It is \emph{$\delta$-valid} if $Q(\tau<\infty,\ \psi=1)\le\delta$ for every allowed distribution $Q$ under which the policy is unsafe.
Its \emph{power} is the probability that it certifies under the true $P$. Nothing is assumed about the backbone or about any score.

An \emph{outcome log} records $(D,W)$ for the selected rule. An \emph{ID log} also records which rule $k$ was selected. A \emph{complete episode} $Z$, logged by running every test on the common path, gives every rule's answer and error indicators $D_k(Z),W_k(Z)$. Their per-case weighted averages are $\bar D(Z)=\sum_k w_kD_k(Z)$ and $\bar W(Z)=\sum_k w_kW_k(Z)$. For example, if one of two equally likely rules answers correctly and the other defers, the realized outcome is $(1,0)$ or $(0,0)$. The same episode always gives $(\bar D,\bar W)=(1/2,0)$. Averaging removes the randomness of rule selection while preserving $C=\Ex\bar D$ and $CR=\Ex\bar W$.

Let $L=\log(1/\delta)$, let $\kl(p\|q)$ be the divergence between Bernoulli laws with means $p$ and $q$, and let
\begin{gather*}
I_R=C\,\kl(R\|\alpha),\qquad I_C=\kl(C\|\gamma),\\
I_{\min}=\min\{I_R,I_C\}.
\end{gather*}
The unrestricted model allows every law of the three outcomes (correct, wrong, deferred). Only answered cases contribute to $I_R$.
We call $P$ \emph{interior} if $0<R<\alpha$ and $\gamma<C<1$.

\section{How Many Cases Does Certification Require?}\label{sec:rate}

For one decision at a fixed $n$, the \emph{exact test} counts the $M$ answered cases and the $E$ errors among them, and certifies when both binomial tails
\begin{equation*}
p_R=\Pr[\mathrm{Bin}(M,\alpha)\le E],\quad
p_C=\Pr[\mathrm{Bin}(n,\gamma)\ge M]
\end{equation*}
are at most $\delta$, with $p_R=1$ if $M=0$ (Lemma~\ref{lem:exact}, \citealp{wu2026cros}).
Repeatedly checking these $p$-values at level $\delta$ need not preserve validity. For continuous monitoring we use a \emph{betting test}. Each of two processes starts at one and multiplies by a factor on every new case, giving
\begin{gather*}
M^R_n=\prod_{i\le n}\bigl(1+\lambda(\alpha D_i-W_i)\bigr),\\
M^C_n=\prod_{i\le n}\bigl(1+\mu(D_i-\gamma)\bigr),
\end{gather*}
with bets $\lambda\in[0,1/(1-\alpha))$ and $\mu\in[0,1/\gamma)$, or mixtures over such bets.
The risk factor is one on a deferral. It increases the wealth for a correct answer and decreases it for an error when $\lambda>0$. The coverage factor rewards any answer when $\mu>0$.

Let $N_R,N_C$ be the first times $M^R,M^C$ reach $1/\delta$. We certify at $N=\max\{N_R,N_C\}$. Each side needs to cross once, even if its wealth later falls below the threshold.
If $R\ge\alpha$, then $M^R$ is a nonnegative supermartingale, and if $C\le\gamma$, so is $M^C$.
By Ville's inequality (Lemma~\ref{lem:ville}, \citealp{ville1939}), the relevant wealth ever reaches $1/\delta$ with probability at most $\delta$, and certification requires that crossing. This intersection--union test needs no correction for the two constraints \citep{berger1982}.
The Kelly bets $\lambda^\ast=(\alpha-R)/(\alpha(1-\alpha))$ and $\mu^\ast=(C-\gamma)/(\gamma(1-\gamma))$ make the two log-wealths grow at rates exactly $I_R$ and $I_C$.

\begin{theorem}[One rate]\label{main:single}
Fix $\alpha,\gamma,\delta\in(0,1)$ and let $P$ be interior.
\begin{thmparts}
\item All the fixed bets and mixtures above are $\delta$-valid.
\item With Kelly bets, $\Ex_P[N]\le(1+\eta)L/I_{\min}+c_\eta$ for every $\eta>0$, where $c_\eta$ depends on $\eta$ and $P$ but not on $\delta$.
\item Let the policy be deterministic and $0\le\beta<1-\delta$. Every $\delta$-valid procedure that certifies with probability at least $1-\beta$ under $P$ satisfies $\Ex_P[\tau]\ge\kl(1-\beta\|\delta)/I_{\min}$. Hence a procedure that certifies $P$ almost surely needs $\Ex_P[\tau]\ge L/I_{\min}$, and power $1-\beta$ at a fixed $n$ requires $nI_{\min}\ge\kl(1-\beta\|\delta)$.
\item With fixed positive weights on countable dense sets of admissible bets, $\Ex_P[N]/L\to 1/I_{\min}$ as $\delta\to 0$, without knowledge of $R$ or $C$.
\end{thmparts}
\end{theorem}

For a deterministic policy we compare $P$ with two unsafe laws. Raising risk just above $\alpha$ at fixed coverage costs $I_R$ in the limit. Only answered cases contribute, giving the factor $C$. Lowering coverage just below $\gamma$ at fixed risk costs $I_C$. A valid test must distinguish $P$ from both laws, so the smaller divergence determines the lower bound \citep{kaufmann2016,agrawal2025stopping}. Theorem~\ref{thm:single} gives the constants.

Consider the deterministic clinical policy DET (Section~\ref{sec:experiments}). With $R=0.183$, $C=0.799$, $\alpha=0.25$ and $\gamma=0.70$, risk is the bottleneck, since $I_R=0.0101<I_C=0.0254$. At $\delta=0.05$, the first-order estimate is 297 cases. The Kelly test averages 318 but requires the true $R,C$. Averaging Kelly wealth uniformly over risks in $(0,\alpha)$ and coverages in $(\gamma,1)$ uses only counts and averages 404 cases (Table~\ref{tab:key}).

With one bottleneck, this mixture's excess over $L/I_{\min}$ is at most $(\log L)/(2I_{\min})+O(1)$. When $I_R=I_C$, the general bound is $O(\sqrt L)$ and even the oracle Kelly test incurs a term of that order (Theorem~\ref{thm:second}, Proposition~\ref{prop:ties}).

\begin{table*}[!t]
\caption{Three schedules for DET at $\delta=0.05$. One-look power is exact. The other two designs use separate replays. Their deadline powers both refer to 734 cases. The planned mean includes stops without a certificate at 734. The anytime mean allows monitoring until certification. Validity follows from Lemma~\ref{lem:exact}, Corollary~\ref{cor:looks} and Theorem~\ref{main:single}.}
\label{tab:test-budget}

\centering\small
\renewcommand{\arraystretch}{1.13}
\setlength{\tabcolsep}{6pt}
\begin{tabularx}{\linewidth}{@{}
  >{\raggedright\arraybackslash}p{.19\linewidth}
  >{\raggedright\arraybackslash}X
  >{\raggedright\arraybackslash}p{.36\linewidth}@{}}
\toprule
Budget & Test & DET\\
\midrule
One decision at $n$ & Exact test: certify if $\max(p_R,p_C)\le\delta$. & Power 0.85 at 367; $n_{90}=431$.\\
Planned looks & Exact test at looks $n_1<\dots<n_m$, at levels $\delta_i$ with $\sum_i\delta_i\le\delta$. & Looks at 367 and 734, each at $\delta/2$: power 0.975; 455 cases on average.\\
Anytime & Betting test: certify once each wealth has crossed $1/\delta$. & Mean 404 cases; 0.874 by case 734.\\
\bottomrule
\end{tabularx}

\end{table*}

The decision schedule determines what to compare (Table~\ref{tab:test-budget}). For one look, compare power at $n$ or the first $n$ attaining a target power. The exact test has first-order rate $I_{\min}$ (Corollary~\ref{cor:fixed}). With early stopping, compare the probability of certifying by a common deadline, or the mean time to certification if monitoring can continue until success. For DET, the planned test certifies by case 734 with probability 0.975, compared with 0.874 for anytime betting. For a fixed deadline, a shorter mean time under continued monitoring does not imply higher power.

\section{Which Policy: How Much Margin Is Needed?}\label{sec:policy}

Suppose we can mix deterministic rules with weights $w_k$. The cheapest safe mixture minimizes $\sum_kw_k\,\mathrm{cost}_k$ over the simplex subject to $\sum_kw_k C_k(R_k-\alpha)\le0$ and $\sum_kw_k C_k\ge\gamma$ \citep{wu2026cros}.
Suppose every cheapest rule is unsafe and no mixture of them is safe. At any safe optimum at least one constraint must bind. If both had slack, mixing in a little of a cheaper rule would preserve safety and lower cost. This puts cost minimization in tension with certification.

\begin{corollary}[Certifiable designs]\label{main:design}
Let $0<\beta<1-\delta$.
\begin{thmparts}
\item If some $\delta$-valid test of $n$ cases certifies a deterministic policy with probability at least $1-\beta$ under an interior $P$, then $I_{\min}\ge\kl(1-\beta\|\delta)/n$. For a randomized policy with complete episodes use $\bar I_{\min}$ from Section~\ref{sec:data}. A safe policy whose binding constraint can be violated is certified with probability at most $\delta$.
\item As the margins shrink, $I_R=\frac{C(\alpha-R)^2}{2\alpha(1-\alpha)}(1+o(1))$ and $I_C=\frac{(C-\gamma)^2}{2\gamma(1-\gamma)}(1+o(1))$. So $I_{\min}\ge I_0$ requires the margins $\alpha-R\gtrsim\sqrt{2\alpha(1-\alpha)I_0/C}$ and $C-\gamma\gtrsim\sqrt{2\gamma(1-\gamma)I_0}$.
\end{thmparts}
\end{corollary}

Corollary~\ref{cor:design} proves the boundary claim by approximating the safe law with unsafe ones. The expansions show that necessary margins scale as $1/\sqrt n$ for a fixed power target. CROS used margins of 0.05 on risk and 0.10 on coverage \citep{wu2026cros}. At $n=367$ and $C=0.78$, targeting $I_0=L/n$ gives about 0.06 on each side.

For planning, set a threshold $b=\kappa L/n$. To interpret $\kappa$, let $n_{90}$ be the first sample size reaching 90\% power. At $\delta=0.05$, part (a) requires $n_{90}I_{\min}/L\ge\kl(0.9\|\delta)/L\simeq0.79$ for deterministic policies at interior laws. For the exact test this ratio ranges from 1.41 to 1.71 across 40 clinical policies, including 1.45 for DET. We use $\kappa=1$ as a common selection benchmark. Crossing it does not guarantee 90\% power.

We estimate the rates on $S$ development cases before freezing the policy. Set $\hat I_R=\hat C\,\kl(\hat R\|\alpha)$ if $\hat C>0$ and $\hat R<\alpha$, and zero otherwise. Set $\hat I_C=\kl(\hat C\|\gamma)$ if $\hat C>\gamma$, and zero otherwise. This prevents a large violation from counting as evidence of safety.
The \emph{information rule} chooses the cheapest candidate with $\hat I_{\min}=\min\{\hat I_R,\hat I_C\}\ge\kappa L/n$. If none qualifies, calibration does not start.
A \emph{margin rule} chooses the cheapest candidate with $\hat R\le\alpha-m_R$ and $\hat C\ge\gamma+m_C$, for fixed margins $(m_R,m_C)$.

\begin{remark}[When to start calibrating]\label{main:dev}
Let $\delta_d$ be the tolerated probability of starting calibration for a candidate with $I_{\min}\le b$. For a fixed candidate, small margins and large $SI_k$, the standard error of $\sqrt{\hat I_k}$ is about $1/\sqrt{2S}$. For $0<\delta_d\le 1/2$, a simple rule starts calibration if both sides satisfy
\[
 \sqrt{\hat I_k}\ge\sqrt b+z_{\delta_d}/\sqrt{2S},
 \qquad z_u=\Phi^{-1}(1-u).
\]
At $\delta_d=1/2$ this reduces to $\hat I_{\min}\ge b$. The variance-corrected rule in Proposition~\ref{prop:ready}(b) controls the start probability asymptotically at fixed $P,b$. This simpler rule is an approximation.
\end{remark}

How large must $S$ be? For $\delta=0.05$ and $\kappa=1$, distinguishing $I_{\min}\le b$ from $I_{\min}\ge2b$ with both error probabilities at most 0.2 requires at least $1.62n$ cases to first order in the local setting of Proposition~\ref{prop:ready}(c). For the corrected rule at $\delta_d=0.2$, $S\approx2.76n$ gives an 80\% chance of passing one constraint at rate $2b$. If both rates equal $2b$, the chance of passing both is only 64\% in the local limit. Raising it to 80\% takes about $4.26n$. At $\alpha=0.25$, $\gamma=0.70$, $n=367$ and $S=1{,}013$, the exact start probability is 0.6805 (Appendix~\ref{app:policy}).

When searching $J'$ fixed candidates, a held-out development sample or a Bonferroni adjustment in Proposition~\ref{prop:ready} can control erroneous starts. With fresh calibration cases, selection preserves the false certification guarantee either way. We evaluate selection at five values of $S/n$ in Table~\ref{tab:dev}.

\section{Which Test Uses the Data Efficiently?}\label{sec:test}

The same answer and error counts can yield very different tests. For a binary loss, Learn then Test uses an exact binomial tail \citep[Section~3.2]{angelopoulos2025ltt}. CROS applies it among answered cases. An alternative is to encode selective risk as a bounded loss on every case,
\[
 \ell=W-\alpha D+\alpha\in\{0,\alpha,1\}.
\]
Correct answers contribute zero, errors contribute one, and deferrals contribute $\alpha$. For $C>0$, the mean $\bar\ell=(1-C)\alpha+CR$ is at most $\alpha$ exactly when $R\le\alpha$. We test coverage using $1-D$.

For bounded losses, the Hoeffding--Bentkus construction \citep{bates2021rcps} gives the following $p$-value when $\hat\ell<\alpha$ (and one otherwise).
\begin{equation*}
p^{\mathrm{HB}}=\min\bigl\{e^{-n\kl(\hat\ell\|\alpha)},\ e\,P\bigl(\mathrm{Bin}(n,\alpha)\le\lceil n\hat\ell\rceil\bigr)\bigr\}.
\end{equation*}
CALM uses this construction to calibrate early exits \citep[Section~4.2]{schuster2022calm}. We apply it to $\ell$ to ask how much generality costs when the loss distribution has a known form.

\begin{proposition}[The test]\label{main:hb}
Let the policy be deterministic and $P$ interior.
\begin{thmparts}
\item Betting on the loss loses nothing: $1-\lambda(\ell-\alpha)=1+\lambda(\alpha D-W)$, so the bets on $\ell$ are those of $M^R$, with growth rate up to $I_R$.
\item The Hoeffding--Bentkus test of the risk constraint needs $(1+o(1))\,L/\kl(\bar\ell\|\alpha)$ cases as $\delta\to0$ to reject with any fixed probability in $(0,1)$, and
\begin{equation*}
\kl(\bar\ell\,\|\,\alpha)\;<\;C\,\kl(R\,\|\,\alpha)\;=\;I_R .
\end{equation*}
\item On the coverage side the Hoeffding--Bentkus test has rate $\kl(1-C\|1-\gamma)=I_C$ and loses nothing at first order. Hoeffding's $p$-value $e^{-2n(\alpha-\hat\ell)_+^2}$ has rate $2C^2(\alpha-R)^2<\kl(\bar\ell\|\alpha)$ on the risk side.
\end{thmparts}
\end{proposition}

The strict inequality follows from convexity in the first argument of $\kl$ (Proposition~\ref{prop:hb}). Each deferral contributes exactly $\alpha$, but generic calibration must also allow binary losses with the same mean. This explains the risk penalty. Averaging alone need not lose information. Given the answer count $M$, the error count is $E=n\hat\ell-\alpha(n-M)$.

For DET the first-order estimates are 297 cases for the exact test or betting, 377 for Hoeffding--Bentkus and 530 for Hoeffding. The corresponding one-look tests reach 90\% power at 431, 658 and 986 cases (Table~\ref{tab:app-loss}). When coverage limits both tests, the risk penalty need not change the joint first-order rate.

\section{When Do Complete Episodes Help?}\label{sec:data}

When a policy draws a rule at random, its realized answer and error depend on both the case and the draw. A complete episode lets us replay all rules and replace $(D,W)$ by their averages $(\bar D,\bar W)$ over that draw. This can reduce the sample requirement below the deterministic benchmark in Theorem~\ref{main:single}(c).

\begin{theorem}[Complete episodes]\label{main:rand}
Let the frozen policy be randomized or deterministic, and let $P$ be interior.
Let $b_R\le1-\alpha$ and $b_C\le\gamma$ be the suprema of the values that $\bar W-\alpha\bar D$ and $\gamma-\bar D$ take over admissible episodes. For positive bounds let
\begin{gather*}
\bar I_R=\sup_{0\le\lambda<1/b_R}\Ex\log\bigl(1+\lambda(\alpha\bar D-\bar W)\bigr),\\
\bar I_C=\sup_{0\le\mu<1/b_C}\Ex\log\bigl(1+\mu(\bar D-\gamma)\bigr).
\end{gather*}
If a bound is nonpositive, its constraint cannot fail. Omit that test and set its rate to $+\infty$. Write $\bar I_{\min}=\min\{\bar I_R,\bar I_C\}$.
\begin{thmparts}
\item The betting test on $(\bar D,\bar W)$ is $\delta$-valid, and with fixed positive weights on countable dense bet sets its certification time satisfies $\Ex_P[\bar N]/L\to1/\bar I_{\min}$ as $\delta\to0$.
\item If $0\le\beta<1-\delta$, every $\delta$-valid procedure that certifies with probability at least $1-\beta$ under $P$ needs $\Ex_P[\tau]\ge\kl(1-\beta\|\delta)/\bar I_{\min}$.
\item $\bar I_R\ge I_R$ and $\bar I_C\ge I_C$, with equality for deterministic policies.
\end{thmparts}
\end{theorem}

Conditioning on the episode and applying Jensen's inequality gives (c) \citep{deroos2026rb}. Theorem~\ref{thm:rand} proves the matching lower bound. A test can learn more in two ways. It can use a known restriction on which rules may err together, even if the log is unchanged. Or it can observe more about each case. The next result separates these effects.

\begin{proposition}[Information by record and model]\label{main:outcomes}
Let a mixture draw among $K$ deterministic rules with known positive weights, and let $P$ be interior. An outcome-only test may allow all ternary laws ($I_j$) or restrict them to those induced by a known set $\Sigma$ of possible joint rule outcomes ($I_j^\ast$). The ID log ($I_j^{\mathrm{ID}}$) and complete episode ($\bar I_j$) use the same $\Sigma$. All laws on $\Sigma$ are allowed. Each rate is the infimum of the KL divergence from the true record law to a law in the specified model violating constraint $j$.
\begin{thmparts}
\item For $j\in\{R,C\}$, $I_j\le I_j^\ast\le I_j^{\mathrm{ID}}\le\bar I_j$.
\item For each model with a violable constraint, let $J$ be its smaller side rate. Any $\delta$-valid test with power at least $1-\beta>\delta$ needs $\Ex_P[\tau]\ge\kl(1-\beta\|\delta)/J$. A betting test certifies almost surely with mean time asymptotic to $L/J$ as $\delta\to0$.
\end{thmparts}
\end{proposition}

Propositions~\ref{prop:outcomes}, \ref{prop:profiles} and~\ref{prop:tagged} give the tests and proofs. The joint rate increases exactly when every previously limiting side improves. For instance, if two rules always answer the same cases, replay cannot increase the coverage rate. If coverage is the bottleneck, learning how their errors differ cannot reduce the first-order cost. The exact criteria for gains from the ID and from replay in Proposition~\ref{prop:tagged}(b)--(c) assume that every joint outcome in $\Sigma$ has positive probability. A missing profile in a sample alone cannot justify excluding it. In both empirical pair studies, structural knowledge alone adds nothing. For CROS-Mix on P1834 the ID raises the estimated rate by just 0.027\% (Table~\ref{tab:tagged-clinical}).

\begin{proposition}[Size of the gain]\label{main:share}
Fix one constraint. Let $X$ be $\alpha D-W$ or $D-\gamma$, $\bar X=\Ex[X\mid Z]$, and $s=\Ex\,\mathrm{Var}(X\mid Z)/\mathrm{Var}(X)$ the variance share due to rule selection. Write $I,\bar I$ for this side's unrestricted outcome and complete-episode rates.
As $\Ex[X]\downarrow0$ with $\mathrm{Var}(\bar X)$ bounded away from $0$,
\begin{equation*}
\frac{\bar I}{I}=\frac{\mathrm{Var}(X)}{\mathrm{Var}(\bar X)}(1+o(1))=\frac{1+o(1)}{1-s}.
\end{equation*}
For two equally weighted rules with means $m_1,m_2$, common standard deviation $\tau>0$ and correlation $\rho$,
\[
 \frac{1}{1-s}=\frac{2}{1+\rho}\left(1+\frac{(m_1-m_2)^2}{4\tau^2}\right).
\]
Thus $2/(1+\rho)$ is a good approximation when the mean difference is small relative to $\tau$.
\end{proposition}

At small $m=\Ex X$, the rate is approximately $m^2/(2\Ex X^2)$ (Lemma~\ref{lem:smallmargin}). Averaging keeps the mean and removes variation due to the draw. Proposition~\ref{prop:share} bounds the approximation error. Since the limiting constraint can change, we predict both rates and take their minimum (Figure~\ref{fig:levers}). The complete-episode rate can even exceed both component rates (Proposition~\ref{prop:pool}). For CROS-Mix the gain is only 4.5\%. Recording complete episodes reduces first-order expected cost when $\bar I_{\min}/I_{\min}$ exceeds the ratio of recording costs per case.

Does the gain persist at a single fixed look? Consider two equally likely rules A and B. A always answers. B answers only when a marker guarantees that both rules are correct. Thus the possible joint outcomes are $(+,+)$, $(-,0)$ and $(+,0)$, where $+$ is correct, $-$ is wrong and $0$ denotes deferral. The probabilities of these outcomes are unknown to the test.

In the risk-limited example they are $(0.70,0.255,0.045)$. Knowing the restriction on joint outcomes lowers mean certification time from 190.3 to 150.3 cases. Recording the ID lowers it to 140.5 and replaying both rules to 110.6 (Table~\ref{tab:controlled-safe}). We can also exploit the restriction in a one-look test. Let $N_{++},N_{-0},N_{+0}$ count the three outcomes. With $n=150$, $\alpha=0.25$, $\gamma=0.70$ and $\delta=0.05$, certify if
\[
 2N_{++}-3N_{-0}+N_{+0}\ge51,\qquad N_{++}\ge71.
\]
The first statistic sums $8(\alpha\bar D-\bar W)$ and its threshold controls the worst-case risk rejection probability. The second counts when B answers, since coverage is at least 0.70 exactly when B answers at least 40\% of cases. Appendix~\ref{app:controlled-logs} derives both cutoffs. For comparison, coverage limits certification under $(0.53,0.10,0.37)$. The entries below give exact powers and upper bounds in percent for both laws (Table~\ref{tab:controlled-one-look}).
\par\smallskip
{\centering\small
\renewcommand{\arraystretch}{1.13}
\setlength{\tabcolsep}{0pt}
\begin{tabular*}{\linewidth}{@{\extracolsep{\fill}}lrrrr@{}}
\toprule
& \multicolumn{2}{c}{Risk limiting} & \multicolumn{2}{c}{Coverage limiting}\\
\cmidrule(lr){2-3}\cmidrule(lr){4-5}
Record & Power & Bound & Power & Bound\\
\midrule
Outcome, exact & 85.7 & 88.3 & 52.6 & 55.3\\
Outcome, known structure & 88.1 & 94.5 & 52.6 & 55.3\\
Outcome and rule ID & 88.3 & 94.6 & 69.7 & 73.3\\
Complete episode & 97.2 & 97.6 & 92.9 & 94.0\\
\bottomrule
\end{tabular*}\par}
\smallskip
\noindent
With the same structural knowledge, the complete-episode test beats the upper bound for any valid ID-log test in both examples. If both rules may err together, the same complete-episode score with a valid deterministic threshold reaches at most 89.5\% in the risk example (Appendix~\ref{app:controlled-logs}).

\section{Experiments}\label{sec:experiments}

We replay 1,834 emergency cases from CROS \citep{wu2026cros}, drawn from MIMIC-IV-ED and MIMIC-IV-Ext-CDS (P1834, Appendix~\ref{app:exp-data}). The adapted LA-CDM agent \citep{baniharouni2026} follows a common path of 12 test groups for nine abdominal diagnoses. A ranker trained on 935 cases estimates the probability of diagnostic error. Rule $(h,\theta)$ answers when the score first falls to $\theta$ or below by stage $h$ and otherwise defers. Cost includes tests and a deferral penalty of 10. Another 165 cases defined 130 rules and a three-rule mixture, CROS-Mix. DET is its most heavily weighted rule. We use $\alpha=0.25$, $\gamma=0.70$ and $\delta=0.05$.

We compare tests and records on P1834. For selection we draw independent development and calibration samples with replacement from P899, the 899 cases outside ranker training, including the 165 that defined the rules. We also replay a three-model ImageNet cascade \citep{russakovsky2015imagenet}. On 40,000 validation images (P40k), each policy can stop after MobileNetV3-Small, ResNet-50 or ConvNeXt-Base, or defer. We set $\alpha=0.15$ and keep $\gamma,\delta$ fixed (Appendices~\ref{app:imagenet}--\ref{app:fixed-budget}).

\begin{figure}[!tb]
\centering
\includegraphics[width=.98\linewidth]{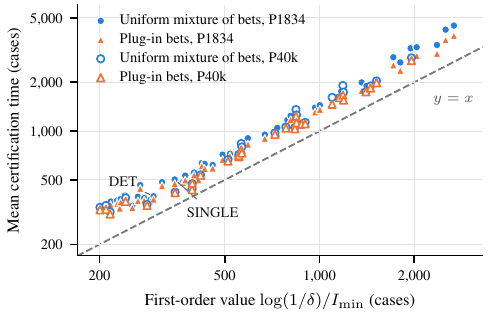}
\caption{Mean certification time versus $L/I_{\min}$ for 40 policies on P1834 and 29 on P40k (500 runs, $\pm1$ SE). The diagonal gives the lower bound for almost-sure certification. Plug-in bets use running estimates of $R,C$. SINGLE is another clinical rule (Appendix~\ref{app:exp-data}).}
\label{fig:scaling}
\end{figure}

\begin{table}[!bh]
\caption{Clinical replay on P1834. Sequential results use 2,000 runs, with mean $N$ (SE $\le7.4$), probability $P_{367}$ of certifying by 367 (SE about 0.011) and 90th percentile $q_{90}$. Oracle uses population Kelly bets. Exact gives one-look power and the first $n$ reaching 90\%. $L/I$ is the first-order mean.}
\label{tab:key}

\centering\footnotesize
\renewcommand{\arraystretch}{1.13}
\setlength{\tabcolsep}{0pt}
\begin{tabular*}{\linewidth}{@{\extracolsep{\fill}}lrrrrrrr@{}}
\toprule
& & Oracle & \multicolumn{3}{c}{Mixture of bets} & \multicolumn{2}{c}{Exact}\\
\cmidrule(lr){3-3}\cmidrule(lr){4-6}\cmidrule(l){7-8}
Policy & $L/I$ & mean & mean & $P_{367}$ & $q_{90}$ & $P_{367}$ & $n_{90}$\\
\midrule
DET & 297 & 318 & 404 & 0.56 & 784 & 0.85 & 431\\
Mix, outcomes & 269 & 313 & 406 & 0.51 & 729 & 0.86 & 413\\
Mix, episodes & 258 & 292 & 375 & 0.57 & 684 & -- & --\\
\bottomrule
\end{tabular*}

\end{table}

The mixture of bets takes 1.1 to 1.7 times $L/I_{\min}$ on both populations (Figure~\ref{fig:scaling}). For DET it averages 404 cases, while the one-look test reaches 90\% power at 431 (Table~\ref{tab:key}).

Can development data identify a policy that will pass? At $n=367$, the cheapest safe policy has power 0.047 on P899 and 0.076 on P40k. With $S=165$ on P899, the information rule ($\kappa=1$) certifies with probability 0.436 at cost 5.32. Margins $(0.05,0.05)$ give 0.437 at cost 4.43.

For each population and $(n,S)$, an oracle chose the best of 64 margin rules subject to the information rule's mean cost among certified policies. At $S=2n$ and $4n$ the information rule gained 3.3--9.2 percentage points on P899 and 11.1--33.6 on P40k. All 12 approximate simultaneous 95\% intervals were positive. The oracle has access to the replay results and supplies a benchmark for what a fixed choice of margins could achieve.

Letting the oracle randomize over margin rules narrowed the advantage (Table~\ref{tab:dev}). At $S=2n$ and $4n$, 10 of 12 intervals favored the information rule. Both inconclusive results were at $2n$. At $4n$, the gains ranged from 0.95 to 5.38 percentage points. At $S=n$, four favored information and two favored the oracle. At $S=n/4$ and $n/2$, eight of 12 favored the oracle and four included zero. The paired bootstrap reselects the comparator and recomputes the cost cap in each resample. We adjust over 30 settings per comparator. The intervals measure replay uncertainty conditional on the empirical populations and candidates (Table~\ref{tab:app-frontier}).

Holding outcomes fixed, the median ratio of Hoeffding--Bentkus to exact $n_{90}$ was 1.43 on P1834 (range 1.32--1.54) and 1.46 on P40k. Simulated certification frequencies on boundary laws were consistent with the nominal error level (Table~\ref{tab:imagenet-compare}).

\begin{table}[!tb]
\caption{Gain in certification probability (percentage points) over randomized margins at the same cost cap. Each of 10,000 replays uses one exact test at $n$. A dagger marks a simultaneous 95\% interval containing zero (2,000 paired resamples). Bottom rows count positive intervals out of six for each comparator.}
\label{tab:dev}

\centering\footnotesize
\renewcommand{\arraystretch}{1.13}
\setlength{\tabcolsep}{0pt}
\begin{tabular*}{\linewidth}{@{\extracolsep{\fill}}lrrrrrr@{}}
\toprule
Data & $n$ & $S/n{=}1/4$ & $1/2$ & $1$ & $2$ & $4$\\
\midrule
P899 & 367 & $-0.43^{\dagger}$ & $+0.51^{\dagger}$ & $+1.37$ & $+3.35$ & $+5.38$\\
 & 734 & $-4.11$ & $-3.00$ & $-2.24$ & $+0.23^{\dagger}$ & $+1.57$\\
 & 1{,}468 & $-7.37$ & $-1.95$ & $+0.89$ & $+1.02$ & $+0.95$\\
\addlinespace
P40k & 367 & $-3.01$ & $-2.72$ & $-1.88$ & $-0.02^{\dagger}$ & $+1.38$\\
 & 734 & $-0.11^{\dagger}$ & $+0.76^{\dagger}$ & $+2.07$ & $+3.32$ & $+3.68$\\
 & 1{,}468 & $-1.28$ & $-1.11$ & $+1.77$ & $+2.80$ & $+3.11$\\
\midrule
\multicolumn{2}{@{}l}{vs. single} & 1 & 2 & 4 & 6 & 6\\
\multicolumn{2}{@{}l}{vs. randomized} & 0 & 0 & 4 & 4 & 6\\
\bottomrule
\end{tabular*}

\end{table}

\begin{figure}[!tb]
\centering
\makeatletter
\@ifundefined{Gread@transgroupfalse}{}{\let\Gread@transgrouptrue\Gread@transgroupfalse}
\makeatother
\includegraphics[width=.98\linewidth]{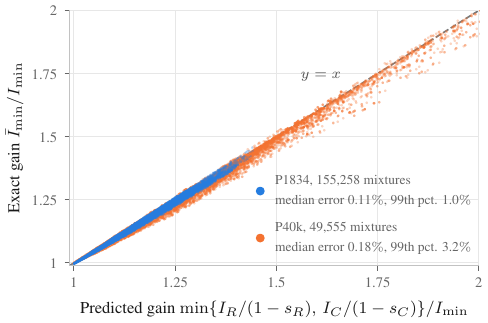}
\caption{Actual information ratio $\bar I_{\min}/I_{\min}$ versus $\min\{I_R/(1-s_R), I_C/(1-s_C)\}/I_{\min}$ for 155,258 clinical and 49,555 ImageNet mixtures (401 off scale). Median relative errors are 0.11\% and 0.18\%, respectively.}
\label{fig:levers}
\end{figure}

Across interior pairs, the median increase in information from complete episodes is 6.5\% on P1834 and 13\% on P40k (Figure~\ref{fig:levers}). A practitioner may discard a policy if a cheaper one offers at least as much information. On the resulting cost--information frontier among candidates with $L/\bar I_{\min}\le3{,}000$, the median gains fall to 2.7\% and 2.4\%, respectively (Appendix~\ref{app:exp-pilot}). For CROS-Mix, mixture betting on complete episodes cuts the mean from 406 to 375 cases and raises the chance of certification by case 367 from 0.51 to 0.57 (Table~\ref{tab:key}).

At a fixed deadline the choice of test can outweigh the gain from recording more. For each of 476 sampled mixtures, let $n_{80}$ be the first $n$ at which the exact outcome test reaches 80\% power. By $n_{80}$, complete episodes improved on outcome-only mixture betting in 99\% of mixtures. Only one point estimate exceeded the exact test, by 0.05 percentage points (SE 0.9).

\begin{table}[!htbp]
\caption{Certification by $n$ (\%). Exact uses outcomes once at $n$. OUT-MIX and EP-MIX monitor outcomes and complete episodes with uniform mixtures (integral and 200-point grid). Oracle uses population bets on episodes. These 4,000 runs are independent of Table~\ref{tab:key} (SE $\le0.8$ points). NP is the estimated one-look upper bound on complete episodes (SE $\le0.1$ points). ImageNet rows use $n_{80}$.}
\label{tab:fixed-main}
\centering\footnotesize
\renewcommand{\arraystretch}{1.13}
\setlength{\tabcolsep}{0pt}
\begin{tabular*}{\linewidth}{@{\extracolsep{\fill}}lrrrrrr@{}}
\toprule
Policy & $n$ & Exact & OUT-MIX & EP-MIX & Oracle & NP\\
\midrule
CROS-Mix & 367 & 86.0 & 50.4 & 55.3 & 74.0 & 90.9\\
Equal weights & 334 & 80.1 & 51.9 & 53.6 & 67.6 & 83.3\\
High gain & 5{,}474 & 80.0 & 29.1 & 83.8 & 94.2 & 99.4\\
\bottomrule
\end{tabular*}
\end{table}

Table~\ref{tab:fixed-main} separates the two comparisons. For CROS-Mix at 367 cases, switching from outcomes to complete episodes under mixture betting adds 4.9 points (50.4\% to 55.3\%). Switching to the exact outcome test (86.0\%) changes both the record and the testing schedule. Population bets reach 74.0\%. The gap cannot be attributed to monitoring alone. For the two ImageNet mixtures the gains under betting are 1.7 and 54.7 points. Only the separately selected high-gain mixture beats the exact test, by 3.8 points. On a synthetic family at $\delta=0.05$, betting on complete episodes overtakes the exact test at $n_{80}$ when the information ratio reaches 1.8--2.0 (Appendix~\ref{app:fixed-budget}).

For each record we bound one-look power against the closest risk and coverage alternatives separately and take the smaller Neyman--Pearson (NP) bound. Complete episodes can always reproduce the exact test by drawing one rule per case. At 367 cases this gives 86.0\% for CROS-Mix, leaving at most about 4.9 points to the estimated bound. For the equal-weight ImageNet mixture at 334 cases the corresponding gap is 3.2 points. For CROS-Mix the outcome-only bound is 89.7\%, just 1.2 points below the complete-episode bound (Table~\ref{tab:app-fb-np}). These bounds use one alternative per constraint. Whether one test valid for the full null can approach them remains open.

\FloatBarrier
\section{Related Work and Discussion}\label{sec:discussion}

Risk-controlling prediction sets \citep{bates2021rcps}, Learn then Test \citep{angelopoulos2025ltt} and CROS \citep{wu2026cros} give high-probability risk guarantees. Conformal risk control bounds expected loss \citep{angelopoulos2024crc}. Learning to defer addresses how to train a decision rule \citep{mozannar2020}. \citet{yu2026joint} jointly certify selective risk, acceptance and utility on a grid. \citet{liu2026floor} study sample complexity under covariate shift with a coverage floor. We fix one policy and characterize its certification cost under each observation model.

Betting supports continuous monitoring \citep{shafer2021,ramdas2023savi,waudby2024}. Applications include anytime risk control \citep{xu2024active}, sequential multiple testing for hyperparameter selection \citep{zecchin2025altt}, and certification of selective risk on a threshold grid \citep{khosravi2026csa}. The latter gives sample-size rates in a risk margin. Adding a coverage target makes the less informative constraint decisive. We derive the corresponding constants using growth-optimal bets \citep{grunwald2024safe,koolen2022evalues,waudbysmith2025universal} and average over rule selection \citep{deroos2026rb}. The variance in Proposition~\ref{main:share} is related to voter disagreement in PAC-Bayes analysis \citep{mcallester1999,lacasse2006}.

The value of collecting a complete episode depends on when a decision is needed. At a single deadline, the exact outcome test was hard to beat in our replays. The example in Section~\ref{sec:data} shows what can change that conclusion. Knowing which joint errors are impossible lets us calibrate a more powerful test directly at the deadline. For planned interim decisions, use the exact test with a prespecified error budget for each look. For continuous monitoring, use betting and compare the expected reduction in cases with the cost of recording each case.

The choice of policy also depends on how much development data are available. Randomized margins often won at $S\le n/2$, while selection by information won all six comparisons at $S=4n$ (Table~\ref{tab:dev}). The crossover depends on the candidates, and the margin oracle uses population information unavailable in deployment.

Prior use of cohort labels precludes a prospective clinical safety claim. All 130 rules threshold a common score, which may limit the gain from replay. Resplitting the cohort shifted certification rates by up to 11 percentage points relative to i.i.d.\ power (Appendix~\ref{app:exp-e10}). Replaying rules that change the test path needs additional assumptions. Distribution drift and the cost of certifying several policies on shared data remain open.

\phantomsection
\section*{Clinical scope and data handling}
\addcontentsline{toc}{section}{Clinical scope and data handling}
A certificate bounds population risk and coverage for a frozen policy under the calibration distribution. It cannot guarantee a correct diagnosis for an individual patient. Changes to the policy, backbone or patient population may require new calibration. A failed test can also reflect too little data, so withholding certification should prompt review of both the policy and the study design.
The clinical data are credentialed and de-identified. All analyses of these records ran on a secure institutional server, and only aggregate results left it.

\phantomsection
\section*{Use of AI tools}
\addcontentsline{toc}{section}{Use of AI tools}
We used OpenAI Codex to help design comparisons, write and debug analysis code, check proofs, review literature, and draft and revise the manuscript. Checks included consulting primary sources, recomputing powers from binomial laws, enumerating joint start probabilities in Appendix~\ref{app:policy}, and comparing tables with saved replay summaries. The authors take responsibility for the work.

\clearpage
\phantomsection
\addcontentsline{toc}{section}{References}
\bibliographystyle{plainnat}
\bibliography{references}

\begin{thebibliography}{45}
\providecommand{\natexlab}[1]{#1}
\providecommand{\url}[1]{\texttt{#1}}
\expandafter\ifx\csname urlstyle\endcsname\relax
  \providecommand{\doi}[1]{doi: #1}\else
  \providecommand{\doi}{doi: \begingroup \urlstyle{rm}\Url}\fi

\bibitem[Agrawal et~al.(2025)Agrawal, Ram, and Ramdas]{agrawal2025stopping}
Shubhada Agrawal, Ashwin Ram, and Aaditya Ramdas.
\newblock On stopping times of power-one sequential tests: Tight lower and upper bounds.
\newblock \emph{arXiv preprint arXiv:2504.19952}, 2025.

\bibitem[Angelopoulos et~al.(2024)Angelopoulos, Bates, Fisch, Lei, and Schuster]{angelopoulos2024crc}
Anastasios~N. Angelopoulos, Stephen Bates, Adam Fisch, Lihua Lei, and Tal Schuster.
\newblock Conformal risk control.
\newblock In \emph{International Conference on Learning Representations (ICLR)}, 2024.

\bibitem[Angelopoulos et~al.(2025)Angelopoulos, Bates, Cand{\`e}s, Jordan, and Lei]{angelopoulos2025ltt}
Anastasios~N. Angelopoulos, Stephen Bates, Emmanuel~J. Cand{\`e}s, Michael~I. Jordan, and Lihua Lei.
\newblock Learn then test: Calibrating predictive algorithms to achieve risk control.
\newblock \emph{The Annals of Applied Statistics}, 19:\penalty0 1641--1662, 2025.
\newblock \doi{10.1214/24-AOAS1998}.

\bibitem[Bani-Harouni et~al.(2026)Bani-Harouni, Pellegrini, {\"O}zsoy, Navab, and Keicher]{baniharouni2026}
David Bani-Harouni, Chantal Pellegrini, Ege {\"O}zsoy, Nassir Navab, and Matthias Keicher.
\newblock Language agents for hypothesis-driven clinical decision making with reinforcement learning.
\newblock In \emph{International Conference on Learning Representations (ICLR)}, 2026.

\bibitem[Bates et~al.(2021)Bates, Angelopoulos, Lei, Malik, and Jordan]{bates2021rcps}
Stephen Bates, Anastasios Angelopoulos, Lihua Lei, Jitendra Malik, and Michael~I. Jordan.
\newblock Distribution-free, risk-controlling prediction sets.
\newblock \emph{Journal of the ACM}, 68\penalty0 (6):\penalty0 43:1--43:34, 2021.

\bibitem[Berger(1982)]{berger1982}
Roger~L. Berger.
\newblock Multiparameter hypothesis testing and acceptance sampling.
\newblock \emph{Technometrics}, 24\penalty0 (4):\penalty0 295--300, 1982.

\bibitem[Boyd and Vandenberghe(2004)]{boyd2004}
Stephen Boyd and Lieven Vandenberghe.
\newblock \emph{Convex Optimization}.
\newblock Cambridge University Press, 2004.

\bibitem[Chow et~al.(1971)Chow, Robbins, and Siegmund]{chow1971}
Yuan~Shih Chow, Herbert Robbins, and David Siegmund.
\newblock \emph{Great Expectations: The Theory of Optimal Stopping}.
\newblock Houghton Mifflin, Boston, 1971.

\bibitem[Cover and Thomas(2006)]{cover2006}
Thomas~M. Cover and Joy~A. Thomas.
\newblock \emph{Elements of Information Theory}.
\newblock Wiley, 2nd edition, 2006.

\bibitem[de~Roos et~al.(2026)de~Roos, Chugg, Gr{\"u}nwald, and Ramdas]{deroos2026rb}
Dante de~Roos, Ben Chugg, Peter Gr{\"u}nwald, and Aaditya Ramdas.
\newblock Rao--{B}lackwellized e-variables.
\newblock \emph{Biometrika}, 2026.
\newblock \doi{10.1093/biomet/asag061}.
\newblock Advance article; arXiv:2512.16759.

\bibitem[Degenne and Serr{\'e}(2026)]{degenne2026rates}
R{\'e}my Degenne and Ga{\"e}tan Serr{\'e}.
\newblock The optimal rates of sequential testing and bandit identification.
\newblock \emph{arXiv preprint arXiv:2612.05673}, 2026.

\bibitem[Gaber and Akalin(2025)]{gaber2025cds}
Farieda Gaber and Altuna Akalin.
\newblock {MIMIC-IV-Ext} clinical decision support for referral, triage and diagnosis (version 1.0.2).
\newblock PhysioNet, 2025.

\bibitem[Gaber et~al.(2025)Gaber, Shaik, Allega, Bilecz, Busch, Goon, Franke, and Akalin]{gaber2025workflows}
Farieda Gaber, Maqsood Shaik, Fabio Allega, Agnes~Julia Bilecz, Felix Busch, Kelsey Goon, Vedran Franke, and Altuna Akalin.
\newblock Evaluating large language model workflows in clinical decision support for triage and referral and diagnosis.
\newblock \emph{npj Digital Medicine}, 8:\penalty0 263, 2025.
\newblock \doi{10.1038/s41746-025-01684-1}.

\bibitem[Geifman and El-Yaniv(2017)]{geifman2017}
Yonatan Geifman and Ran El-Yaniv.
\newblock Selective classification for deep neural networks.
\newblock In \emph{Advances in Neural Information Processing Systems}, volume~30, 2017.

\bibitem[Gr{\"u}nwald et~al.(2024)Gr{\"u}nwald, de~Heide, and Koolen]{grunwald2024safe}
Peter Gr{\"u}nwald, Rianne de~Heide, and Wouter Koolen.
\newblock Safe testing.
\newblock \emph{Journal of the Royal Statistical Society Series B: Statistical Methodology}, 86\penalty0 (5):\penalty0 1091--1128, 2024.

\bibitem[Hager et~al.(2024)Hager, Jungmann, Holland, Bhagat, Hubrecht, Knauer, Vielhauer, Makowski, Braren, Kaissis, and Rueckert]{hager2024}
Paul Hager, Friederike Jungmann, Robbie Holland, Kunal Bhagat, Inga Hubrecht, Manuel Knauer, Jakob Vielhauer, Marcus Makowski, Rickmer Braren, Georgios Kaissis, and Daniel Rueckert.
\newblock Evaluation and mitigation of the limitations of large language models in clinical decision-making.
\newblock \emph{Nature Medicine}, 30\penalty0 (9):\penalty0 2613--2622, 2024.

\bibitem[He et~al.(2016)He, Zhang, Ren, and Sun]{he2016resnet}
Kaiming He, Xiangyu Zhang, Shaoqing Ren, and Jian Sun.
\newblock Deep residual learning for image recognition.
\newblock In \emph{Proceedings of the IEEE Conference on Computer Vision and Pattern Recognition (CVPR)}, pages 770--778, 2016.

\bibitem[Honda and Takemura(2010)]{honda2010}
Junya Honda and Akimichi Takemura.
\newblock An asymptotically optimal bandit algorithm for bounded support models.
\newblock In Adam~Tauman Kalai and Mehryar Mohri, editors, \emph{Proceedings of the 23rd Conference on Learning Theory (COLT)}, pages 67--79. Omnipress, 2010.

\bibitem[Howard et~al.(2019)Howard, Sandler, Chu, Chen, Chen, Tan, Wang, Zhu, Pang, Vasudevan, Le, and Adam]{howard2019mobilenetv3}
Andrew Howard, Mark Sandler, Grace Chu, Liang-Chieh Chen, Bo~Chen, Mingxing Tan, Weijun Wang, Yukun Zhu, Ruoming Pang, Vijay Vasudevan, Quoc~V. Le, and Hartwig Adam.
\newblock Searching for {MobileNetV3}.
\newblock In \emph{Proceedings of the IEEE/CVF International Conference on Computer Vision (ICCV)}, pages 1314--1324, 2019.

\bibitem[Howard et~al.(2021)Howard, Ramdas, McAuliffe, and Sekhon]{howard2021}
Steven~R. Howard, Aaditya Ramdas, Jon McAuliffe, and Jasjeet Sekhon.
\newblock Time-uniform, nonparametric, nonasymptotic confidence sequences.
\newblock \emph{The Annals of Statistics}, 49\penalty0 (2):\penalty0 1055--1080, 2021.

\bibitem[Jazbec et~al.(2024)Jazbec, Timans, Had{\v{z}}i~Veljkovi{\'c}, Sakmann, Zhang, Naesseth, and Nalisnick]{jazbec2024fast}
Metod Jazbec, Alexander Timans, Tin Had{\v{z}}i~Veljkovi{\'c}, Kaspar Sakmann, Dan Zhang, Christian~A. Naesseth, and Eric Nalisnick.
\newblock Fast yet safe: Early-exiting with risk control.
\newblock In \emph{Advances in Neural Information Processing Systems}, volume~37, 2024.

\bibitem[Johnson et~al.(2023)Johnson, Bulgarelli, Pollard, Celi, Mark, and Horng]{johnson2023mimicived}
Alistair Johnson, Lucas Bulgarelli, Tom Pollard, Leo~Anthony Celi, Roger Mark, and Steven Horng.
\newblock {MIMIC-IV-ED} (version 2.2).
\newblock PhysioNet, 2023.

\bibitem[Kaufmann et~al.(2016)Kaufmann, Capp{\'e}, and Garivier]{kaufmann2016}
Emilie Kaufmann, Olivier Capp{\'e}, and Aur{\'e}lien Garivier.
\newblock On the complexity of best-arm identification in multi-armed bandit models.
\newblock \emph{Journal of Machine Learning Research}, 17\penalty0 (1):\penalty0 1--42, 2016.

\bibitem[Khosravi and Huo(2026)]{khosravi2026csa}
Hamed Khosravi and Xiaoming Huo.
\newblock Conformal selective acting: Anytime-valid risk control for {RLVR}-trained {LLMs}.
\newblock \emph{arXiv preprint arXiv:2605.20270}, 2026.
\newblock NeurIPS 2026.

\bibitem[Koolen and Gr{\"u}nwald(2022)]{koolen2022evalues}
Wouter~M. Koolen and Peter Gr{\"u}nwald.
\newblock Log-optimal anytime-valid {E}-values.
\newblock \emph{International Journal of Approximate Reasoning}, 141:\penalty0 69--82, 2022.
\newblock \doi{10.1016/j.ijar.2021.09.010}.

\bibitem[Lacasse et~al.(2006)Lacasse, Laviolette, Marchand, Germain, and Usunier]{lacasse2006}
Alexandre Lacasse, Fran{\c{c}}ois Laviolette, Mario Marchand, Pascal Germain, and Nicolas Usunier.
\newblock {PAC}-{B}ayes bounds for the risk of the majority vote and the variance of the {G}ibbs classifier.
\newblock In \emph{Advances in Neural Information Processing Systems 19}, 2006.

\bibitem[Liu et~al.(2026)Liu, Qiao, Zhang, and Chen]{liu2026floor}
Jiamiao Liu, Dewen Qiao, Yu~Zhang, and Xuetao Chen.
\newblock Certify or refuse: A cross-model map for selective risk control with coverage floors under covariate shift.
\newblock \emph{arXiv preprint arXiv:2608.10893}, 2026.

\bibitem[Liu et~al.(2022)Liu, Mao, Wu, Feichtenhofer, Darrell, and Xie]{liu2022convnext}
Zhuang Liu, Hanzi Mao, Chao-Yuan Wu, Christoph Feichtenhofer, Trevor Darrell, and Saining Xie.
\newblock A {ConvNet} for the 2020s.
\newblock In \emph{Proceedings of the IEEE/CVF Conference on Computer Vision and Pattern Recognition (CVPR)}, pages 11976--11986, 2022.

\bibitem[McAllester(1999)]{mcallester1999}
David~A. McAllester.
\newblock {PAC}-{B}ayesian model averaging.
\newblock In \emph{Proceedings of the Twelfth Annual Conference on Computational Learning Theory}, pages 164--170, 1999.

\bibitem[Mozannar and Sontag(2020)]{mozannar2020}
Hussein Mozannar and David Sontag.
\newblock Consistent estimators for learning to defer to an expert.
\newblock In \emph{Proceedings of the 37th International Conference on Machine Learning}, 2020.

\bibitem[Pollard et~al.(2026)Pollard, Moody, Lehman, Gow, Fernandes, Xie, Johnson, Mark, and Heldt]{pollard2026physionet}
Tom Pollard, Benjamin~E. Moody, Li-wei~H. Lehman, Brian~J. Gow, Chrystinne Fernandes, Chen Xie, Alistair Johnson, Roger~G. Mark, and Thomas Heldt.
\newblock {PhysioNet} as a global platform for biomedical research.
\newblock \emph{Nature Health}, 1\penalty0 (8):\penalty0 792--795, 2026.
\newblock \doi{10.1038/s44360-026-00096-z}.

\bibitem[Ramdas and Manole(2026)]{ramdas2026randomized}
Aaditya Ramdas and Tudor Manole.
\newblock Randomized and exchangeable improvements of {M}arkov's, {C}hebyshev's and {C}hernoff's inequalities.
\newblock \emph{Statistical Science}, 41\penalty0 (1):\penalty0 121--142, 2026.
\newblock \doi{10.1214/24-STS952}.

\bibitem[Ramdas et~al.(2023)Ramdas, Gr{\"u}nwald, Vovk, and Shafer]{ramdas2023savi}
Aaditya Ramdas, Peter Gr{\"u}nwald, Vladimir Vovk, and Glenn Shafer.
\newblock Game-theoretic statistics and safe anytime-valid inference.
\newblock \emph{Statistical Science}, 38\penalty0 (4):\penalty0 576--601, 2023.

\bibitem[Russakovsky et~al.(2015)Russakovsky, Deng, Su, Krause, Satheesh, Ma, Huang, Karpathy, Khosla, Bernstein, Berg, and Fei-Fei]{russakovsky2015imagenet}
Olga Russakovsky, Jia Deng, Hao Su, Jonathan Krause, Sanjeev Satheesh, Sean Ma, Zhiheng Huang, Andrej Karpathy, Aditya Khosla, Michael Bernstein, Alexander~C. Berg, and Li~Fei-Fei.
\newblock {ImageNet} large scale visual recognition challenge.
\newblock \emph{International Journal of Computer Vision}, 115\penalty0 (3):\penalty0 211--252, 2015.

\bibitem[Schuster et~al.(2022)Schuster, Fisch, Gupta, Dehghani, Bahri, Tran, Tay, and Metzler]{schuster2022calm}
Tal Schuster, Adam Fisch, Jai Gupta, Mostafa Dehghani, Dara Bahri, Vinh~Q. Tran, Yi~Tay, and Donald Metzler.
\newblock Confident adaptive language modeling.
\newblock In \emph{Advances in Neural Information Processing Systems}, volume~35, 2022.

\bibitem[Shafer(2021)]{shafer2021}
Glenn Shafer.
\newblock Testing by betting: A strategy for statistical and scientific communication.
\newblock \emph{Journal of the Royal Statistical Society Series A}, 184:\penalty0 407--478, 2021.

\bibitem[{TorchVision maintainers and contributors}(2016)]{torchvision2016}
{TorchVision maintainers and contributors}.
\newblock {TorchVision}: {PyTorch}'s computer vision library.
\newblock \url{https://github.com/pytorch/vision}, 2016.

\bibitem[Ville(1939)]{ville1939}
Jean Ville.
\newblock \emph{{\'E}tude critique de la notion de collectif}.
\newblock Gauthier-Villars, Paris, 1939.

\bibitem[Wald(1945)]{wald1945}
Abraham Wald.
\newblock Sequential tests of statistical hypotheses.
\newblock \emph{The Annals of Mathematical Statistics}, 16\penalty0 (2):\penalty0 117--186, 1945.

\bibitem[Waudby-Smith and Ramdas(2024)]{waudby2024}
Ian Waudby-Smith and Aaditya Ramdas.
\newblock Estimating means of bounded random variables by betting.
\newblock \emph{Journal of the Royal Statistical Society Series B: Statistical Methodology}, 86\penalty0 (1):\penalty0 1--27, 2024.

\bibitem[Waudby-Smith et~al.(2025)Waudby-Smith, Sandoval, and Jordan]{waudbysmith2025universal}
Ian Waudby-Smith, Ricardo~J. Sandoval, and Michael~I. Jordan.
\newblock Instance-log-optimality of portfolio-based e-processes and their sequential hypothesis tests.
\newblock \emph{arXiv preprint arXiv:2504.02818}, 2025.

\bibitem[Wu and Rus(2026)]{wu2026cros}
Yuexin Wu and Vasile Rus.
\newblock Safe to stop? {R}isk-constrained stopping for sequential clinical diagnosis agents.
\newblock \emph{arXiv preprint arXiv:2609.09678}, 2026.

\bibitem[Xu et~al.(2024)Xu, Karampatziakis, and Mineiro]{xu2024active}
Ziyu Xu, Nikos Karampatziakis, and Paul Mineiro.
\newblock Active, anytime-valid risk controlling prediction sets.
\newblock In \emph{Advances in Neural Information Processing Systems}, volume~37, 2024.

\bibitem[Yu and Liu(2026)]{yu2026joint}
Xiaoli Yu and Jiamiao Liu.
\newblock A joint finite-sample certificate for adaptive selective conformal risk control.
\newblock \emph{arXiv preprint arXiv:2606.08517}, 2026.

\bibitem[Zecchin et~al.(2025)Zecchin, Park, and Simeone]{zecchin2025altt}
Matteo Zecchin, Sangwoo Park, and Osvaldo Simeone.
\newblock Adaptive {L}earn-then-{T}est: Statistically valid and efficient hyperparameter selection.
\newblock In \emph{Proceedings of the 42nd International Conference on Machine Learning}, volume 267 of \emph{Proceedings of Machine Learning Research}, pages 74018--74036, 2025.

\end{thebibliography}

\onecolumn
\appendix
\phantomsection
\section*{Guide to the Appendices}\label{app:contents}
\addcontentsline{toc}{section}{Guide to the Appendices}
\noindent The appendix follows the order of the main text. Each row links to the start of the corresponding proofs or experiments and the results they support.\par\smallskip
\begingroup\small\renewcommand{\arraystretch}{1.18}
\noindent\begin{tabularx}{\linewidth}{@{}l@{\quad}>{\raggedright\arraybackslash}X@{\quad}>{\raggedright\arraybackslash}p{0.32\linewidth}@{\quad}r@{}}
\toprule
Appendix & Contents & Main text & Page\\
\midrule
\ref{app:setup}--\ref{app:tools} & Assumptions, notation and testing tools & Section~\ref{sec:setup} & \pageref{app:setup}\\
\ref{app:single} & How many cases: one frozen policy, and second-order terms & Theorem~\ref{main:single}, Table~\ref{tab:test-budget} & \pageref{app:single}\\
\ref{app:policy} & Which policy: certifiable designs and when to start calibrating & Corollary~\ref{main:design}, Remark~\ref{main:dev} & \pageref{app:policy}\\
\ref{app:test} & Which test: loss-based $p$-values & Proposition~\ref{main:hb} & \pageref{app:test}\\
\ref{app:record} & What to record: complete episodes, the coarser records and mixtures & Theorem~\ref{main:rand}, Propositions~\ref{main:outcomes} and~\ref{main:share} & \pageref{app:record}\\
\addlinespace
\ref{app:exp-data}--\ref{app:exp-results} & Clinical data, procedures, test regimes and boundary checks & Figure~\ref{fig:scaling}, Tables~\ref{tab:test-budget} and~\ref{tab:key} & \pageref{app:exp-data}\\
\ref{app:exp-e11} & Development data and the ratio $S/n$ on P899 & Table~\ref{tab:dev} & \pageref{app:exp-e11}\\
\ref{app:exp-pilot}--\ref{app:stage0} & Records on the clinical cohort and in a controlled model & Figure~\ref{fig:levers} & \pageref{app:exp-pilot}\\
\ref{app:imagenet}--\ref{app:imagenet-policy} & ImageNet replication, policy choice and paired bootstrap & Figures~\ref{fig:scaling} and~\ref{fig:levers}, Table~\ref{tab:dev} & \pageref{app:imagenet}\\
\ref{app:fixed-budget} & Complete episodes at a fixed budget & Table~\ref{tab:fixed-main} & \pageref{app:fixed-budget}\\
\bottomrule
\end{tabularx}\endgroup
\par\bigskip

\section{Assumptions and Notation}\label{app:overview}\label{app:setup}

An episode is $Z=(X_0,Y,O_1,\dots,O_H)$: initial presentation, reference diagnosis, and potential observations up to horizon $H$.
Episodes are i.i.d.\ from an unknown distribution $P$.
All spaces are standard Borel, and all policies, plans, procedures and statistics are measurable.
A backbone, fixed in advance, maps the stage-$t$ history $S_t=(X_0,A_1,\dots,A_t,O_1,\dots,O_t)$ to a diagnosis $\hat Y_t$ and a next test $A_{t+1}$.

The backbone's forced-continuation trajectory makes every $S_t$ a measurable function of $Z$, with $S_0=X_0$.
The stopping layer never changes which test is run.
All results below use this assumption.

A policy $\pi$ decides at each stage, from $S_t$ alone, to diagnose, to continue, or to defer.
The appendix uses the clinical wording: to diagnose is to answer in the sense of Section~\ref{sec:setup}, and an autonomous episode is an answered case.
Its outcome on an episode is $(D,W,G)$.
$D=1$ if it diagnoses autonomously at its stopping stage $T$.
$W=1$ if $D=1$ and $\hat Y_T\neq Y$, and $W=0$ otherwise.
$G\in[0,B]$ is the case cost: tests plus any deferral penalty.
A policy is \emph{frozen} if it is fixed before any calibration episode is seen.
A policy may randomize.
Its private coins are drawn afresh on each episode, independently of the episodes, and their law is part of the frozen policy.
A policy that uses no coins is \emph{deterministic}.

Their population coverage, selective risk and mean cost are

\begin{equation*}
C(\pi) = P(D = 1), \qquad R(\pi) = P(W = 1 \mid D = 1), \qquad \mathrm{cost}(\pi) = \Ex[G].
\end{equation*}

Fix targets $\alpha,\gamma\in(0,1)$.
A policy is \emph{safe} if $R\le\alpha$ and $C\ge\gamma$.
It is \emph{unsafe} if $R>\alpha$ or $C<\gamma$.
If $C=0$ the risk is undefined and the policy is unsafe.
Equivalently, a policy is safe when $\Ex[W-\alpha D]\le 0$ and $C\ge\gamma$.
We write $\nullset$ for the set of distributions under which the policy is unsafe.
A distribution is \emph{interior} if $0<R<\alpha$ and $\gamma<C<1$.

A procedure sees calibration episodes $Z_1,Z_2,\dots$ one at a time.
It consists of a stopping time $\tau$, with respect to the filtration generated by an independent seed $U$ and the episodes, and a decision $\psi\in\{0,1\}$ measurable at $\tau$.
$\psi=1$ means certify.
For a randomized policy the outcome on an episode also depends on that episode's coin, and the filtration includes the coins of the episodes seen so far.
A fixed-sample procedure has $\tau=n$.

A procedure is \emph{$\delta$-valid} if $Q(\tau<\infty,\ \psi=1)\le\delta$ for every $Q\in\nullset$.
Validity is required for all distributions.
No assumption is placed on the backbone or on any risk score.

We write $L=\log(1/\delta)$ and
\begin{equation*}
\kl(p \,\|\, q) = p \log\frac{p}{q} + (1-p)\log\frac{1-p}{1-q},
\qquad
I_R = C\,\kl(R \,\|\, \alpha), \quad
I_C = \kl(C \,\|\, \gamma), \quad
I_{\min} = \min\{I_R,\, I_C\}.
\end{equation*}
For a deterministic policy, $I_R$ is the information one episode carries against ``$R\ge\alpha$''.
The factor $C$ appears because only autonomous episodes inform the risk.
$I_C$ is the information against ``$C\le\gamma$''.
For a randomized policy they measure the outcome $(D,W)$ alone, and the full episode can carry more; see Theorem~\ref{thm:rand}.
We use the elementary bound
\begin{equation*}
\kl(x \,\|\, y) \;\ge\; x \log\frac{1}{y} - \log 2 , \qquad x, y \in (0,1).
\end{equation*}

\section{Tools}\label{app:tools}

Four standard facts are used. Each is stated in the form needed later.

\begin{lemma}[Ville's inequality; \citealp{ville1939}]\label{lem:ville}
Let $(M_n)_{n\ge 0}$ be a nonnegative supermartingale with $M_0=1$. Then for every $\delta\in(0,1)$,
\begin{equation*}
P\Big(\sup_{n \ge 0} M_n \ge 1/\delta\Big) \le \delta .
\end{equation*}
\end{lemma}

\begin{lemma}[Change of measure]\label{lem:com}
Consider $K$ sources of observations.
At each step the procedure picks a source, using only the past and its seed, and receives an independent draw from it.
Let $P=(P_1,\dots,P_K)$ and $Q=(Q_1,\dots,Q_K)$ be two instances with $\KL(P_a\,\|\,Q_a)$ finite for all $a$.
Let $\tau$ be a stopping time with $\Ex_P[\tau]$ finite, $N_a$ the number of draws from source $a$ up to $\tau$, and $A$ an event decided at $\tau$.
Then
\begin{equation*}
\sum_{a=1}^{K} \Ex_P[N_a]\,\KL(P_a \,\|\, Q_a) \;\ge\; \kl\big(P(A) \,\|\, Q(A)\big).
\end{equation*}
With one source this reads $\Ex_P[\tau]\,\KL(P\,\|\,Q)\ge\kl(P(A)\,\|\,Q(A))$.
With i.i.d.\ draws from a mixture $\sum_g p_g P_g$ whose label $g$ is observed, the left side equals $\Ex_P[\tau]\sum_g p_g\,\KL(P_g\,\|\,Q_g)$.
\end{lemma}

\begin{proof}
Let $\ell_\tau$ be the log-likelihood ratio of the observations up to $\tau$ under $P$ versus $Q$.
The choice of source has the same conditional law under both instances, so only the draws contribute.
Wald's identity \citep{wald1945} gives $\Ex_P[\ell_\tau]=\sum_a \Ex_P[N_a]\,\KL(P_a\,\|\,Q_a)$.

The law of the data up to $\tau$ under $P$ has density $\exp(\ell_\tau)$ with respect to its law under $Q$.
So $\Ex_P[\ell_\tau]$ is the KL divergence between these two laws.
Under $Q$ the procedure may never stop, and non-termination counts as one more outcome of the stopped experiment.
The data-processing inequality, applied to the indicator of $A$, gives the claim.
This is Lemma~1 of \citet{kaufmann2016}.
\end{proof}

We use Lemma~\ref{lem:com} with two monotonicity facts.
$\kl(p\,\|\,q)$ is nondecreasing in $p$ on $[q,1]$.
It is nonincreasing in $q$ on $[0,p]$.

\begin{lemma}[Joint hitting time]\label{lem:hitting}
Let $K$ sequences be given.
Sequence $k$ is i.i.d.\ with mean $g_k>0$ and values in an interval of width $w_k$.
The sequences may depend on each other.
For levels $b_k\ge 0$ let $N_k$ be the first $n$ at which the partial sum of sequence $k$ reaches $b_k$, and let $N=\max_k N_k$.
Then for every $\eta>0$,
\begin{equation*}
\Ex[N] \;\le\; (1+\eta)\,\max_{k}\frac{b_k}{g_k} \;+\; 1 + K \;+\; \frac{(1+\eta)^2}{2\eta^2}\sum_{k=1}^{K}\frac{w_k^2}{g_k^2}.
\end{equation*}
\end{lemma}

\begin{proof}
Let $t_0$ be the smallest integer $\ge(1+\eta)\max_k b_k/g_k$.
For $t\ge t_0$ and each $k$ we have $t g_k-b_k\ge t g_k\,\eta/(1+\eta)$.
If $N_k>t$, the partial sum $S^{(k)}_t$ of sequence $k$ is below $b_k$.
Hoeffding's inequality gives
\begin{equation*}
P(N_k > t) \;\le\; P\big(S^{(k)}_t - t g_k < -(t g_k - b_k)\big) \;\le\; \exp\!\Big(-\frac{2\eta^2 g_k^2}{(1+\eta)^2 w_k^2}\, t\Big) \;=:\; e^{-a_k t}.
\end{equation*}
Now $\Ex[N]=\sum_{t\ge 0}P(N>t)\le t_0+\sum_k\sum_{t\ge t_0}\exp(-a_k t)\le t_0+\sum_k(1+1/a_k)$.
The last step uses $1/(1-e^{-a})\le 1+1/a$.
Finally $t_0\le(1+\eta)\max_k b_k/g_k+1$.
\end{proof}

\begin{lemma}[Exact test]\label{lem:exact}
After $n$ episodes of a frozen policy let $M$ be the number of autonomous diagnoses and $E$ the number of errors among them.
Let $F(\,\cdot\,;m,q)$ be the $\mathrm{Binomial}(m,q)$ distribution function.
Define
\begin{equation*}
p_R = \begin{cases} F(E;\, M,\, \alpha) & M \ge 1 \\ 1 & M = 0 \end{cases},
\qquad
p_C = 1 - F(M-1;\, n,\, \gamma),
\qquad
p = \max\{p_R,\, p_C\}.
\end{equation*}
Then $Q(p\le u)\le u$ for every $Q\in\nullset$ and every $u\in[0,1]$.
\end{lemma}

\begin{proof}
Let $Q\in\nullset$.
Suppose first that $C_Q>0$ and $R_Q>\alpha$.
Given the indicators $D_1,\dots,D_n$ with $M=m\ge 1$, the count $E$ is $\mathrm{Binomial}(m,R_Q)$, which stochastically dominates $\mathrm{Binomial}(m,\alpha)$.
The event $\{p_R\le u\}$ equals $\{E\le e_u\}$, where $e_u$ is the largest $e$ with $F(e;m,\alpha)\le u$.
So $Q(p_R\le u\mid M=m)\le F(e_u;m,\alpha)\le u$.

Otherwise $C_Q<\gamma$.
Then $M$ is $\mathrm{Binomial}(n,C_Q)$, which is dominated by $\mathrm{Binomial}(n,\gamma)$.
Since $p_C$ is nonincreasing in $M$, the event $\{p_C\le u\}$ equals $\{M\ge m_u\}$ for some $m_u$, and $Q(M\ge m_u)\le P_\gamma(M\ge m_u)\le u$.
In both cases $p$ is at least the component used.
\end{proof}

This is the calibration test of CROS \citep[its Theorem~1]{wu2026cros}.

\section{How Many Cases: One Frozen Policy}\label{app:single}\label{app:rate}

This appendix proves Theorem~\ref{main:single} of Section~\ref{sec:rate} and the validity of the planned looks in Table~\ref{tab:test-budget}.
At an interior $P$, the optimal first-order mean for almost-sure certification of one frozen deterministic policy is $L/I_{\min}$.
A randomized policy can be certified faster, at the rate of Theorem~\ref{thm:rand}.
Theorem~\ref{thm:second} gives explicit bounds at every $\delta$ for a test that does not know $R$ and $C$.

Fix a bet $\lambda\in[0,1/(1-\alpha))$ against the risk null and a bet $\mu\in[0,1/\gamma)$ against the coverage null.
Define the wealth processes
\begin{equation*}
M^{R,\lambda}_n = \prod_{i=1}^{n}\big(1 + \lambda\, D_i\,(\alpha - W_i)\big),
\qquad
M^{C,\mu}_n = \prod_{i=1}^{n}\big(1 + \mu\,(D_i - \gamma)\big).
\end{equation*}
Let $\Lambda$ and $\Lambda'$ be countable sets of bets with probability weights $\omega$ and $\omega'$.
Put $M^R_n=\sum_\lambda\omega_\lambda M^{R,\lambda}_n$ and $M^C_n=\sum_\mu\omega'_\mu M^{C,\mu}_n$.
The betting test certifies at the time
\begin{equation*}
N_\delta = \min\Big\{ n :\ \max_{m \le n} M^R_m \ge 1/\delta \ \text{ and } \ \max_{m \le n} M^C_m \ge 1/\delta \Big\}.
\end{equation*}
Tests of this kind are instances of testing by betting \citep{waudby2024}.

For a distribution with risk $R$ and coverage $C$, the per-episode growth rates and increment widths are
\begin{align*}
g_R(\lambda) &= C\big[R\log(1-\lambda(1-\alpha)) + (1-R)\log(1+\lambda\alpha)\big],
& w_R(\lambda) &= \log\frac{1+\lambda\alpha}{1-\lambda(1-\alpha)},\\
g_C(\mu) &= C\log(1+\mu(1-\gamma)) + (1-C)\log(1-\mu\gamma),
& w_C(\mu) &= \log\frac{1+\mu(1-\gamma)}{1-\mu\gamma}.
\end{align*}
The Kelly bets are $\lambda^\star=(\alpha-R)/(\alpha(1-\alpha))$ and $\mu^\star=(C-\gamma)/(\gamma(1-\gamma))$.
They give $1-\lambda^\star(1-\alpha)=R/\alpha$ and $1+\lambda^\star\alpha=(1-R)/(1-\alpha)$, hence $g_R(\lambda^\star)=I_R$.
In the same way $g_C(\mu^\star)=I_C$.
By Gibbs' inequality $g_R\le I_R$ and $g_C\le I_C$ for all bets.

\begin{theorem}[One frozen policy]\label{thm:single}
Fix $\alpha,\gamma,\delta\in(0,1)$.
\begin{thmparts}
\item \emph{Validity.} For any bet sets and weights, $Q(N_\delta<\infty)\le\delta$ for every $Q\in\nullset$.
\item \emph{Sample size.} Let $P$ be interior. For any $\lambda\in\Lambda$ and $\mu\in\Lambda'$ with $g_R(\lambda)>0$ and $g_C(\mu)>0$, and any $\eta>0$,
\begin{equation*}
\Ex_P[N_\delta] \;\le\; (1+\eta)\,\max\Big\{\frac{L + \log(1/\omega_\lambda)}{g_R(\lambda)},\ \frac{L + \log(1/\omega'_\mu)}{g_C(\mu)}\Big\} \;+\; 3 \;+\; \frac{(1+\eta)^2}{2\eta^2}\Big(\frac{w_R(\lambda)^2}{g_R(\lambda)^2} + \frac{w_C(\mu)^2}{g_C(\mu)^2}\Big).
\end{equation*}
With the single Kelly pair this reads $\Ex_P[N_\delta]\le(1+\eta)L/I_{\min}+c_\eta$, where $c_\eta$ depends on $\eta$ and $P$ but not on $\delta$.
\item \emph{Lower bound.} Let the policy be deterministic, let $P$ be interior and $\beta<1-\delta$. Every $\delta$-valid procedure with $P(\tau<\infty,\ \psi=1)\ge 1-\beta$ satisfies
\begin{equation*}
\Ex_P[\tau] \;\ge\; \frac{\kl(1-\beta \,\|\, \delta)}{I_{\min}} \;\ge\; \frac{(1-\beta)\,L - \log 2}{I_{\min}}.
\end{equation*}
If the procedure certifies $P$-almost surely, then $\Ex_P[\tau]\ge L/I_{\min}$.
For a randomized policy this bound can fail. The counterexample and the correct rate are given in Appendix~\ref{app:randomized}.
\item \emph{Optimality without knowing $R$ and $C$.} Let $\Lambda$ be dense in $[0,1/(1-\alpha))$ and $\Lambda'$ dense in $[0,1/\gamma)$, with all weights positive. Then for every interior $P$,
\begin{equation*}
\lim_{\delta \to 0} \frac{\Ex_P[N_\delta]}{\log(1/\delta)} = \frac{1}{I_{\min}} .
\end{equation*}
For a deterministic policy, (c) shows that no procedure has a better rate. For a randomized policy the limit still holds for this test, which uses only the outcomes $(D,W)$, and the complete-episode test of Theorem~\ref{thm:rand} can be faster.
\end{thmparts}
\end{theorem}

\begin{proof}[Proof of (a)]
Fix $Q\in\nullset$.
Suppose $C_Q>0$ and $R_Q>\alpha$.
For each $\lambda$ the factor $1+\lambda D(\alpha-W)$ is at least $1-\lambda(1-\alpha)>0$.
Its conditional mean given the past is $1+\lambda C_Q(\alpha-R_Q)\le 1$.

So each $M^{R,\lambda}$ is a nonnegative supermartingale started at $1$, and so is the mixture $M^R$.
On the event $N_\delta<\infty$ we have $\sup_n M^R_n\ge 1/\delta$.
Lemma~\ref{lem:ville} bounds its probability by $\delta$.

Otherwise $C_Q<\gamma$.
The factor $1+\mu(D-\gamma)$ is positive with mean $1+\mu(C_Q-\gamma)\le 1$.
The same argument applies to $M^C$.
\end{proof}

\begin{proof}[Proof of (b)]
Since $M^R_n\ge\omega_\lambda M^{R,\lambda}_n$, the risk condition in $N_\delta$ holds once $\log M^{R,\lambda}_n\ge L+\log(1/\omega_\lambda)$.
The coverage condition holds once $\log M^{C,\mu}_n\ge L+\log(1/\omega'_\mu)$.

The process $\log M^{R,\lambda}_n$ is a sum of i.i.d.\ terms with mean $g_R(\lambda)$.
Each term is one of $\log(1-\lambda(1-\alpha))$, $0$, $\log(1+\lambda\alpha)$, so it lies in an interval of width $w_R(\lambda)$.
The process $\log M^{C,\mu}_n$ is a sum of i.i.d.\ terms with mean $g_C(\mu)$ and width $w_C(\mu)$.
Lemma~\ref{lem:hitting} with $K=2$ gives the bound.
\end{proof}

\begin{proof}[Proof of (c)]
Assume $\Ex_P[\tau]$ is finite, otherwise there is nothing to prove.
Let $A=\{\tau<\infty,\ \psi=1\}$.
The policy is deterministic, so $D$ and $W$ are functions of the episode.
For small $\varepsilon>0$ define $Q_\varepsilon$ by its density with respect to $P$ on one episode:
\begin{equation*}
\frac{dQ_\varepsilon}{dP} = \Big(\frac{\alpha+\varepsilon}{R}\Big)^{W}\Big(\frac{1-\alpha-\varepsilon}{1-R}\Big)^{1-W} \ \text{ if } D = 1, \qquad \frac{dQ_\varepsilon}{dP} = 1 \ \text{ if } D = 0 .
\end{equation*}
Under $Q_\varepsilon$ the coverage is still $C$ and the risk is $\alpha+\varepsilon$.
So $Q_\varepsilon$ is a distribution of episodes in $\nullset$, and $Q_\varepsilon(A)\le\delta$.
Also $\KL(P\,\|\,Q_\varepsilon)=C\,\kl(R\,\|\,\alpha+\varepsilon)$.

Lemma~\ref{lem:com} and the monotonicity of $\kl$ give $\Ex_P[\tau]\,C\,\kl(R\,\|\,\alpha+\varepsilon)\ge\kl(P(A)\,\|\,Q_\varepsilon(A))\ge\kl(1-\beta\,\|\,\delta)$.
Letting $\varepsilon\to 0$ yields $\Ex_P[\tau]\,I_R\ge\kl(1-\beta\,\|\,\delta)$.

Next define $Q'_\varepsilon$ by the density $((\gamma-\varepsilon)/C)^{D}((1-\gamma+\varepsilon)/(1-C))^{1-D}$.
Under $Q'_\varepsilon$ the coverage is $\gamma-\varepsilon$.
The conditional law of the episode given $D$ is unchanged, so the risk is still $R$.
Hence $Q'_\varepsilon\in\nullset$ and $\KL(P\,\|\,Q'_\varepsilon)=\kl(C\,\|\,\gamma-\varepsilon)$.

The same steps give $\Ex_P[\tau]\,I_C\ge\kl(1-\beta\,\|\,\delta)$.
The two inequalities together give the first claim.
The second inequality is the elementary bound on $\kl$.
If $P(A)=1$ then $\kl(1\,\|\,q)=\log(1/q)\ge L$.
\end{proof}

\begin{proof}[Proof of (d)]
By (b), for every $(\lambda,\mu)\in\Lambda\times\Lambda'$ with positive weights and $g_R(\lambda),g_C(\mu)>0$, and every $\eta>0$,
\begin{equation*}
\limsup_{\delta\to0}\frac{\Ex_P[N_\delta]}{L} \;\le\; \frac{1+\eta}{\min\{g_R(\lambda),\ g_C(\mu)\}} .
\end{equation*}
The functions $g_R$ and $g_C$ are continuous and reach $I_R$ and $I_C$ at the Kelly bets.
By density the minimum can be taken arbitrarily close to $I_{\min}$.
Then let $\eta\to 0$.

For the reverse inequality, (b) shows $N_\delta$ is finite $P$-almost surely.
So the test certifies almost surely.
It uses only the outcomes $(D_i,W_i)$, which are i.i.d.\ with a law fixed by $R$ and $C$.
As a procedure on such sequences it is $\delta$-valid for every outcome law with $R\ge\alpha$ or $C\le\gamma$, by the proof of (a).
The proof of (c), applied to outcome laws, gives $\Ex_P[N_\delta]\ge L/I_{\min}$, whether or not the policy is randomized.
\end{proof}

\begin{corollary}[Planned looks]\label{cor:looks}
Fix sample sizes $n_1<\dots<n_m$ and levels $\delta_1+\dots+\delta_m\le\delta$.
At look $i$ compute the exact p-value of Lemma~\ref{lem:exact} on the first $n_i$ episodes.
Certify at the first look with $p\le\delta_i$.
This procedure is $\delta$-valid.
\end{corollary}

\begin{proof}
Fix $Q\in\nullset$.
By Lemma~\ref{lem:exact} the look-$i$ p-value is at most $\delta_i$ with probability at most $\delta_i$.
A union bound over the $m$ looks gives $\delta$.
\end{proof}

\begin{corollary}[Fixed sample]\label{cor:fixed}
For a deterministic policy at an interior $P$, a $\delta$-valid test with power at least $1-\beta>\delta$ at a fixed $n$ requires
\[
 n\ge \frac{\kl(1-\beta\|\delta)}{I_{\min}}\ge\frac{(1-\beta)L-\log 2}{I_{\min}} .
\]
For the exact outcome test of Lemma~\ref{lem:exact}, let $n_\beta(\delta)$ be the first $n$ with power at least $1-\beta$. For any fixed $0<\beta<1$ and interior outcome law, $n_\beta(\delta)/L\to 1/I_{\min}$ as $\delta\to0$.
\end{corollary}

\begin{proof}
The lower bound is Theorem~\ref{thm:single}(c) with $\tau=n$. For the exact test, a binomial tail in the direction away from its mean, with endpoint $j$ in $m$ trials and null parameter $a$, lies between $e^{-m\kl(j/m\|a)}/(m+1)$ and $e^{-m\kl(j/m\|a)}$. The upper bound is Chernoff's. For the lower bound retain the mass at $j$ and change the parameter from $j/m$, under which $j$ is a mode, to $a$. Almost surely $M/n\to C$ and $E/M\to R$, so eventually both tails are in these directions. Hence $-n^{-1}\log p_R\to I_R$, $-n^{-1}\log p_C\to I_C$ and $-n^{-1}\log\max(p_R,p_C)\to I_{\min}$ almost surely.

For $0<\varepsilon<1$ the power at $n=\lceil(1+\varepsilon)L/I_{\min}\rceil$ therefore tends to one. If some sequence of smaller budgets $n\le(1-\varepsilon)L/I_{\min}$ retained power at least $1-\beta$ as $\delta\to0$, then $n$ would have to diverge since the exact $p$-value has a positive minimum at each fixed $n$. Along this sequence the same convergence implies power tending to zero, a contradiction. This argument allows power to fluctuate with integer $n$.
\end{proof}

\subsection{Second-Order Terms}\label{app:second-order}

Theorem~\ref{thm:single}(d) holds only in the limit $\delta\to 0$.
A continuous mixture of bets gives explicit bounds at every $\delta$.
It loses at most $\tfrac12\log n$ plus a constant in log-wealth.
This costs at most $(\log L)/(2I_{\min})+O(1)$ episodes when one constraint is the bottleneck, and at most $O(\sqrt L)$ episodes in general.
At a tie even the oracle rule pays a term of order $\sqrt L$.

Let $M_n$ be the number of autonomous diagnoses among the first $n$ episodes and $E_n$ the number of errors among them.
Put
\begin{equation*}
\mathcal M^R_n = \frac{1}{\alpha}\int_0^{\alpha} \Big(\frac{q}{\alpha}\Big)^{E_n}\Big(\frac{1-q}{1-\alpha}\Big)^{M_n-E_n} dq,
\qquad
\mathcal M^C_n = \frac{1}{1-\gamma}\int_{\gamma}^{1} \Big(\frac{q}{\gamma}\Big)^{M_n}\Big(\frac{1-q}{1-\gamma}\Big)^{n-M_n} dq .
\end{equation*}
For $q\in(0,\alpha)$ the risk integrand is the wealth $M^{R,\lambda}_n$ of Theorem~\ref{thm:single} with the bet $\lambda=(\alpha-q)/(\alpha(1-\alpha))$.
For $q\in(\gamma,1)$ the coverage integrand is $M^{C,\mu}_n$ with $\mu=(q-\gamma)/(\gamma(1-\gamma))$.
Both integrals are incomplete beta functions.
Let $\tilde N_\delta$ be the first $n$ at which both have reached $1/\delta$ at some time up to $n$.
Mixtures of this kind are studied by \citet{howard2021}.

For $R\in(0,\alpha)$ and $C\in(\gamma,1)$ put
\begin{equation*}
\ell^R_n = E_n \log\frac{R}{\alpha} + (M_n - E_n)\log\frac{1-R}{1-\alpha},
\qquad
\ell^C_n = M_n \log\frac{C}{\gamma} + (n - M_n)\log\frac{1-C}{1-\gamma}.
\end{equation*}
These are the log-wealths of the Kelly bets.
When $R$ and $C$ are the true values, their increments have means $I_R$ and $I_C$ and widths $w_R=w_R(\lambda^\star)$ and $w_C=w_C(\mu^\star)$.
For a point $p$ inside an interval $[a,b]\subset[0,1]$ put
\begin{equation*}
\vartheta = \tfrac12 \min\{p,\ 1-p,\ p-a,\ b-p\}, \qquad
\varrho = \min\{p-\vartheta,\ 1-p-\vartheta\}, \qquad
c(p; a, b) = \log\frac{b-a}{2\vartheta} + \frac{\vartheta^2}{2\varrho^2},
\end{equation*}
and write $c_R=c(R;0,\alpha)$ and $c_C=c(C;\gamma,1)$.

\begin{theorem}[Second-order terms]\label{thm:second}
Fix $\alpha,\gamma,\delta\in(0,1)$.
\begin{thmparts}
\item \emph{Validity.} $Q(\tilde N_\delta<\infty)\le\delta$ for every $Q\in\nullset$.
\item \emph{Pathwise regret.} For every $R\in(0,\alpha)$, every $C\in(\gamma,1)$, every sequence of outcomes and every $n\ge 0$,
\begin{equation*}
\log \mathcal M^R_n \;\ge\; \ell^R_n - \tfrac12 \log(M_n + 1) - c_R,
\qquad
\log \mathcal M^C_n \;\ge\; \ell^C_n - \tfrac12 \log(n + 1) - c_C .
\end{equation*}
\item \emph{Explicit expected time.} Let $P$ be interior, with $R$ and $C$ its risk and coverage, and put $I=I_{\min}$, $c=\max\{c_R,c_C\}$ and $w=\max\{w_R,w_C\}$. Let $n_0$ be the smallest integer $n\ge 1$ with $n+1\ge 1/I$ and $nI\ge L+c+\tfrac12\log(n+1)$. Then
\begin{equation*}
\Ex_P[\tilde N_\delta] \;\le\; n_0 + 2 + \frac{2w\sqrt{\pi n_0}}{I} + \frac{8w^2}{I^2}.
\end{equation*}
Since $n_0=(L+\tfrac12\log L)/I+O(1)$, this gives $\Ex_P[\tilde N_\delta]\le L/I_{\min}+O(\sqrt L)$.
\item \emph{One bottleneck.} If $P$ is interior and $I_R\neq I_C$, then $\Ex_P[\tilde N_\delta]\le L/I_{\min}+(\log L)/(2I_{\min})+O(1)$.
\end{thmparts}
In (c) and (d), $\delta\to 0$ and the constants depend on $\alpha$, $\gamma$, $R$ and $C$ only.
\end{theorem}

\begin{proof}[Proof of (a)]
For each $q$ the integrand is a nonnegative supermartingale under the matching null, by the proof of Theorem~\ref{thm:single}(a).
By Fubini's theorem so is the integral, and it starts at $1$.
Lemma~\ref{lem:ville} then applies as in Theorem~\ref{thm:single}(a).
\end{proof}

\begin{proof}[Proof of (b)]
Take the risk case.
Write $m=M_n$, $e=E_n$ and $\ell(q)=e\log q+(m-e)\log(1-q)$, and let $p=R$ and $[a,b]=[0,\alpha]$, with $\vartheta$ and $\varrho$ as above.
The interval $[p-\vartheta,p+\vartheta]$ lies in $[a,b]$, and its points are at distance at least $\varrho$ from $0$ and from $1$.
There $\ell''(q)\ge-m/\varrho^2$, so Taylor's theorem gives $\ell(p+u)\ge\ell(p)+\ell'(p)u-mu^2/(2\varrho^2)$ for $|u|\le\vartheta$.

Restrict the integral to $|u|\le\vartheta/\sqrt{m+1}$.
There the quadratic term is at least $-\vartheta^2/(2\varrho^2)$, and the average of $\exp(\ell'(p)u)$ over this symmetric interval is at least $1$, because $\cosh\ge 1$.
Hence
\begin{equation*}
\mathcal M^R_n \;\ge\; \frac{1}{b-a}\cdot\frac{2\vartheta}{\sqrt{m+1}}\cdot e^{-\vartheta^2/(2\varrho^2)}\cdot e^{\ell(p)-\ell(\alpha)} ,
\end{equation*}
and $\ell(p)-\ell(\alpha)=\ell^R_n$.
Taking logarithms gives the claim, also when $m=0$.
The coverage case is the same with $n$ trials, $M_n$ successes, $p=C$ and $[a,b]=[\gamma,1]$.
\end{proof}

\begin{proof}[Proof of (c)]
If $\tilde N_\delta>n$, one of the two mixtures is below $1/\delta$ at time $n$, so by (b) its oracle sum is below $L+c+\tfrac12\log(n+1)$.
For $n\ge n_0$ and each $k\in\{R,C\}$,
\begin{equation*}
n I_k - L - c - \tfrac12\log(n+1) \;\ge\; I(n - n_0) - \tfrac12\log\frac{n+1}{n_0+1} \;\ge\; \tfrac{I}{2}\,(n - n_0),
\end{equation*}
by the definition of $n_0$, $\log(1+x)\le x$ and $n_0+1\ge 1/I$.
Hoeffding's inequality and a union bound over the two sums give
\begin{equation*}
P(\tilde N_\delta > n) \;\le\; 2\exp\Big(-\frac{I^2 (n - n_0)^2}{2 n w^2}\Big), \qquad n \ge n_0 .
\end{equation*}
With $x=n-n_0$ and $a_0=I^2/(2w^2)$, the function $x\mapsto\exp(-a_0x^2/(n_0+x))$ decreases, so its sum over $x=0,1,2,\dots$ is at most $1$ plus its integral.
On $[0,n_0]$ use $x^2/(n_0+x)\ge x^2/(2n_0)$, and on $[n_0,\infty)$ use $x^2/(n_0+x)\ge x/2$.
The two integrals are at most $w\sqrt{\pi n_0}/I$ and $4w^2/I^2$.
So $\Ex[\tilde N_\delta]=\sum_{n\ge 0}P(\tilde N_\delta>n)\le n_0+2\big(1+w\sqrt{\pi n_0}/I+4w^2/I^2\big)$.

For the expansion of $n_0$, let $L$ be large enough that $L\ge 1$ and $L\ge 2I$.
Every $n$ with $nI\ge L+c+\tfrac12\log(n+1)$ then has $n+1\ge 1/I$, and $n_0\ge 2$.
So the second condition fails at $n_0-1$, which gives $n_0I<L+c+I+\tfrac12\log n_0$.
Since $\log n_0\le In_0+\log(1/I)$, this implies $n_0<2\big(L+c+I+\tfrac12\log(1/I)\big)/I$, and therefore $\log n_0\le\log L+O(1)$.
Together with $n_0I\ge L+c+\tfrac12\log(n_0+1)$ and $n_0\ge L/I$, we get $n_0=(L+\tfrac12\log L)/I+O(1)$.
\end{proof}

\begin{proof}[Proof of (d)]
For $k\in\{R,C\}$ let $T_k$ be the first $n$ with $\ell^k_n\ge L+c_k+\tfrac12\log(n+1)$.
By (b), mixture $k$ has reached $1/\delta$ by time $T_k$, so $\tilde N_\delta\le\max\{T_R,T_C\}$.
The sum $\ell^k_n$ has i.i.d.\ increments with mean $I_k$ in an interval of width $w_k$.
By Hoeffding's inequality $P(T_k>n)$ decays geometrically in $n$, so $\Ex[T_k]<\infty$.
Let $u_k$ be the largest increment of $\ell^k$.
The boundary is positive at $n=0$ and nondecreasing, and the sum is below it at time $T_k-1$.
So at time $T_k$ the sum exceeds the boundary by less than $u_k$.
Wald's identity and Jensen's inequality give
\begin{equation*}
I_k\,\Ex[T_k] \;\le\; L + c_k + u_k + \tfrac12\log\big(\Ex[T_k] + 1\big).
\end{equation*}
Write $t=\Ex[T_k]$.
Since $\log(t+1)\le I_k(t+1)+\log(1/I_k)$, the display gives $t\le 2L/I_k+O(1)$.
Then $\log(t+1)\le\log L+O(1)$, and the display gives $\Ex[T_k]\le L/I_k+(\log L)/(2I_k)+O(1)$.

Let $T_{\mathrm{slow}}$ be the time of the constraint with the smaller rate $I_{\mathrm{slow}}$, and $T_{\mathrm{fast}}$ the other, with rate $I_{\mathrm{fast}}$.
Write $c_{\mathrm{fast}}$ for the constant $c_k$ of the fast constraint.
Fix $a$ with $1/I_{\mathrm{fast}}<a<1/I_{\mathrm{slow}}$, and put $m=\lfloor aL\rfloor$.
For all real $x$ and $y$, $\max\{x,y\}\le y+(x-m)_++(m-y)_+$, so
\begin{equation*}
\Ex\big[\max\{T_{\mathrm{slow}}, T_{\mathrm{fast}}\}\big] \;\le\; \Ex[T_{\mathrm{slow}}] + \Ex\big[(T_{\mathrm{fast}} - m)_+\big] + \Ex\big[(m - T_{\mathrm{slow}})_+\big].
\end{equation*}

\emph{The second term.}
For $n\ge m$ we have $L\le(n+1)/a$.
So the mean of the fast sum exceeds its boundary by at least $n(I_{\mathrm{fast}}-1/a)-1/a-c_{\mathrm{fast}}-\tfrac12\log(n+1)$.
For large $L$ this is at least $\rho n$ for all $n\ge m$, with $\rho=(I_{\mathrm{fast}}-1/a)/2>0$.
Hoeffding's inequality then gives $P(T_{\mathrm{fast}}>n)\le\exp(-2\rho^2n/w^2)$ for $n\ge m$.
The second term is the sum of these probabilities over $n\ge m$, so it is at most $\exp(-2\rho^2m/w^2)/(1-\exp(-2\rho^2/w^2))$, which tends to $0$.

\emph{The third term.}
The boundary of the slow sum is at least $L$.
So if $T_{\mathrm{slow}}<m$, the slow sum is at least $L$ at some time $j<m$.
For such $j$ its mean $jI_{\mathrm{slow}}$ is at most $aI_{\mathrm{slow}}L$, which is below $L$ by at least $(1-aI_{\mathrm{slow}})L$.
Hoeffding's inequality bounds the probability that the slow sum is at least $L$ at time $j$ by $\exp(-2(1-aI_{\mathrm{slow}})^2L/(aw^2))$.
Hence the third term is at most $m\,P(T_{\mathrm{slow}}<m)\le m^2\exp(-2(1-aI_{\mathrm{slow}})^2L/(aw^2))$, which tends to $0$.

So $\Ex[\tilde N_\delta]\le\Ex[T_{\mathrm{slow}}]+o(1)$, and the bound on $\Ex[T_{\mathrm{slow}}]$ gives (d).
\end{proof}

\begin{proposition}[Ties for the oracle rule]\label{prop:ties}
Let $P$ be interior with $I_R=I_C=I$.
Let $T_R$ and $T_C$ be the first times at which $\ell^R_n$ and $\ell^C_n$ reach $L$, and let $\sigma_d^2$ be the variance of the difference of their increments on one episode.
Then $\sigma_d>0$ and, as $\delta\to 0$,
\begin{equation*}
\Ex\big[\max\{T_R, T_C\}\big] \;=\; \frac{L}{I} + \frac{\sigma_d}{\sqrt{2\pi}\, I^{3/2}}\,\sqrt{L} + o(\sqrt L) .
\end{equation*}
\end{proposition}

Ties occur.
If $\kl(R\,\|\,\alpha)<\log(1/\gamma)$, then $I_R>I_C$ as $C\to\gamma$ and $I_R<I_C$ as $C\to 1$, so some $C$ in between gives a tie.

\begin{proof}
Write $X^R$ and $X^C$ for the increments of $\ell^R$ and $\ell^C$ on one episode.
$X^C$ takes the same value on the two autonomous outcomes, wrong and right, while $X^R$ takes two different values there, and both outcomes have positive probability.
So $X^R-X^C$ is not constant, and $\sigma_d>0$.

\emph{Step 1, moments of $T_k$.}
Fix $k\in\{R,C\}$.
Let $u_k$ be the largest increment of $\ell^k$ and $\sigma_k^2$ the variance of its increments, and let $\zeta^k_n=\ell^k_n-nI$, a martingale with bounded increments.
By Hoeffding's inequality $\Ex[T_k]$ is finite.
At time $T_k$ the sum $\ell^k$ lies in the interval from $L$ to $L+u_k$, so Wald's identity gives $\Ex[T_k]=L/I+O(1)$.
Moreover
\begin{equation*}
I\,\big(T_k - L/I\big) \;=\; \big(\ell^k_{T_k} - L\big) - \zeta^k_{T_k} ,
\end{equation*}
and Wald's second identity \citep[see][]{chow1971} gives $\Ex[(\zeta^k_{T_k})^2]=\sigma_k^2\,\Ex[T_k]$.
Hence $\Ex[(T_k-L/I)^2]\le 2(u_k^2+\sigma_k^2\,\Ex[T_k])/I^2=O(L)$.

\emph{Step 2, from $T_k$ to a fixed time.}
Let $n_L=\lfloor L/I\rfloor$.
For stopping times $T'\le T''$ with finite means, the stopped martingale has bounded second moments, so optional sampling applies and $\Ex[(\zeta^k_{T''}-\zeta^k_{T'})^2]=\sigma_k^2\,\Ex[T''-T']$.
Take $T'=\min\{T_k,n_L\}$ and $T''=\max\{T_k,n_L\}$.
Then
\begin{equation*}
\Ex\big[(\zeta^k_{T_k} - \zeta^k_{n_L})^2\big] \;=\; \sigma_k^2\,\Ex|T_k - n_L| \;\le\; \sigma_k^2\Big(1 + \sqrt{\Ex\big[(T_k - L/I)^2\big]}\Big) \;=\; O(\sqrt L),
\end{equation*}
so $\Ex|\zeta^k_{T_k}-\zeta^k_{n_L}|=O(L^{1/4})$.

\emph{Step 3, the fixed time.}
$\zeta^R_n-\zeta^C_n$ is a sum of $n$ i.i.d.\ centred bounded terms with variance $\sigma_d^2$.
Divided by $\sqrt n$ it is asymptotically normal, by the central limit theorem, and its second moment is $\sigma_d^2$ for every $n$, so these normalised sums are uniformly integrable.
Hence $\Ex|\zeta^R_n-\zeta^C_n|=\sigma_d\sqrt{2n/\pi}\,(1+o(1))$.

\emph{Step 4.}
By the display of Step~1, $I(T_R-T_C)$ differs from $\zeta^C_n-\zeta^R_n$ at $n=n_L$ by at most the two overshoots plus the two differences bounded in Step~2.
So
\begin{equation*}
I\,\Ex|T_R - T_C| \;=\; \Ex\big|\zeta^R_{n_L} - \zeta^C_{n_L}\big| + O(L^{1/4}) \;=\; \sigma_d\sqrt{\frac{2L}{\pi I}} + o(\sqrt L).
\end{equation*}
Since $\max\{x,y\}=(x+y)/2+|x-y|/2$, Steps~1 and~4 give $\Ex[\max\{T_R,T_C\}]=L/I+O(1)+\sigma_d\sqrt L/(\sqrt{2\pi}\,I^{3/2})+o(\sqrt L)$.
\end{proof}

\begin{remark}[What stays open]\label{rem:second-open}
At a tie, Proposition~\ref{prop:ties} gives an excess of order $\sqrt L$ for the oracle rule that waits for both Kelly log-wealths to cross $L$. The optimal second-order term among all valid tests remains open.
A pointwise lower bound of order $\log L$ also needs a uniformity requirement, because a mixture with an atom at the true $(R,C)$ has bounded regret there.
\end{remark}

\begin{remark}[Numbers]\label{rem:second-numbers}
At $(R,C)=(0.169,0.788)$ risk is the bottleneck, with $I_R=0.0150$ and $I_C=0.0197$.
Over $2{,}000$ runs the mixture test stopped after $309$, $604$ and $1{,}097$ episodes on average at $\delta=0.05$, $10^{-3}$ and $10^{-6}$.
On the same episodes oracle Kelly bets took $246$, $513$ and $987$, and $L/I_{\min}$ is $200$, $460$ and $920$.
Not knowing $R$ and $C$ thus cost $26\%$ at $\delta=0.05$ and $11\%$ at $\delta=10^{-6}$.
The explicit bound of Theorem~\ref{thm:second}(c) is $11{,}742$ at $\delta=0.05$, so that bound is far from sharp.
At the boundary laws $R=\alpha$ and $C=\gamma$ the mixture test certified in $4.0\%$ and $4.3\%$ of $4{,}000$ runs within $6{,}000$ episodes.
For Proposition~\ref{prop:ties}, take the tie at $\alpha=0.40$, $\gamma=0.50$, $R=0.10$ and $C=0.790$.
For $L$ from $25$ to $1{,}600$, half the simulated mean of $|T_R-T_C|$ was $0.98$ to $1.02$ times the $\sqrt L$ term.
\end{remark}

\section{Which Policy: Certifiable Designs and When to Start}\label{app:policy}\label{app:levers-policy}

This appendix proves the results of Section~\ref{sec:policy}.
Throughout, $\alpha,\gamma\in(0,1)$, $L=\log(1/\delta)$, and $\kl$ is the Bernoulli divergence.
For a randomized policy, $\bar D$ and $\bar W$ are the probabilities of diagnosing and of diagnosing wrongly given the episode (Appendix~\ref{app:randomized}); for a deterministic policy they are $D$ and $W$.
The calculations below use the clinical targets unless stated otherwise. The final example can be reproduced with \texttt{analysis/check\_start\_rule.py}.

\begin{corollary}[Certifiable designs]\label{cor:design}
Fix $n$ and $\beta\in(0,1-\delta)$.
\begin{thmparts}
\item If $P$ is interior and a $\delta$-valid procedure with $\tau\le n$ certifies a deterministic policy with probability at least $1-\beta$ under $P$, then $I_{\min}(P)\ge\kl(1-\beta\|\delta)/n$. With complete episodes the same holds for a randomized policy with $\bar I_{\min}$ in place of $I_{\min}$.
\item As $R\uparrow\alpha$, $\kl(R\|\alpha)=\frac{(\alpha-R)^2}{2\alpha(1-\alpha)}(1+O(\alpha-R))$, and as $C\downarrow\gamma$, $\kl(C\|\gamma)=\frac{(C-\gamma)^2}{2\gamma(1-\gamma)}(1+O(C-\gamma))$.
\item Let $P$ make the policy safe with $R=\alpha$, and let some episode $z^\ast$ have $\bar W(z^\ast)>\alpha\bar D(z^\ast)$, which for a deterministic policy means that it diagnoses $z^\ast$ wrongly; or let $C=\gamma$, and let some episode $z^\ast$ have $\bar D(z^\ast)<\gamma$, which for a deterministic policy means that it defers on $z^\ast$. Then every $\delta$-valid procedure, on outcomes or on complete episodes, certifies under $P$ with probability at most $\delta$.
\end{thmparts}
\end{corollary}

\begin{proof}
(a) $\Ex_P[\tau]\le n$, and Theorem~\ref{thm:single}(c), which needs $P$ interior, gives $\Ex_P[\tau]\ge\kl(1-\beta\|\delta)/I_{\min}$; for randomized policies, use Theorem~\ref{thm:rand}(d).
(b) $\kl(\cdot\|\alpha)$ and its derivative vanish at $\alpha$, and its second derivative there is $1/(\alpha(1-\alpha))$; the same holds at $\gamma$.
(c) Let $Q_\varepsilon=(1-\varepsilon)P+\varepsilon\,\delta_{z^\ast}$ for $\varepsilon\in(0,1)$.
In the first case $\Ex_P[\bar W-\alpha\bar D]=C(R-\alpha)=0$, so $\Ex_{Q_\varepsilon}[\bar W-\alpha\bar D]=\varepsilon(\bar W(z^\ast)-\alpha\bar D(z^\ast))>0$ and the selective risk under $Q_\varepsilon$ exceeds $\alpha$; in the second the coverage is $(1-\varepsilon)\gamma+\varepsilon\bar D(z^\ast)<\gamma$. So $Q_\varepsilon$ makes the policy unsafe.
The coins have the same law under both, so the laws of $t$ episodes with their coins under $P$ and $Q_\varepsilon$ differ by at most $t\varepsilon$ in total variation, and so do the laws of any observations computed from them.
Hence $P(\tau\le t,\psi=1)\le Q_\varepsilon(\tau\le t,\psi=1)+t\varepsilon\le\delta+t\varepsilon$.
Let $\varepsilon\to0$ and then $t\to\infty$.
\end{proof}

Part (a) needs $P$ to be interior, as Theorem~\ref{thm:single}(c) does: its proof moves $P$ to a nearby distribution under which the policy is unsafe, and a constraint that no distribution can violate offers no such move.
A policy that always diagnoses has $C=1$ under every distribution, so its coverage cannot fail.
Take $\alpha=0.25$, $\gamma=0.99$ and $\delta=0.05$, and the test that looks at 11 cases and certifies when all 11 diagnoses are correct.
It is valid, since every distribution that makes the policy unsafe has error rate at least $0.25$ and certifies with probability at most $0.75^{11}=0.042$, and at an error rate of $0.005$ its power is $0.995^{11}=0.946$.
Yet $I_{\min}=I_C=\kl(1\|0.99)=0.0101$, far below the $\kl(0.9\|0.05)/11=0.216$ that (a) would require.
For a deterministic policy, an interior $P$ gives positive probability to cases that the policy defers and to cases that it diagnoses wrongly, so both constraints can fail and the bound holds.
A randomized policy can be interior with a constraint that cannot fail: one that diagnoses every case with probability $0.8$ has coverage $0.8$ under every distribution, so at $\gamma=0.7$ its coverage constraint always holds.
Theorem~\ref{thm:rand} then drops that side, with $\bar I_C=\infty$, and the bound of (a) with $\bar I_{\min}$ holds as stated.

By (a), a fixed-sample test that certifies a deterministic policy within $n$ cases with power $1-\beta$ under an interior $P$ needs $I_{\min}\ge\kl(1-\beta\|\delta)/n$, which is about $(1-\beta)L/n$ for small $\delta$; for a randomized policy observed with complete episodes, the same holds with $\bar I_{\min}$ in place of $I_{\min}$.
For a specified test and power target, write $n_\beta$ for the first sample size attaining that power and $\kappa=n_\beta I_{\min}/L$. We use $b=\kappa L/n$ as a planning threshold. A value of $\kappa$ estimated for one policy need not apply to another, and power at a particular $n$ should be checked directly because binomial tests are discrete.
For deterministic policies at $\delta=0.05$ and power $0.9$, part (a) gives $\kappa\ge\kl(0.9\|0.05)/L=0.79$. The exact one-look test gives $\kappa=1.45$ for DET and $1.47$ for SINGLE (Table~\ref{tab:app-loss}), and values between 1.41 and 1.71 over the 40 policies of Figure~\ref{fig:scaling}.
By (b), the threshold $I_{\min}\ge c$ requires margins $\alpha-R\ge\sqrt{2\alpha(1-\alpha)c/C}\,(1+o(1))$ and $C-\gamma\ge\sqrt{2\gamma(1-\gamma)c}\,(1+o(1))$; at $c=L/367$ and $C=0.78$ these are 0.063 and 0.059.

\begin{remark}[Development data]\label{rem:dev}
Let $\hat C$ be coverage on $S$ development cases and $\hat R$ the error fraction among answered cases, setting $\hat R=1$ when there are no answers. We use the one-sided estimates
\[
\hat I_R=\begin{cases}
\hat C\,\kl(\hat R\|\alpha),&\hat C>0,\ \hat R<\alpha,\\
0,&\text{otherwise},
\end{cases}
\qquad
\hat I_C=\begin{cases}
\kl(\hat C\|\gamma),&\hat C>\gamma,\\
0,&\text{otherwise}.
\end{cases}
\]
At a fixed interior $P$, both strict inequalities hold with probability tending to one, so the truncation leaves the following limits unchanged.
Asymptotically $\hat C$ and $\hat R$ are uncorrelated, with variances $C(1-C)/S$ and $R(1-R)/(CS)$, and the delta method gives, as $S\to\infty$ with $P$ fixed and interior,
\begin{equation*}
S\,\mathrm{Var}(\hat I_C)\to C(1-C)\Bigl(\log\frac{C(1-\gamma)}{\gamma(1-C)}\Bigr)^2,\qquad
S\,\mathrm{Var}(\hat I_R)\to C\,R(1-R)\Bigl(\log\frac{R(1-\alpha)}{\alpha(1-R)}\Bigr)^2+C(1-C)\,\kl(R\|\alpha)^2 .
\end{equation*}
Expanding the logarithms and the divergences at small margins as in Corollary~\ref{cor:design}(b),
\begin{equation*}
\frac{S\,\mathrm{Var}(\hat I_C)}{I_C^2}\approx\frac{2C(1-C)}{\gamma(1-\gamma)}\cdot\frac{1}{I_C}\approx\frac{2}{I_C},\qquad
\frac{S\,\mathrm{Var}(\hat I_R)}{I_R^2}\approx\frac{2R(1-R)}{\alpha(1-\alpha)}\cdot\frac{1}{I_R}+\frac{1-C}{C}\approx\frac{2}{I_R}.
\end{equation*}
So the relative standard error of a plug-in rate is about $\sqrt{2/(SI)}$.
At the threshold $I=\kappa L/n$ it is $\sqrt{2n/(S\kappa L)}$, and a relative standard deviation of $\varepsilon$ requires approximately $S\approx2n/(\varepsilon^2\kappa L)$ development cases.
For $n=367$, $\kappa=1$ and $\delta=0.05$ this is 1.22 at $S=165$ and 0.86 at $S=330$, and $\varepsilon=\frac12$ takes $S=980$, or $2.67n$.
\end{remark}

The remark is a local calculation for one fixed policy at small margins.
The ratio $S/n$ it gives depends on $\varepsilon$, $\kappa$ and $\delta$: at $\kappa=1.45$, the exact test's value for DET, $\varepsilon=\frac12$ takes $S=1.84n$, and $\varepsilon=1$ takes $S=0.46n$.
It also ignores the selection among candidates discussed below, and it needs $SI$ to be large.
Appendix~\ref{app:exp-e11} checks the error formula on the cohort at three calibration sizes: for the policies nearest the threshold with one clearly binding constraint, the observed relative SD of $\hat I_{\min}$ is 0.95 to 1.04 times $\sqrt{2/(SI)}$ once $S\ge n$, and it is smaller when both constraints bind about equally.
For a policy with $(R,C)=(0.184,0.785)$, so that $L/I_{\min}=307<367$, simulation of the plug-in $\hat I_{\min}$ gives relative standard deviations of 0.82, 0.62, 0.40 and 0.22 at $S=165$, 330, 1,000 and 4,000, against 1.11, 0.79, 0.45 and 0.23 from the formula, and the estimate exceeds $L/367$ with probabilities 0.48, 0.53, 0.65 and 0.78.
Searching many candidates can select a cheap policy whose estimated rate exceeds the threshold by chance.
Section~\ref{sec:experiments} and Appendix~\ref{app:exp-e10} measure this on the cohort.

\paragraph{When to start calibrating.}
The decision to spend the calibration budget uses development data. It can change the probability of obtaining a certificate while preserving the error guarantee on fresh cases.
Write $z_u=\Phi^{-1}(1-u)$ for the upper $u$-quantile of the standard normal law, and for side $k\in\{R,C\}$ let $v_k$ be the limit of $S\,\mathrm{Var}(\hat I_k)$ in Remark~\ref{rem:dev} and $\sigma_k^2=v_k/(2I_k)$.

\begin{proposition}[When to start calibrating]\label{prop:ready}
Let the candidate $\hat\pi\in\{\pi_1,\ldots,\pi_{J'}\}$ and the decision $G\in\{0,1\}$ to start calibration depend on $S$ development cases and an independent seed. The calibration cases and any calibration randomization are independent of these inputs.
\begin{thmparts}
\item \emph{Validity is unaffected.} If the calibration procedure is $\delta$-valid for each $\pi_j$, then under every distribution $P$ the probability that $G=1$ and that an unsafe $\hat\pi$ is certified is at most $\delta\,P(G=1,\ \hat\pi\text{ is unsafe under }P)\le\delta$.
\item \emph{A start rule.} Fix a candidate, a threshold $b>0$ and $0<\delta_d<1$. If either estimated rate is zero, set $G=0$. Otherwise use the plug-in estimates $\hat\sigma_k$ of $\sigma_k$ (with endpoint values given by continuity) and set $G=1$ exactly when
\[
I_{\rm low}=\min_{k\in\{R,C\}}\Bigl(\sqrt{\hat I_k}-\frac{z_{\delta_d}\hat\sigma_k}{\sqrt{2S}}\Bigr)_+^2\ \ge\ b .
\]
For every interior $P$, $\sqrt{2S}\,(\sqrt{\hat I_k}-\sqrt{I_k})/\sigma_k$ converges in law to a standard normal variable as $S\to\infty$. Hence $\limsup_{S\to\infty}P(G=1)\le\delta_d$ if $I_{\min}(P)\le b$, and $P(G=1)\to1$ if $I_{\min}(P)>b$. Moreover $\sigma_k\to1$ as the margin on side $k$ tends to zero, and if $\alpha\le\frac12\le\gamma$, then $\sigma_C\le1$ and $\sigma_R^2\le1+(1-C)I_R/(2C)$.
\item \emph{The price of deciding.} Let the policy be deterministic, $\rho>1$ and $0<\delta_d<1-\beta_d$, and let a decision $G$ from $S$ development cases and a seed satisfy $P(G=1)\le\delta_d$ whenever $I_{\min}(P)\le b$, and $P(G=1)\ge1-\beta_d$ whenever $I_{\min}(P)\ge\rho b$. Let $P$ be interior with $I_R(P)=b$ and $I_C(P)\ge\rho b$, and let $R'<R$ solve $C\,\kl(R'\|\alpha)=\rho b$. Then
\[
S\ \ge\ \frac{\kl(1-\beta_d\|\delta_d)}{C\,\kl(R'\|R)},\qquad\text{where}\quad C\,\kl(R'\|R)=b\,(\sqrt\rho-1)^2\,(1+o(1))\quad\text{as }R\uparrow\alpha\text{ with }\rho\text{ fixed}.
\]
For the coverage analogue take $I_C(P)=b$, $I_R(P)\ge\rho b$ and $C'>C$ with $\kl(C'\|\gamma)=\rho b$. Replace $C\,\kl(R'\|R)$ by $\kl(C'\|C)$ and let $C\downarrow\gamma$.
\end{thmparts}
\end{proposition}

\begin{proof}
(a) Given the development cases and the seed, $\hat\pi$ and $G$ are fixed, and the calibration data and randomization retain their joint law. If $\hat\pi$ is unsafe under $P$, the conditional probability that it is certified is therefore at most $\delta$. Multiply by $\mathbf 1\{G=1,\ \hat\pi\text{ unsafe}\}$ and take expectations.

(b) At an interior $P$, $I_k>0$, and with probability tending to one $\hat R<\alpha$ and $\hat C>\gamma$, where $\hat I_k$ is a smooth function of $(\hat C,\hat R)$. The delta method of Remark~\ref{rem:dev} gives $\sqrt S(\hat I_k-I_k)\Rightarrow N(0,v_k)$ with $v_k>0$, and the derivative $1/(2\sqrt{I_k})$ of the square root gives $\sqrt{2S}(\sqrt{\hat I_k}-\sqrt{I_k})\Rightarrow N(0,\sigma_k^2)$. The plug-in $\hat\sigma_k$ is consistent, so Slutsky's lemma gives the first claim.
If $I_{\min}(P)\le b$, take a side $k$ with $I_k\le b$. On the event $\hat\sigma_k>0$, whose probability tends to one, $G=1$ requires $\sqrt{\hat I_k}-z_{\delta_d}\hat\sigma_k/\sqrt{2S}\ge\sqrt b\ge\sqrt{I_k}$, that is, $\sqrt{2S}(\sqrt{\hat I_k}-\sqrt{I_k})/\hat\sigma_k\ge z_{\delta_d}$, an event whose probability tends to at most $\delta_d$. If $I_{\min}(P)>b$, both lower bounds converge in probability to $\sqrt{I_k}>\sqrt b$.
At small margins Remark~\ref{rem:dev} gives $v_k=2I_k(1+o(1))$, so $\sigma_k\to1$.
For the bounds, let $A(t)=\log(1+e^t)$ and let $\theta(q)$ be the log-odds of $q$, so that $\kl(c\|\gamma)=\int_{\theta(c)}^{\theta(\gamma)}A''(t)(\theta(\gamma)-t)\,dt$ and $C(1-C)(\log\frac{C(1-\gamma)}{\gamma(1-C)})^2=A''(\theta(C))(\theta(\gamma)-\theta(C))^2$. If $C>\gamma\ge\frac12$, then $A''(t)=p(1-p)$, with $p$ the probability of log-odds $t$, increases from $\theta(C)$ to $\theta(\gamma)$, so $\kl(C\|\gamma)\ge\frac12C(1-C)(\log\frac{C(1-\gamma)}{\gamma(1-C)})^2$, which is $\sigma_C^2\le1$. The first term of $v_R$ is bounded in the same way when $R<\alpha\le\frac12$, and the second contributes $C(1-C)\kl(R\|\alpha)^2/(2I_R)=(1-C)I_R/(2C)$.

(c) Let $Q$ tilt $P$ as in the proof of Theorem~\ref{thm:single}(c), with density $(R'/R)^W((1-R')/(1-R))^{1-W}$ on $\{D=1\}$ and $1$ on $\{D=0\}$; this defines a distribution of episodes because the policy is deterministic. Under $Q$ the coverage is $C$ and the selective risk is $R'$, so $I_R(Q)=\rho b$ and $I_C(Q)=I_C(P)\ge\rho b$. Hence $Q(G=1)\ge1-\beta_d>\delta_d\ge P(G=1)$, and data processing over the $S$ development cases and the seed gives
\[
S\,C\,\kl(R'\|R)=S\,\KL(Q\|P)\ \ge\ \kl\bigl(Q(G=1)\,\|\,P(G=1)\bigr)\ \ge\ \kl(1-\beta_d\|\delta_d).
\]
For the expansion, Corollary~\ref{cor:design}(b) gives $\sqrt{\kl(r\|\alpha)}=\frac{\alpha-r}{\sqrt{2\alpha(1-\alpha)}}(1+O(\alpha-r))$. Since $(\alpha-R')/(\alpha-R)\to\sqrt\rho$, it follows that $\sqrt{\rho b}-\sqrt b=\sqrt{C/(2\alpha(1-\alpha))}\,(R-R')\,(1+o(1))$, while $C\,\kl(R'\|R)=C(R-R')^2/(2R(1-R))\,(1+o(1))$ with $R(1-R)\to\alpha(1-\alpha)$. For coverage, tilt $D$ to have mean $C'$ while keeping $R$ unchanged. Then $I_R(Q)=C'\kl(R\|\alpha)\ge I_R(P)$, and the same expansion at $\gamma$ gives the asserted denominator.
\end{proof}

A decision based on development data preserves validity even after candidate selection. Stopping calibration without a certificate can only lower the probability of issuing one. To control the separate probability of starting a candidate below $b$, apply (b) to a held-out development sample or replace $z_{\delta_d}$ by $z_{\delta_d/J'}$ for a fixed family of $J'$ interior candidates. A union bound then gives asymptotic control.

For a fixed candidate with small margins and large $SI_k$, Remark~\ref{rem:dev} suggests replacing $\hat\sigma_k$ by one. Part (b) quantifies the approximation when $\alpha\le\frac12\le\gamma$. For DET, $\sigma_R=0.96$ and $\sigma_C=0.95$. With $\delta_d=1/2$ the rule reduces to thresholding $\hat I_{\min}$. At $n=367$, $\kappa=1$, $\delta=0.05$ and $\delta_d=0.2$, the simplified rule requires $\hat I_{\min}$ to be at least 2.29, 1.81 and 1.55 times $b$ at $S=165,367,734$, respectively.

\paragraph{How many development cases give joint passage?}
Let $b=\kappa L/n$, $\rho=2$, $\delta_d=\beta_d=0.2$ and $\delta=0.05$. For the uniform requirements in (c), the necessary first-order bound is $S/n\ge\kl(0.8\|0.2)/((\sqrt2-1)^2\kappa L)+o(1)$, giving $1.62$ for $\kappa=1$ and $1.12$ for $\kappa=1.45$. To estimate how often the rule in (b) actually starts, we need the joint distribution of its two statistics.

Consider a sequence of interior outcome laws with $b\downarrow0$ and $Sb\to t\in(0,\infty)$. On each side approaching its boundary define the signed roots
\[
 u_R(c,r)=\operatorname{sgn}(\alpha-r)\sqrt{c\,\kl(r\|\alpha)},\qquad
 u_C(c,r)=\operatorname{sgn}(c-\gamma)\sqrt{\kl(c\|\gamma)} .
\]
Their positive parts at $(\hat C,\hat R)$ equal $\sqrt{\hat I_k}$. When both sides approach their boundaries, the multivariate central limit theorem for the bounded indicators $(D,W)$ and the delta method give
\[
 \sqrt{S}\,(\hat C-C,\hat R-R)
 \ \Rightarrow\ \mathcal N\!\left(0,\operatorname{diag}\{\gamma(1-\gamma),\alpha(1-\alpha)/\gamma\}\right).
\]
Indeed the first-order terms $D-C$ and $(W-RD)/C$ have zero covariance. By the Taylor expansion in Corollary~\ref{cor:design}(b), the signed roots are differentiable at the boundary, with derivatives $-\sqrt{\gamma/(2\alpha(1-\alpha))}$ in $r$ for $u_R$ and $1/\sqrt{2\gamma(1-\gamma)}$ in $c$ for $u_C$. The other derivatives vanish. Thus the two centered signed roots scaled by $\sqrt{2S}$ converge jointly to independent standard normals. With only one side approaching its boundary and the other fixed strictly inside, the same calculation on the approaching side gives a standard normal limit.

On a side with $I_k=2b$, $\hat\sigma_k$ tends to one on the positive side by continuous extension at the boundary. Since $z_{0.2}>0$, the start condition requires a positive signed root. The limiting probability of passing that side is
\[
 q(t)=\Phi\!\left(\sqrt{2t}(\sqrt2-1)-z_{0.2}\right).
\]
When the other side passes with probability tending to one, solving $q(t)=0.8$ gives $S/n\approx 2.76$ or $1.90$ for $\kappa=1$ or $1.45$. When $I_R=I_C=2b$, the limiting probability of starting is $q(t)^2$. The same sample sizes then give only $0.64$. Solving $q(t)=\sqrt{0.8}$ gives $S/n\approx 4.26$ or $2.94$. These local calculations concern one candidate. The selection comparisons in Table~\ref{tab:dev} search a family of policies.

For a finite example, take $\alpha=0.25$, $\gamma=0.70$, $n=367$ and $\kappa=1$. Solving $I_R=I_C=2b$ gives $C\simeq0.780365$ and $R\simeq0.165314$. At $S=1{,}013$, summing the indicator of the start rule against $M\sim\mathrm{Bin}(S,C)$ and $E\mid M\sim\mathrm{Bin}(M,R)$ gives $P(G=1)=0.6805$ for (b) and $0.6719$ for the simplified rule. Both numbers describe starting calibration, before any certificate is issued.

\section{Which Test: Loss-Based \texorpdfstring{$p$}{p}-Values}\label{app:test}\label{app:levers-test}

This appendix proves Proposition~\ref{main:hb} of Section~\ref{sec:test}.
Throughout, $\alpha,\gamma\in(0,1)$, $L=\log(1/\delta)$, and $\kl$ is the Bernoulli divergence.

For $n$ cases with mean loss $\hat\ell_n$, the Hoeffding--Bentkus and Hoeffding $p$-values for the null hypothesis that the mean loss is at least $\alpha$ are \citep{bates2021rcps}
\begin{equation*}
p^{\mathrm{HB}}_n=\min\Bigl\{e^{-n\kl(\hat\ell_n\|\alpha)},\ e\,P\bigl(\mathrm{Bin}(n,\alpha)\le\lceil n\hat\ell_n\rceil\bigr)\Bigr\}\ \text{ if }\hat\ell_n<\alpha,\qquad
p^{\mathrm{H}}_n=e^{-2n(\alpha-\hat\ell_n)_+^2},
\end{equation*}
and $p^{\mathrm{HB}}_n=1$ if $\hat\ell_n\ge\alpha$.
For a sequence of $p$-values $p_n$ and $\beta\in(0,1)$, let $n_\beta(\delta)$ be the smallest $n$ with $P(p_n\le\delta)\ge1-\beta$.

\begin{proposition}[Loss-based $p$-values]\label{prop:hb}
Let the policy be deterministic and $P$ interior.
Let $\ell=W-\alpha D+\alpha$, which takes the values $0$, $\alpha$ and $1$, and $\bar\ell=\Ex_P[\ell]=(1-C)\alpha+CR$, so that $\bar\ell<\alpha$.
\begin{thmparts}
\item For $\lambda\in[0,1/(1-\alpha))$, $1-\lambda(\ell-\alpha)=1+\lambda(\alpha D-W)$. So betting against $\Ex[\ell]\ge\alpha$ gives the risk process $M^R$ of Theorem~\ref{thm:single}, and $\sup_{0\le\lambda<1/(1-\alpha)}\Ex_P\log(1-\lambda(\ell-\alpha))=I_R$.
\item For $p^{\mathrm{HB}}$, $n_\beta(\delta)/L\to1/\kl(\bar\ell\|\alpha)$ as $\delta\to0$. For $p^{\mathrm{H}}$, $n_\beta(\delta)/L\to1/(2C^2(\alpha-R)^2)$.
\item $2C^2(\alpha-R)^2<\kl(\bar\ell\,\|\,\alpha)<C\,\kl(R\,\|\,\alpha)=I_R$.
\item For the coverage loss $1-D$ and the null hypothesis that its mean is at least $1-\gamma$, (b) holds with $\kl(1-C\|1-\gamma)=\kl(C\|\gamma)=I_C$ in place of $\kl(\bar\ell\|\alpha)$.
\end{thmparts}
\end{proposition}

\begin{proof}
(a) Since $\ell-\alpha=W-\alpha D$, the identity is immediate.
The supremum is the growth rate of $M^R$ at the Kelly bet $\lambda^\ast=(\alpha-R)/(\alpha(1-\alpha))<1/(1-\alpha)$, which is $I_R$ by Theorem~\ref{thm:single}.

(b) Write $k=\kl(\bar\ell\|\alpha)>0$.
\emph{Upper bound.}
Fix $\eta\in(0,1)$.
Because $\kl(\cdot\|\alpha)$ is continuous and decreasing on $[0,\alpha]$, there is $\varepsilon>0$ with $\bar\ell+\varepsilon<\alpha$ and $\kl(\bar\ell+\varepsilon\|\alpha)\ge k/(1+\eta)$.
Let $n=\lceil(1+\eta)^2L/k\rceil$.
On the event $\{\hat\ell_n\le\bar\ell+\varepsilon\}$, $p^{\mathrm{HB}}_n\le e^{-n\kl(\hat\ell_n\|\alpha)}\le e^{-(1+\eta)L}<\delta$.
This event has probability tending to one as $n\to\infty$, and $n\to\infty$ as $\delta\to0$.
So $n_\beta(\delta)\le(1+\eta)^2L/k+1$ for all small $\delta$.

\emph{Lower bound.}
Choose $\varepsilon>0$ with $\bar\ell-\varepsilon>0$ and $\kl(\bar\ell-\varepsilon\|\alpha)\le(1+\eta)k$.
For integers $j\le n\alpha$, $P(\mathrm{Bin}(n,\alpha)=j)\ge e^{-n\kl(j/n\|\alpha)}/(n+1)$ by the binomial type bound (see also \citealp[Chapter~11]{cover2006}). Indeed $j$ is a mode under $\mathrm{Bin}(n,j/n)$ and has probability at least $1/(n+1)$. Changing the parameter to $\alpha$ multiplies this probability by $e^{-n\kl(j/n\|\alpha)}$.
Let $\hat\ell_n<\alpha$ and $j=\lceil n\hat\ell_n\rceil$.
If $j\le n\alpha$, then $\kl(j/n\|\alpha)\le\kl(\hat\ell_n\|\alpha)$, so $P(\mathrm{Bin}(n,\alpha)\le j)\ge e^{-n\kl(\hat\ell_n\|\alpha)}/(n+1)$.
If $j>n\alpha$, then $P(\mathrm{Bin}(n,\alpha)\le j)\ge1/2$, because a median of $\mathrm{Bin}(n,\alpha)$ is at most $\lceil n\alpha\rceil$.
Hence always $p^{\mathrm{HB}}_n\ge\min\{1/2,\,e^{-n\kl(\hat\ell_n\|\alpha)}/(n+1)\}$.
Two consequences follow.
First, since $\kl(\hat\ell_n\|\alpha)\le\log(1/(1-\alpha))$, $p^{\mathrm{HB}}_n>\delta$ surely for all $n<n_0(\delta)$, where $n_0(\delta)\to\infty$ as $\delta\to0$.
Second, if $n\le L/((1+\eta)^2k)$ and $\hat\ell_n\ge\bar\ell-\varepsilon$, then $p^{\mathrm{HB}}_n\ge\min\{1/2,\delta^{1/(1+\eta)}/(n+1)\}>\delta$ once $\delta$ is small, because $n+1\le L/k+1$ grows only logarithmically in $1/\delta$.
So for small $\delta$ and every $n\le L/((1+\eta)^2k)$, $P(p^{\mathrm{HB}}_n\le\delta)$ is $0$ if $n<n_0(\delta)$ and at most $P(\hat\ell_n<\bar\ell-\varepsilon)\le e^{-2n_0(\delta)\varepsilon^2}<1-\beta$ otherwise, by Hoeffding's inequality.
Thus $n_\beta(\delta)>L/((1+\eta)^2k)$.
Letting $\eta\to0$ proves the claim for $p^{\mathrm{HB}}$.
The same argument, without the polynomial factor, applies to $p^{\mathrm{H}}$ with $2(\alpha-\bar\ell)^2=2C^2(\alpha-R)^2$ in place of $k$.

(c) The first inequality is Pinsker's, which is strict because $\bar\ell\ne\alpha$.
For the second, $\bar\ell$ is the average of $\alpha$ with weight $1-C$ and $R$ with weight $C$, and $\kl(\cdot\|\alpha)$ is strictly convex with $\kl(\alpha\|\alpha)=0$; since $0<C<1$ and $R\ne\alpha$, $\kl(\bar\ell\|\alpha)<(1-C)\cdot0+C\,\kl(R\|\alpha)$.

(d) The coverage loss $1-D$ is Bernoulli with mean $1-C<1-\gamma$, and the argument of (b) applies with $k=\kl(1-C\|1-\gamma)$.
\end{proof}

The risk penalty comes from calibrating the tail uniformly over bounded losses. A deferral contributes exactly $\alpha$, whereas the generic bound must also accommodate binary losses of mean $\alpha$. On the coverage side the loss is binary, so the Hoeffding--Bentkus bound retains the full first-order rate.

\section{What to Record: Randomized Policies}\label{app:record}

This appendix proves the results of Section~\ref{sec:data}.
Appendix~\ref{app:randomized} gives the rate on complete episodes, Appendices~\ref{app:outcome-records} and~\ref{app:tagging} give the rates on the three coarser records, and Appendix~\ref{app:mixtures} gives the size of the gain for mixtures.

\subsection{Complete Episodes}\label{app:randomized}

For a randomized policy, a complete episode can be more informative than the realized outcome $(D,W)$. The following example shows why the deterministic lower bound in Theorem~\ref{thm:single}(c) need not hold in this setting.

Take $H=0$ and a backbone whose diagnosis is wrong with probability $r<\alpha$.
The policy diagnoses when a private coin with known probability $c\in(\gamma,1)$ shows heads, and defers otherwise.
Under every distribution $C=c$, and $R$ is the backbone's error rate.
Calibration episodes show the reference diagnosis on every episode, deferred ones included.
A sequential test on all of them is $\delta$-valid and needs $L/\kl(r\,\|\,\alpha)$ episodes to first order, while Theorem~\ref{thm:single}(c) would require $L/(c\,\kl(r\,\|\,\alpha))$.
With $\alpha=0.25$, $\gamma=0.70$, $r=0.20$ and $c=0.75$ the two coefficients of $L$ are $142.8$ and $190.4$.
The proof of Theorem~\ref{thm:single}(c) fails here because its tilt changes the law of the policy's coin, which is not part of the unknown distribution.

The coin law of a frozen policy is known.
So on a common-path episode $z$ the two conditional probabilities
\begin{equation*}
\bar D(z) = P(D = 1 \mid Z = z), \qquad \bar W(z) = P(W = 1 \mid Z = z)
\end{equation*}
can be computed.
They satisfy $0\le\bar W\le\bar D\le 1$, $C=\Ex[\bar D(Z)]$ and $RC=\Ex[\bar W(Z)]$.
For a deterministic policy $\bar D=D$ and $\bar W=W$.
For a mixture of deterministic policies $\pi_k$ with weights $\omega_k$, $\bar D=\sum_k\omega_k D_k$ and $\bar W=\sum_k\omega_k W_k$.

Let $b_R$ be the supremum of $\bar W(z)-\alpha\bar D(z)$ over all episodes $z$, and $b_C$ the supremum of $\gamma-\bar D(z)$.
Neither needs to be attained.
Always $b_R\le 1-\alpha$ and $b_C\le\gamma$.
The first is an equality when some episode makes the policy diagnose surely and wrongly, the second when some episode makes it never diagnose.
If $b_R\le 0$ the risk constraint cannot fail under any distribution.
The risk process below is then dropped and $\bar I_R=\infty$.
The same convention applies to $b_C$.

For bets $\lambda\in[0,1/b_R)$ and $\mu\in[0,1/b_C)$ define
\begin{equation*}
\bar M^{R,\lambda}_n = \prod_{i=1}^{n}\Big(1 + \lambda\big(\alpha\,\bar D(Z_i) - \bar W(Z_i)\big)\Big),
\qquad
\bar M^{C,\mu}_n = \prod_{i=1}^{n}\Big(1 + \mu\big(\bar D(Z_i) - \gamma\big)\Big).
\end{equation*}
Mix them over countable bet sets as in Theorem~\ref{thm:single}, and let $\bar N_\delta$ be the first $n$ at which both mixtures have reached $1/\delta$ at some time up to $n$.
Bets in $[0,1/(1-\alpha))$ and $[0,1/\gamma)$ are always allowed, so $b_R$ and $b_C$ need not be known.
The growth rates, widths and information quantities are
\begin{gather*}
\bar g_R(\lambda) = \Ex_P \log\big(1 + \lambda(\alpha \bar D - \bar W)\big), \qquad
\bar g_C(\mu) = \Ex_P \log\big(1 + \mu(\bar D - \gamma)\big),
\\
v_R(\lambda) = \log\frac{1+\lambda\alpha}{1-\lambda b_R}, \qquad
v_C(\mu) = \log\frac{1+\mu(1-\gamma)}{1-\mu b_C},
\\
\bar I_R = \sup_{0 \le \lambda < 1/b_R} \bar g_R(\lambda), \qquad
\bar I_C = \sup_{0 \le \mu < 1/b_C} \bar g_C(\mu), \qquad
\bar I_{\min} = \min\{\bar I_R,\ \bar I_C\}.
\end{gather*}

\begin{theorem}[Randomized policies]\label{thm:rand}
Let the frozen policy be randomized or deterministic, and let $P$ be interior.
\begin{thmparts}
\item \emph{Validity.} For any bet sets and weights, $Q(\bar N_\delta<\infty)\le\delta$ for every $Q\in\nullset$.
\item \emph{Sample size.} The bound of Theorem~\ref{thm:single}(b) holds for $\bar N_\delta$ with $\bar g_R$, $\bar g_C$, $v_R$, $v_C$ in place of $g_R$, $g_C$, $w_R$, $w_C$.
\item \emph{Comparison.} For all $\lambda\in[0,1/(1-\alpha))$ and $\mu\in[0,1/\gamma)$, $\bar g_R(\lambda)\ge g_R(\lambda)$ and $\bar g_C(\mu)\ge g_C(\mu)$. Hence $\bar I_R\ge I_R$ and $\bar I_C\ge I_C$. Both are equalities for a deterministic policy.
\item \emph{Lower bound.} Let $\beta<1-\delta$. Every $\delta$-valid procedure with $P(\tau<\infty,\ \psi=1)\ge 1-\beta$ satisfies
\begin{equation*}
\Ex_P[\tau] \;\ge\; \frac{\kl(1-\beta \,\|\, \delta)}{\bar I_{\min}} .
\end{equation*}
\item \emph{Optimality.} If the bet sets are dense in $[0,1/b_R)$ and $[0,1/b_C)$ with positive weights, then $\Ex_P[\bar N_\delta]/\log(1/\delta)$ tends to $1/\bar I_{\min}$ as $\delta\to 0$.
\end{thmparts}
\end{theorem}

The quantity $\bar I_R$ is the dual form of the infimum of relative entropy from $P$ over laws under which $\bar W-\alpha\bar D$ has nonnegative mean.
This duality is known from bandit theory \citep{honda2010} and from inference by betting \citep{waudby2024}.

\begin{proof}[Proof of (a)]
Fix $Q\in\nullset$.
Suppose $C_Q>0$ and $R_Q>\alpha$.
The factor $1+\lambda(\alpha\bar D-\bar W)$ is at least $1-\lambda b_R>0$, and its mean under $Q$ is $1+\lambda C_Q(\alpha-R_Q)\le 1$.
So $\bar M^R$ is a nonnegative supermartingale started at $1$, and Lemma~\ref{lem:ville} applies as in Theorem~\ref{thm:single}(a).
Otherwise $C_Q<\gamma$.
The factor $1+\mu(\bar D-\gamma)$ is at least $1-\mu b_C>0$, with mean $1+\mu(C_Q-\gamma)\le 1$.
A dropped process belongs to a constraint that cannot fail under $Q$, so the other case applies.
\end{proof}

\begin{proof}[Proof of (b)]
The increments $\log(1+\lambda(\alpha\bar D-\bar W))$ are i.i.d.\ with mean $\bar g_R(\lambda)$.
Since $-\alpha\le\bar W-\alpha\bar D\le b_R$, they lie in an interval of width $v_R(\lambda)$.
The coverage increments have mean $\bar g_C(\mu)$ and, since $\gamma-1\le\gamma-\bar D\le b_C$, width $v_C(\mu)$.
The proof of Theorem~\ref{thm:single}(b) applies.
\end{proof}

\begin{proof}[Proof of (c)]
Given the episode, $D(\alpha-W)$ has conditional mean $\alpha\bar D-\bar W$.
The logarithm is concave, so Jensen's inequality gives $\Ex[\log(1+\lambda D(\alpha-W))\mid Z]\le\log(1+\lambda(\alpha\bar D-\bar W))$.
Taking expectations gives $\bar g_R\ge g_R$.
The coverage case is the same with $D-\gamma$.
The suprema that define $\bar I_R$ and $\bar I_C$ run over at least the bets that give $I_R$ and $I_C$.
For a deterministic policy under an interior $P$ we have $\bar D=D$, $\bar W=W$, $b_R=1-\alpha$ and $b_C=\gamma$, so nothing changes.
\end{proof}

\begin{proof}[Proof of (d)]
Take the risk side with $b_R>0$ and write $x=\bar W-\alpha\bar D$.
Then $-\alpha\le x\le b_R$, $\bar g_R(\lambda)=\Ex_P\log(1-\lambda x)$, and a distribution $Q$ is in $\nullset$ whenever $\Ex_Q[x]>0$.
We show that for every $\varepsilon\in(0,1)$ there is a distribution $Q_\varepsilon\in\nullset$ with $\KL(P\,\|\,Q_\varepsilon)\le\bar I_R+\log(1/(1-\varepsilon))$.
The coins have the same law under $P$ and $Q_\varepsilon$, so they add nothing to the divergence.
Lemma~\ref{lem:com} and the monotonicity of $\kl$ then give $(\bar I_R+\log(1/(1-\varepsilon)))\,\Ex_P[\tau]\ge\kl(1-\beta\,\|\,\delta)$, and $\varepsilon\to 0$ gives $\bar I_R\,\Ex_P[\tau]\ge\kl(1-\beta\,\|\,\delta)$.

\emph{Step 1, the growth function.}
On every interval $[0,\lambda_1]$ with $\lambda_1<1/b_R$, the function $\log(1-\lambda x)$ and its derivative in $\lambda$ are bounded.
So $\bar g_R$ is concave on $[0,1/b_R)$, with $\bar g_R(0)=0$ and continuous derivative $-\Ex_P[x/(1-\lambda x)]$.
The derivative is positive at $0$, because $\Ex_P[x]=-C(\alpha-R)<0$.
For every $\lambda$ in the interval,
\begin{equation}\label{eq:rand-identity}
\Ex_P\Big[\frac{1}{1-\lambda x}\Big] \;=\; 1 + \lambda\,\Ex_P\Big[\frac{x}{1-\lambda x}\Big] \;=\; 1 - \lambda\,\bar g_R'(\lambda).
\end{equation}

\emph{Step 2, a measure at the boundary.}
Case 1: the derivative vanishes at some $\lambda^\star\in(0,1/b_R)$.
Then $\lambda^\star$ maximises $\bar g_R$, and $\bar I_R=\bar g_R(\lambda^\star)$.
Case 2: the derivative is positive on the whole interval.
Put $\lambda^\star=1/b_R$.
Then $\bar g_R$ increases and, by \eqref{eq:rand-identity}, $\Ex_P[1/(1-\lambda x)]<1$ for every $\lambda\in(0,\lambda^\star)$.
Letting $\lambda$ increase to $\lambda^\star$, Fatou's lemma gives $\Ex_P[1/(1-\lambda^\star x)]\le 1$, so $P(x=b_R)=0$.
Monotone convergence, applied separately on $\{x>0\}$ and on $\{x\le 0\}$, gives $\bar I_R=\Ex_P\log(1-\lambda^\star x)$.

In both cases let $Q^\circ$ be the measure with density $1/(1-\lambda^\star x)$ with respect to $P$.
This density is positive and $P$-almost surely finite.
Let $m$ be the mass that $Q^\circ$ lacks to be a probability measure.
Then $m=0$ in Case~1, by \eqref{eq:rand-identity}, and $0\le m<1$ in Case~2.
Since $x/(1-\lambda^\star x)=(1/(1-\lambda^\star x)-1)/\lambda^\star$,
\begin{equation*}
\int x \, dQ^\circ \;=\; \frac{1}{\lambda^\star}\Big(\Ex_P\Big[\frac{1}{1-\lambda^\star x}\Big] - 1\Big) \;=\; -\frac{m}{\lambda^\star} \;=\; -\,m\,b_R ,
\end{equation*}
where the last step holds in Case~1 because both sides are $0$.

\emph{Step 3, the alternative.}
Fix $\varepsilon\in(0,1)$ and an episode $z_\varepsilon$ with $x(z_\varepsilon)\ge(1-\varepsilon/2)\,b_R$.
Let $Q_\varepsilon$ put mass $1-\varepsilon$ on the probability measure made of $Q^\circ$ and a point mass $m$ at $z_\varepsilon$, and mass $\varepsilon$ on $z_\varepsilon$.
Then
\begin{equation*}
\Ex_{Q_\varepsilon}[x] \;=\; (1-\varepsilon)\,m\,\big(x(z_\varepsilon) - b_R\big) + \varepsilon\,x(z_\varepsilon) \;\ge\; -\tfrac{\varepsilon}{2}(1-\varepsilon)\,b_R + \varepsilon\big(1-\tfrac{\varepsilon}{2}\big)\,b_R \;=\; \tfrac{\varepsilon}{2}\,b_R \;>\; 0 ,
\end{equation*}
so $Q_\varepsilon\in\nullset$.
Also $Q_\varepsilon\ge(1-\varepsilon)\,Q^\circ$, so the density of $P$ with respect to $Q_\varepsilon$ is at most $(1-\lambda^\star x)/(1-\varepsilon)$, and
\begin{equation*}
\KL(P \,\|\, Q_\varepsilon) \;\le\; \Ex_P \log\frac{1-\lambda^\star x}{1-\varepsilon} \;=\; \bar I_R + \log\frac{1}{1-\varepsilon} .
\end{equation*}

The coverage side is the same with $x=\gamma-\bar D$ and $b_C$ in place of $b_R$.
There $\gamma-1\le x\le b_C$, $\Ex_P[x]=\gamma-C<0$, and $\Ex_Q[x]>0$ means $C_Q<\gamma$.
A dropped side has $\bar I=\infty$ and needs no bound.
The two bounds together give (d).
\end{proof}

\begin{proof}[Proof of (e)]
By (b), the density of the bets and the continuity of $\bar g_R$ and $\bar g_C$, $\limsup_{\delta\to0}\Ex_P[\bar N_\delta]/L\le 1/\bar I_{\min}$.
By (b) the test certifies $P$-almost surely, so (d) with $\beta=0$ gives $\Ex_P[\bar N_\delta]\ge L/\bar I_{\min}$.
\end{proof}

\subsection{Records of Outcomes}\label{app:outcome-records}

Theorem~\ref{thm:single}(d) shows that the betting test, which sees only outcomes, reaches $L/I_{\min}$ for every policy.
For a randomized policy this need not be the best rate among procedures that see only outcomes, because the policy may not be able to produce every outcome law.
Such a procedure observes i.i.d.\ draws from the law $q_{c,e}$ on $\{(0,0),(1,0),(1,1)\}$ with $P(D=1)=c$ and $P(W=1)=e$, where $(c,e)=(\Ex_Q\bar D,\Ex_Q\bar W)$ under the distribution $Q$ of the episodes.
As $Q$ ranges over all distributions, $(c,e)$ ranges over a convex set $\mathcal A$ that contains the convex hull of the points $(\bar D(z),\bar W(z))$.
For a deterministic policy under an interior $P$ some episodes defer, some are diagnosed correctly and some wrongly, so $\mathcal A$ is the whole triangle $0\le e\le c\le1$.
Let $q_P=q_{C,CR}$ and
\begin{equation*}
I^\ast_R=\inf\bigl\{\KL(q_P\,\|\,q_{c,e}):(c,e)\in\mathcal A,\ e>\alpha c\bigr\},\qquad
I^\ast_C=\inf\bigl\{\KL(q_P\,\|\,q_{c,e}):(c,e)\in\mathcal A,\ c<\gamma\bigr\},
\end{equation*}
with $\inf\emptyset=\infty$, and $I^\ast_{\min}=\min\{I^\ast_R,I^\ast_C\}$.

\begin{proposition}[Outcomes of a randomized policy]\label{prop:outcomes}
Let the frozen policy be randomized or deterministic, let $P$ be interior and $\beta<1-\delta$, and consider procedures whose observations are the outcomes $(D_i,W_i)$ alone.
\begin{thmparts}
\item $I^\ast_R\ge I_R$ and $I^\ast_C\ge I_C$, and the betting test of Theorem~\ref{thm:single} is $\delta$-valid with $\Ex_P[N_\delta]/L\to1/I_{\min}$ as $\delta\to0$ when its bets are dense.
\item Every $\delta$-valid outcome procedure with $P(\tau<\infty,\ \psi=1)\ge1-\beta$ satisfies $\Ex_P[\tau]\ge\kl(1-\beta\,\|\,\delta)/I^\ast_{\min}$.
\item If some episode $z_w$ has $\bar D(z_w)=\bar W(z_w)=1$ and some episode $z_d$ has $\bar D(z_d)=0$, then $I^\ast_R=I_R$ and $I^\ast_C=I_C$. The betting test is then optimal, to first order, among outcome procedures that certify $P$-almost surely.
\item For the coin policy of the counterexample above, $I^\ast_C=\infty$ and $I^\ast_R=I_R$, and the risk half of the betting test alone is $\delta$-valid with $\Ex_P[N]/L\to1/I_R$. With $c=0.71$, $\gamma=0.70$, $r=0.10$ and $\alpha=0.25$, $I_R=0.05145$ and $I_C=0.000240$, so the generic rate $I_{\min}=I_C$ is 215 times smaller than the best outcome rate.
\end{thmparts}
\end{proposition}

\begin{proof}
(a) For $c>0$ the chain rule gives $\KL(q_P\,\|\,q_{c,e})=\kl(C\,\|\,c)+C\,\kl(R\,\|\,e/c)$, and the divergence is infinite at $c=0$.
If $e>\alpha c$, then $e/c>\alpha>R$, and the monotonicity of $\kl(R\,\|\,\cdot\,)$ on $[R,1]$ bounds the second term below by $C\,\kl(R\,\|\,\alpha)=I_R$.
If $c<\gamma<C$, the first term is at least $\kl(C\,\|\,\gamma)=I_C$.
Since $\mathcal A$ lies in the triangle, $I^\ast_R\ge I_R$ and $I^\ast_C\ge I_C$.
For a randomized policy the outcomes are i.i.d.\ with coverage $C_Q$ and risk $R_Q$ under every $Q$, which is all that the proofs of Theorem~\ref{thm:single}(a), (b) and~(d) use.

(b) Let $Q\in\nullset$ have outcome law $q_Q$ with $\KL(q_P\,\|\,q_Q)<\infty$; other $Q$ add nothing to the infimum.
The procedure's data are its seed, which has the same law under $P$ and $Q$, and i.i.d.\ outcomes with law $q_P$ or $q_Q$.
If $\Ex_P[\tau]=\infty$ there is nothing to prove.
Otherwise Lemma~\ref{lem:com} with one source and the event $A=\{\tau<\infty,\ \psi=1\}$ gives $\Ex_P[\tau]\,\KL(q_P\,\|\,q_Q)\ge\kl(P(A)\,\|\,Q(A))\ge\kl(1-\beta\,\|\,\delta)$, by the monotonicity of $\kl$, since $P(A)\ge1-\beta>\delta\ge Q(A)$.
Every unsafe $(c,e)\in\mathcal A$ is the outcome pair of some $Q\in\nullset$, so taking the infimum over $Q$ gives the bound.

(c) For $\alpha'\in(\alpha,1)$ put $\lambda=(1-\alpha')/(1-R)$, $\mu=C(\alpha'-R)/(1-R)$ and $\nu=(1-C)(\alpha'-R)/(1-R)$.
These are nonnegative and sum to one, and $Q=\lambda P+\mu\,\delta_{z_w}+\nu\,\delta_{z_d}$ has $\Ex_Q\bar D=\lambda C+\mu=C$ and $\Ex_Q\bar W=\lambda CR+\mu=C\alpha'$.
So $Q$ is unsafe, with risk $\alpha'$, and $\KL(q_P\,\|\,q_Q)=C\,\kl(R\,\|\,\alpha')$, which tends to $I_R$ as $\alpha'\downarrow\alpha$.
For $\gamma'\in(0,\gamma)$, $Q=(\gamma'/C)P+(1-\gamma'/C)\,\delta_{z_d}$ has $\Ex_Q\bar D=\gamma'$ and $\Ex_Q\bar W=\gamma'R$, so $\KL(q_P\,\|\,q_Q)=\kl(C\,\|\,\gamma')$, which tends to $I_C$ as $\gamma'\uparrow\gamma$.
With (a) this gives equality, and (b) with $\beta=0$ and Theorem~\ref{thm:single}(d) give the optimality.

(d) Here $\bar D\equiv c$ and $\bar W(z)=c\,e(z)$, where $e(z)\in\{0,1\}$ says whether the backbone's diagnosis on $z$ is wrong.
So every $(c',e')\in\mathcal A$ has $c'=c>\gamma$, no distribution makes the coverage fail, and $I^\ast_C=\infty$.
The pairs $(c,c\bar e)$ with $\bar e\in(\alpha,1]$ are in $\mathcal A$, at divergence $c\,\kl(r\,\|\,\bar e)$, and letting $\bar e\downarrow\alpha$ gives $I^\ast_R=I_R$.
Under every $Q\in\nullset$ the risk therefore exceeds $\alpha$, so the risk wealth alone is a nonnegative supermartingale, and Lemma~\ref{lem:ville} and Theorem~\ref{thm:single}(b) and~(d), applied to that side only, give validity and the rate.
The numbers follow from $I_R=0.71\,\kl(0.10\,\|\,0.25)$ and $I_C=\kl(0.71\,\|\,0.70)$.
\end{proof}

The optimality in (c) is among procedures that certify $P$-almost surely, as in Proposition~\ref{prop:profiles}(c), and it fails at power $1-\beta<1$.
A procedure that uses its seed to stop at once without certifying with probability $\beta$, and otherwise runs the betting test, is $\delta$-valid, certifies with probability $1-\beta$, and has mean time $(1-\beta)L/I_{\min}$ to first order.
Under the condition of (c) this matches the bound $\kl(1-\beta\|\delta)/I^\ast_{\min}$ of (b), whose numerator is $(1-\beta)L+O(1)$.
Part (c) covers every two-policy mixture in the clinical replay (Appendix~\ref{app:exp-pilot}).
For procedures that certify almost surely, (b) is an instance of the bound of \citet{agrawal2025stopping}.
Complete episodes are at least as informative as outcomes.
The outcome is a function of the episode and of a coin whose law does not depend on $Q$, so $\KL(q_P\,\|\,q_Q)\le\KL(P\,\|\,Q)$ by the data-processing inequality.
And $\bar I_R$ is the smallest value of $\KL(P\,\|\,Q)$ over distributions with risk above $\alpha$: the proof of Theorem~\ref{thm:rand}(d) gives one inequality, and Gibbs' inequality $\Ex_P\log(1-\lambda x)\le\KL(P\,\|\,Q)+\log\Ex_Q(1-\lambda x)$ the other.
The same holds for $\bar I_C$, so $\bar I_R\ge I^\ast_R$ and $\bar I_C\ge I^\ast_C$.
With part (a),
\begin{equation}\label{eq:rate-chain}
I_{\min}\;\le\;I^\ast_{\min}\;\le\;\bar I_{\min}.
\end{equation}

Part (b) bounds every outcome procedure through $I^\ast_{\min}$, and part (c) says when the betting test attains it.
For a mixture of finitely many deterministic policies, $\mathcal A$ is the polygon spanned by the joint outcomes of the components, and a test on outcomes that knows which joint outcomes can occur attains $L/I^\ast_{\min}$ whether or not (c) applies.
Let the frozen policy run the deterministic policy $\pi_k$ with known probability $\omega_k>0$, for $k=1,\dots,K$, and let $\mathcal O=\{(0,0),(1,0),(1,1)\}$ be the set of outcomes.
The \emph{profile} of an episode $z$ is the vector $\sigma(z)=\bigl((D_k(z),W_k(z))\bigr)_{k\le K}\in\mathcal O^K$ of the components' outcomes on $z$.
The map $\phi(\sigma)=\sum_k\omega_k\sigma_k$ takes a profile to a point of the triangle $0\le e\le c\le 1$, and $(\bar D(z),\bar W(z))=\phi(\sigma(z))$.
Let $\Sigma\subseteq\mathcal O^K$ contain the profile of every episode, and let $\mathcal A_\Sigma$ be the convex hull of $\phi(\Sigma)$, a polygon with at most $3^K$ vertices.
Under a distribution $Q$ of episodes, $(\Ex_Q\bar D,\Ex_Q\bar W)=\Ex_Q\,\phi(\sigma(Z))$ is a convex combination of the points $\phi(\sigma)$ with $\sigma\in\Sigma$, so $\mathcal A\subseteq\mathcal A_\Sigma$.

The set $\Sigma$ must come from the definitions of the components, not from data: data can show that a profile occurs, but never that it cannot.
For example, two components that diagnose at the same step with the same backbone, one when its confidence exceeds a lower threshold and the other when it exceeds a higher one, never give different diagnoses on one episode, and the second diagnoses only when the first does; profiles that break these rules can be left out of $\Sigma$.
Enlarging $\Sigma$ preserves validity and can lower the attainable rate.
With $\Sigma=\mathcal O^K$ the polygon contains the images $(0,0)$, $(1,0)$ and $(1,1)$ of the three constant profiles, so it is the whole triangle.
More generally, if $\Sigma$ contains the profile in which every component diagnoses wrongly and the one in which every component defers, the proof of part (c), applied to $\mathcal A_\Sigma$, gives $I^\ast_R(\Sigma)=I_R$ and $I^\ast_C(\Sigma)=I_C$ in the notation below, as in the example above.
Knowing the structure helps only when the definitions rule out one of these two profiles, as for the coin policy of part (d), which mixes a policy that always diagnoses with one that always defers.

We now construct a test that uses the known profile restrictions.

On the risk side let $V_R=\{(c,e)\in\mathcal A_\Sigma:e>\alpha c\}$ and $\bar V_R=\{(c,e)\in\mathcal A_\Sigma:e\ge\alpha c\}$; on the coverage side let $V_C=\{(c,e)\in\mathcal A_\Sigma:c<\gamma\}$ and $\bar V_C=\{(c,e)\in\mathcal A_\Sigma:c\le\gamma\}$.
Write $I^\ast_R(\Sigma)$, $I^\ast_C(\Sigma)$ and $I^\ast_{\min}(\Sigma)$ for $I^\ast_R$, $I^\ast_C$ and $I^\ast_{\min}$ with $\mathcal A_\Sigma$ in place of $\mathcal A$.
Since $\mathcal A\subseteq\mathcal A_\Sigma$, a side $j\in\{R,C\}$ with $V_j$ empty cannot fail under any distribution, and it is dropped, as in Theorem~\ref{thm:rand}.
For a retained side let $\mathcal Q_j=\{q_{c,e}:(c,e)\in\bar V_j\}$, and let $\mathcal E_j$ be the set of functions $f:\mathcal O\to[0,\infty)$ with $\Ex_q f\le 1$ for every $q\in\mathcal Q_j$.
Since $\Ex_{q_{c,e}}f$ is affine in $(c,e)$, it suffices to check this inequality at the vertices of the polygon $\bar V_j$, so $\mathcal E_j$ is a convex polyhedron in $\mathbb R^3$.
Fix a countable dense subset $F_j$ of $\mathcal E_j$ and positive weights $\rho_f$, $f\in F_j$, that sum to one, and set
\begin{equation*}
S^j_n=\sum_{f\in F_j}\rho_f\prod_{i=1}^{n}f(D_i,W_i).
\end{equation*}
The structured test certifies at the first $n$, written $N^\ast_\delta$, at which every retained $S^j$ has reached $1/\delta$ at some time up to $n$.
If both sides are dropped, no distribution of episodes makes the policy unsafe, and the test certifies at once, with $N^\ast_\delta=0$.
It uses the outcomes and $\Sigma$, and nothing else about $P$.

\begin{proposition}[Outcomes with known structure]\label{prop:profiles}
Let the frozen policy be a mixture of deterministic policies with known weights, let $\Sigma$ contain the profile of every episode, and let $P$ be interior.
\begin{thmparts}
\item If every profile in $\Sigma$ is the profile of some episode, then $\mathcal A=\mathcal A_\Sigma$. In general $I_j\le I^\ast_j(\Sigma)\le I^\ast_j$ for $j\in\{R,C\}$, with equality on the right when $\mathcal A=\mathcal A_\Sigma$. If $V_j$ is nonempty, $I^\ast_j(\Sigma)$ is finite and is the minimum of the convex function $(c,e)\mapsto\KL(q_P\,\|\,q_{c,e})$ over the polygon $\bar V_j$.
\item The structured test is $\delta$-valid.
\item $\Ex_P[N^\ast_\delta]\ge L/I^\ast_{\min}(\Sigma)$ for every $\delta$, and $\Ex_P[N^\ast_\delta]/L\to 1/I^\ast_{\min}(\Sigma)$ as $\delta\to0$. If $\mathcal A_\Sigma=\mathcal A$, the limit is $1/I^\ast_{\min}$, and by Proposition~\ref{prop:outcomes}(b) no $\delta$-valid outcome procedure that certifies $P$-almost surely has $\Ex_P[\tau]<L/I^\ast_{\min}$.
\end{thmparts}
\end{proposition}

\begin{proof}
(a) If each $\sigma\in\Sigma$ is the profile of an episode $z_\sigma$, the distribution $\sum_\sigma p_\sigma\,\delta_{z_\sigma}$ has outcome pair $\sum_\sigma p_\sigma\,\phi(\sigma)$, so every point of $\mathcal A_\Sigma$ lies in $\mathcal A$.
The proof of Proposition~\ref{prop:outcomes}(a) uses only that the pairs lie in the triangle, so it gives $I^\ast_j(\Sigma)\ge I_j$, and $\mathcal A\subseteq\mathcal A_\Sigma$ gives $I^\ast_j(\Sigma)\le I^\ast_j$.
Write $F(c,e)=\KL(q_P\,\|\,q_{c,e})$.
The map $(c,e)\mapsto q_{c,e}$ is affine and $\KL(q_P\,\|\,\cdot\,)$ is convex and lower semicontinuous, so $F$ is too.
Since $P$ is interior, $q_P$ gives positive mass to every outcome, so $F$ is finite exactly on the open triangle $T^\circ=\{0<e<c<1\}$, where it is continuous.
Let $x\in V_j$.
The point $x_P=(C,CR)$ lies in $\mathcal A\subseteq\mathcal A_\Sigma$ and in $T^\circ$.
For small $t>0$ the point $(1-t)x+tx_P$ therefore lies in $T^\circ$ and in $V_j$, which is the intersection of a convex set with an open half-plane.
So $V_j\cap T^\circ$ is nonempty and $I^\ast_j(\Sigma)<\infty$.
The polygon $\bar V_j$ is compact, so $F$ attains its minimum $m$ over $\bar V_j$ at some $x_0$, and $m\le I^\ast_j(\Sigma)$ because $V_j\subseteq\bar V_j$.
Hence $x_0\in T^\circ$.
For $y\in V_j\cap T^\circ$ and $t\in(0,1]$ the point $x_0+t(y-x_0)$ lies in $V_j\cap T^\circ$, and letting $t\to0$ gives $I^\ast_j(\Sigma)\le F(x_0)=m$ by continuity.

(b) Fix $Q\in\nullset$ and let $x_Q=(\Ex_Q\bar D,\Ex_Q\bar W)$, which lies in $\mathcal A\subseteq\mathcal A_\Sigma$.
If $C_Q>0$ and $R_Q>\alpha$, then $x_Q\in V_R$; otherwise $C_Q<\gamma$ and $x_Q\in V_C$.
Let $j$ be that side, which is retained because $V_j$ contains $x_Q$.
Under $Q$ the outcomes are i.i.d.\ with law $q_{x_Q}\in\mathcal Q_j$, so for each $f\in F_j$ the product $\prod_{i\le n}f(D_i,W_i)$ is a nonnegative supermartingale started at $1$, and by monotone convergence so is the mixture $S^j$.
Lemma~\ref{lem:ville} gives $Q(N^\ast_\delta<\infty)\le Q(\sup_n S^j_n\ge 1/\delta)\le\delta$.
The same argument shows that the test is $\delta$-valid for every i.i.d.\ sequence of outcomes with a law in $\mathcal Q_R\cup\mathcal Q_C$, whether or not a distribution of episodes produces that law.

(c) If both sides are dropped, then $N^\ast_\delta=0$ and $I^\ast_{\min}(\Sigma)=\infty$, so (c) holds with $L/\infty=0$.
Otherwise fix a retained side $j$ and a minimiser $x^\ast_j$ from (a), and put $q^\ast_j=q_{x^\ast_j}$ and $f^\ast_j=q_P/q^\ast_j$.
Since $F(x^\ast_j)<\infty$, $q^\ast_j$ gives positive mass to every outcome, and $f^\ast_j$ is positive and finite.
It lies in $\mathcal E_j$.
Indeed, for $q\in\mathcal Q_j$ and $t\in[0,1]$ the law $(1-t)q^\ast_j+tq$ lies in $\mathcal Q_j$, because $\bar V_j$ is convex and $(c,e)\mapsto q_{c,e}$ is affine.
So $h(t)=\KL\bigl(q_P\,\|\,(1-t)q^\ast_j+tq\bigr)$ is smallest at $t=0$, and its right derivative there, $1-\Ex_q f^\ast_j$, is nonnegative.
Also $\Ex_P\log f^\ast_j(D,W)=\KL(q_P\,\|\,q^\ast_j)=I^\ast_j(\Sigma)$.
Thus $f^\ast_j$ is the likelihood ratio of $q_P$ to its reverse information projection on $\mathcal Q_j$, the growth-optimal e-variable of \citet{grunwald2024safe}.
The function $f\mapsto\Ex_P\log f(D,W)$ is continuous at $f^\ast_j$, and $F_j$ is dense in $\mathcal E_j$.
So for every $\varepsilon>0$ some $f_j\in F_j$ is positive on $\mathcal O$ and has $\tilde g_j=\Ex_P\log f_j(D,W)\ge I^\ast_j(\Sigma)-\varepsilon$.
Since $S^j_n\ge\rho_{f_j}\prod_{i\le n}f_j(D_i,W_i)$, side $j$ has reached $1/\delta$ once $\sum_{i\le n}\log f_j(D_i,W_i)\ge L+\log(1/\rho_{f_j})$.
Under $P$ these increments are i.i.d.\ with mean $\tilde g_j$ and take at most three values.
Let $\varepsilon<I^\ast_{\min}(\Sigma)$, which is positive by (a).
Lemma~\ref{lem:hitting}, applied to the retained sides, gives for every $\eta>0$
\begin{equation*}
\limsup_{\delta\to0}\frac{\Ex_P[N^\ast_\delta]}{L}\;\le\;\frac{1+\eta}{I^\ast_{\min}(\Sigma)-\varepsilon},
\end{equation*}
and letting $\varepsilon,\eta\to0$ gives the upper bound.
In particular $\Ex_P[N^\ast_\delta]<\infty$, so the test certifies $P$-almost surely.
Let $q\in\mathcal Q_R\cup\mathcal Q_C$ with $\KL(q_P\,\|\,q)<\infty$, and let $A=\{N^\ast_\delta<\infty\}$.
By (b), $q(A)\le\delta$, so Lemma~\ref{lem:com} with one source gives $\Ex_P[N^\ast_\delta]\,\KL(q_P\,\|\,q)\ge\kl(1\,\|\,q(A))\ge L$.
Taking the infimum over $q$ and using (a) gives $\Ex_P[N^\ast_\delta]\ge L/I^\ast_{\min}(\Sigma)$.
The last claim is Proposition~\ref{prop:outcomes}(b) with $\beta=0$, since $\kl(1\,\|\,\delta)=L$.
\end{proof}

The proof uses only that $\mathcal A_\Sigma$ is a closed convex subset of the triangle that contains $\mathcal A$.
For any randomized policy, a closed convex set that is known in advance to contain $\mathcal A$ therefore gives a valid outcome test with the corresponding rate, although $\mathcal E_j$ may then need infinitely many constraints.
With the closure of $\mathcal A$ itself, the first-order mean for almost-sure certification is $L/I^\ast_{\min}$, since $\KL(q_P\,\|\,q_{c,e})$ is continuous wherever finite and each retained side admits a strict violation. For fixed $0<\beta<1$, stopping immediately without certification with probability $\beta$ and otherwise running that test gives first-order mean $(1-\beta)L/I^\ast_{\min}$. This matches Proposition~\ref{prop:outcomes}(b) to first order as $\delta\to0$.

\begin{remark}[Sources of information gain]\label{rem:decomposition}
For a finite mixture with at least one violable constraint, Proposition~\ref{prop:tagged} separates the gain over the generic outcome test into three factors:
\begin{equation*}
\frac{\bar I_{\min}}{I_{\min}}
\;=\;\frac{I^\ast_{\min}}{I_{\min}}
\cdot\frac{I^{\mathrm{ID}}_{\min}}{I^\ast_{\min}}
\cdot\frac{\bar I_{\min}}{I^{\mathrm{ID}}_{\min}} .
\end{equation*}
Each factor is at least one. They measure the contributions of knowing the attainable outcome laws, recording the selected rule ID, and observing the other rules' outcomes, in that order.
The structure also informs the complete-episode bet bounds $b_R$ and $b_C$. With generic bounds, even a complete-episode test can have a lower rate than the structured outcome test. In the coin example of Proposition~\ref{prop:outcomes}(d), $I^\ast_C=\infty$, while the complete-episode coverage growth with $\mu<1/\gamma$ is at most $\log(c/\gamma)=0.014$, below $I^\ast_{\min}=0.051$.
When some episode makes every component diagnose wrongly and some makes every component defer, Proposition~\ref{prop:outcomes}(c) gives $I^\ast_{\min}=I_{\min}$ and the complete-episode bet bounds take their generic values.
This holds for every clinical pair in Appendix~\ref{app:exp-pilot}. Complete episodes improve on the best outcome-only rate by a median factor of $1.065$ there.
Table~\ref{tab:tagged-clinical} gives a conservative benchmark for recording selected rule IDs in CROS-Mix using component marginals. Appendix~\ref{app:controlled-logs} isolates the gain from each change on paired synthetic records.
\end{remark}

\begin{remark}[Mixtures in practice]\label{rem:mixtures}
If the finite family admits a safe mixture, some cost-optimal solution uses at most three rules \citep[Proposition~1]{wu2026cros}. A single rule may suffice. CROS-Mix uses three.
Drawing one rule independently on each complete episode recovers the exact outcome test at a single look. At an interior $P$, applying the dense betting mixture to those outcomes gives a valid sequential test with first-order mean time $L/I_{\min}$.
In a simulated half-and-half mixture of two threshold rules with $(R,C)=(0.175,0.74)$, $\bar I_{\min}/I_{\min}=1.56$.
At $\delta=0.05$ the conditional-mean test stopped after $535$ episodes on average, against $809$ for the outcome-only test.
At a single look the gain is not automatic, because Lemma~\ref{lem:exact} needs binary outcomes.
At $n=800$ the exact outcome-only test certified in $81\%$ of runs, the conditional-mean test in $66\%$ with a grid of ten bets and in $83\%$ with oracle bets.
\end{remark}

\subsection{Selected Rule IDs and the Four Records}\label{app:tagging}

Write $p$ for the profile law under $P$ and $q$ for an alternative profile law. Here $m_k(q)$ is rule $k$'s outcome law and $m(q)=\sum_k w_k m_k(q)$ is the law of the outcome alone, where $w_k>0$ are the known mixture weights.
Let $t(q)$ be the joint law of the selected rule ID and outcome, with probabilities $t(q)(k,o)=w_km_k(q)(o)$ on pairs $(k,o)$ that can occur under $\Sigma$.
For $\sigma\in\Sigma$, write $g_R(\sigma)=\bar W(\sigma)-\alpha\bar D(\sigma)$ and $g_C(\sigma)=\gamma-\bar D(\sigma)$, where $(\bar D,\bar W)=\phi(\sigma)$.
For a side $j$ that can fail, its closed set of null profile laws is $\mathcal V_j=\{q:\Ex_q[g_j]\ge 0\}$ inside the simplex on $\Sigma$. It is the closure of the strict null because mixtures with a strictly violating law approach every boundary point. For a side that cannot fail set $\mathcal V_j=\emptyset$.

\begin{proposition}[Selected rule IDs and strict gains]\label{prop:tagged}
Let $P$ be interior and let $\Sigma$ be the known set of attainable profiles of the frozen finite mixture. For each side $j\in\{R,C\}$,
\begin{align*}
I_j^\ast&=\min_{q\in\mathcal V_j}\KL(m(p)\|m(q)),
&I_j^{\mathrm{ID}}&=\min_{q\in\mathcal V_j}\sum_k w_k\KL(m_k(p)\|m_k(q)),\\
\bar I_j&=\min_{q\in\mathcal V_j}\KL(p\|q),&&
\end{align*}
where a minimum over the empty set is $+\infty$.
These rates satisfy $I_j\le I_j^\ast\le I_j^{\mathrm{ID}}\le\bar I_j$.
On records $(k,o)$ there is a $\delta$-valid test with $\Ex_P[N^{\mathrm{ID}}_\delta]/L\to 1/I^{\mathrm{ID}}_{\min}$ as $\delta\to0$, where $I^{\mathrm{ID}}_{\min}=\min_j I_j^{\mathrm{ID}}$. On the same records, every $\delta$-valid procedure that certifies under $P$ with probability at least $1-\beta>\delta$ satisfies $\Ex_P[\tau]\ge\kl(1-\beta\|\delta)/I^{\mathrm{ID}}_{\min}$.
For a violable side, each adjacent pair of rates is equal exactly under its condition below, and otherwise the gain is strict. Parts (b) and (c) assume that $p$ has full support on $\Sigma$.
\begin{thmparts}
\item \emph{Knowing the structure.} $I_j=I_j^\ast$ exactly when the generic KL projection is attainable: some $q\in\mathcal V_j$ has an outcome law $m(q)$ whose coverage and error mass are $(C,\alpha C)$ on the risk side or $(\gamma,\gamma R)$ on the coverage side.
\item \emph{Recording the selected rule ID.} $I_j^\ast=I_j^{\mathrm{ID}}$ exactly when, at a minimizer $q^\star$ for $I_j^{\mathrm{ID}}$, the ratios $m_k(p)(o)/m_k(q^\star)(o)$ agree across all rules that can produce $o$, for each outcome $o$.
\item \emph{Observing the full profile.} $I_j^{\mathrm{ID}}=\bar I_j$ exactly when the selected rule ID and its outcome determine the side score $\bar W-\alpha\bar D$ on the risk side or $\gamma-\bar D$ on the coverage side.
\end{thmparts}
In each adjacent comparison, the joint rate, the minimum over the two sides, increases exactly when every side that attains the coarser record's minimum increases.
\end{proposition}

\begin{proof}
\emph{Rates and validity.}
Every profile law $q$ on $\Sigma$ is induced by a law of episodes, by assigning the mass of each profile to an episode that realizes it.
For the full-episode divergence one can lift $q$ using the conditional episode laws under $P$ on profiles of positive $p$-mass and an arbitrary representative on the other profiles. The chain rule then gives the divergence $\KL(p\|q)$. Data processing gives the reverse inequality for every lift, so the full-episode characterization following Proposition~\ref{prop:outcomes} gives the third formula. The first is Proposition~\ref{prop:profiles}(a). Since the rule selection probabilities $w_k$ are fixed, $\KL(t(p)\|t(q))=\sum_k w_k\KL(m_k(p)\|m_k(q))$. Data processing from profiles to pairs $(k,o)$ and then to outcomes alone gives the remaining rate ordering.

For a retained side, the image $t(\mathcal V_j)$ is compact and convex. The minimum $I_j^{\mathrm{ID}}$ is finite because mixing a strictly violating law with a small share of $p$ preserves the violation and puts positive mass on the support of $t(p)$. Lower semicontinuity gives a minimizer $t^\star$, and mixing its profile law with that strict null approaches the minimum from strict alternatives. Thus Lemma~\ref{lem:com} gives the stated lower bound by testing against each strict null and minimizing over the sides.
The ratio $f^\star=t(p)/t^\star$ on the support of $t(p)$, extended by zero elsewhere, has expectation at most one under every $t(q)$ in $t(\mathcal V_j)$: the directional derivative of $\KL(t(p)\|\cdot)$ from $t^\star$ toward $t(q)$ is $1-\Ex_{t(q)}f^\star\ge0$. Its expected log under $t(p)$ is exactly $I_j^{\mathrm{ID}}$. Mixing $f^\star$ with a small positive share of the constant factor one gives a positive admissible factor with growth arbitrarily close to this rate, including when $p$ has zero-mass profiles.
On each retained side, mix products of factors from a countable dense set of admissible factors with positive weights, as in Proposition~\ref{prop:profiles}. Each side's process is a nonnegative supermartingale under its null, so the first time all retained sides have crossed $1/\delta$ is $\delta$-valid. For any small $\varepsilon>0$, the mixture includes a positive factor on each retained side with growth at least $I_j^{\mathrm{ID}}-\varepsilon$. Its log increments are bounded on the finite alphabet, and its mixture weight adds a constant to its log threshold. Lemma~\ref{lem:hitting} gives finite mean and $\limsup_{\delta\to0}\Ex_P[N^{\mathrm{ID}}_\delta]/L\le(1+\eta)/(I_{\min}^{\mathrm{ID}}-\varepsilon)$ for every $\eta>0$. Letting $\eta,\varepsilon\to0$ gives the matching upper limit. The test certifies immediately when both sides are structurally safe.
The same construction with a conservative superset of attainable profiles controls the expanded null. Its optimized rate is a lower bound on the exact rate since the expanded model includes every true alternative.

\emph{(a) Knowing the structure.}
The generic KL minimizer for outcomes alone is unique since $m(p)$ gives positive mass to all three outcomes. The Bernoulli chain rule in Proposition~\ref{prop:outcomes}(a) gives its coverage and error mass as $(C,\alpha C)$ or $(\gamma,\gamma R)$, respectively. The structured null is a compact subset of the generic one, so equality holds exactly when this minimizer is attainable in the structured model. Its boundary moments then place it in the image of $\mathcal V_j$.

\emph{(b) Recording the selected rule ID.}
Fix a profile minimizer $q^\star$ for $I_j^{\mathrm{ID}}$. Full support of $p$ on $\Sigma$ implies that both $t(p)$ and $t(q^\star)$ are positive on the reachable alphabet. By the KL chain rule, the divergence for $(k,o)$ is the outcome divergence plus the expected conditional KL between the laws of the rule ID given the outcome. If the rates are equal, this conditional divergence is zero and $q^\star$ attains the minimum outcome divergence. Equality of the conditional laws makes $t(p)(k,o)/t(q^\star)(k,o)=m_k(p)(o)/m_k(q^\star)(o)$ constant across the rules that can produce $o$, for each $o$.
Conversely, suppose these ratios agree for each $o$. Their common value is $r(o)=m(p)(o)/m(q^\star)(o)$ by summing over $k$. For every $q\in\mathcal V_j$, the derivative at $t(q^\star)$ toward $t(q)$ is
\begin{equation*}
1-\sum_{k,o}t(q)(k,o)\,r(o)=1-\sum_o m(q)(o)\,r(o)\ge0.
\end{equation*}
The right-hand derivative is also the derivative of the outcome divergence from $m(q^\star)$ toward $m(q)$. By convexity $m(q^\star)$ minimizes the outcome divergence. The common ratios make the conditional divergence zero, so the rates agree.

\emph{(c) Observing the full profile.}
On a violable side let $b_j=\max_{\sigma}g_j(\sigma)>0$. Under interior $P$ the growth $\Ex_p\log(1-\lambda g_j)$ has a positive derivative at zero. Full support makes this growth tend to $-\infty$ as $\lambda\uparrow1/b_j$, so it has a maximizer $\lambda^\star\in(0,1/b_j)$. The first-order equation gives the full-profile minimizer $q^F(\sigma)=p(\sigma)/(1-\lambda^\star g_j(\sigma))$, as in the proof of Theorem~\ref{thm:rand}(d).
Augmenting a profile with the independently drawn rule ID preserves its divergence. Passing to pairs $(k,o)$ loses the expected conditional KL between the profile laws given the pair. If $I_j^{\mathrm{ID}}=\bar I_j$, then data processing must be an equality at $q^F$. Bayes' rule gives equality of the conditional profile laws exactly when $p(\sigma)/q^F(\sigma)=1-\lambda^\star g_j(\sigma)$ is constant over the profiles that can give each reachable pair $(k,o)$. Because $\lambda^\star>0$, this means the rule ID and outcome determine $g_j$.
Conversely, if $(k,o)$ determines $g_j$, then $1-\lambda^\star g_j$ is a positive factor on those pairs with null expectation at most one and expected log $\bar I_j$. Gibbs' inequality gives $\KL(t(p)\|t(q))\ge\bar I_j$ for every $q\in\mathcal V_j$, proving equality of the rates.

Finally, in an adjacent comparison where no side rate decreases, the minimum increases precisely when every side attaining the earlier minimum increases. This applies also when a structurally safe side leaves the set of bottlenecks.
\end{proof}

Table~\ref{tab:records} collects the four records of Proposition~\ref{main:outcomes}, the unsafe laws that each allows, and the lower bounds that apply to it.

\begin{table}[!htbp]
\caption{Which lower bound applies to a record? Fix a policy before calibration. Cases are i.i.d.\ under $P$, with selective risk $0<R<\alpha$ and coverage $\gamma<C<1$. Let $A$ be the event of issuing a certificate in finite time. A $\delta$-valid test has $Q(A)\le\delta$ for every allowed law $Q$ with $R_Q>\alpha$ or $C_Q<\gamma$. Write $B_\beta=\kl(1-\beta\|\delta)$ and $L=\log(1/\delta)$. The last two columns give lower bounds on the expected decision time $\Ex_P[\tau]$; they also bound $n$ whenever $\tau\le n$.}
\label{tab:records}

\centering\small
\setlength{\tabcolsep}{4pt}
\renewcommand{\arraystretch}{1.1}
\begin{tabularx}{\linewidth}{@{}l >{\raggedright\arraybackslash}X c c@{}}
\toprule
Observed record & Allowed unsafe laws and information per case
 & \shortstack{Finite power\\$P(A)\ge 1-\beta>\delta$}
 & \shortstack{Power one\\$P(A)=1$}\\
\midrule
Outcome $o=(D,W)$
 & Allow all unsafe laws on the three outcomes: defer, correct, wrong.
   No coin model is needed.
   $I_{\min}=\min\{C\,\kl(R\|\alpha),\,\kl(C\|\gamma)\}$.
 & $B_\beta/I_{\min}$ & $L/I_{\min}$\\
Outcome, known joint outcomes
 & With known mixture weights and possible joint outcome vectors, the null closure
   is $\{m(q):q\in\mathcal V\}$.
   $I^*_{\min}=\min_{q\in\mathcal V}\KL(m(p)\|m(q))$.
 & $B_\beta/I^*_{\min}$ & $L/I^*_{\min}$\\
Outcome and rule ID
 & The null laws on $(k,o)$ have mass $w_k m_k(q)(o)$, with $q\in\mathcal V$
   in the closure.
   $I^{\rm ID}_{\min}=\min_{q\in\mathcal V}\sum_k w_k\,\KL(m_k(p)\|m_k(q))$.
 & $B_\beta/I^{\rm ID}_{\min}$ & $L/I^{\rm ID}_{\min}$\\
Complete episode $Z$
 & Allow all unsafe episode laws $Q$ on the common path, keeping the
   law of the policy's coins fixed. Every rule can be replayed.
   $\bar I_{\min}=\inf_{Q\ {\rm unsafe}}\KL(P\|Q)$.
 & $B_\beta/\bar I_{\min}$ & $L/\bar I_{\min}$\\
\bottomrule
\end{tabularx}
\par\smallskip
\begin{minipage}{\linewidth}\small
Notation is that of Proposition~\ref{prop:tagged}, with $\mathcal V=\mathcal V_R\cup\mathcal V_C$; for a finite mixture,
$\bar I_{\min}=\min_{q\in\mathcal V}\KL(p\|q)$.
All rates coincide for a deterministic policy.
Omit any side that cannot fail. Otherwise each row admits a test that certifies
$P$-almost surely with mean certification time
$\Ex_P[N]\sim L/I$ as $\delta\downarrow0$, for that row's rate $I$
(Theorems~\ref{thm:single} and~\ref{thm:rand}, Propositions~\ref{prop:outcomes}, \ref{prop:profiles} and~\ref{prop:tagged}).
\end{minipage}
\end{table}

\subsection{Mixtures on Complete Episodes}\label{app:mixtures}\label{app:levers-data}

For a deterministic policy the risk and coverage increments are $X=\alpha D-W\in\{-(1-\alpha),0,\alpha\}$ and $Y=D-\gamma\in\{-\gamma,1-\gamma\}$.
Let $\pi_1,\dots,\pi_K$ be deterministic frozen policies with coverages $C_k$, error masses $e_k=C_kR_k$ and increments $X_k=\alpha D_k-W_k$ and $Y_k=D_k-\gamma$.
For $w$ in the simplex $\Delta_K$, the mixture $\pi_w$ runs $\pi_k$ with probability $w_k$, with a coin drawn afresh on each episode and independent of it.
Write $c(w)=\sum_kw_kC_k$ and $e(w)=\sum_kw_ke_k$.

\begin{proposition}[Outcomes average, complete episodes pool]\label{prop:pool}
\begin{thmparts}
\item The realized outcomes of $\pi_w$ are those of a policy with coverage $c(w)$ and selective risk $e(w)/c(w)$, and the rates of the betting test on them,
\begin{equation*}
I_R(w)=c(w)\,\phi_\alpha\bigl(e(w)/c(w)\bigr),\qquad I_C(w)=\psi_\gamma\bigl(c(w)\bigr),
\end{equation*}
with $\phi_\alpha(r)=\kl(r\|\alpha)\mathbf 1\{r<\alpha\}$, $\psi_\gamma(c)=\kl(c\|\gamma)\mathbf 1\{c>\gamma\}$ and $I_R(w)=0$ if $c(w)=0$, are convex in $w$.
In particular $I_R(w)\le\sum_kw_kI_R(\pi_k)$ and $I_C(w)\le\sum_kw_kI_C(\pi_k)$.
\item With complete episodes, let
\begin{equation*}
\bar I_R(w)=\sup_{0\le\lambda<1/(1-\alpha)}\Ex\log\Bigl(1+\lambda\sum_kw_kX_k\Bigr),\qquad
\bar I_C(w)=\sup_{0\le\mu<1/\gamma}\Ex\log\Bigl(1+\mu\sum_kw_kY_k\Bigr).
\end{equation*}
Then $\bar I_R$, $\bar I_C$ and $\bar I_{\min}=\min\{\bar I_R,\bar I_C\}$ are quasi-concave on $\Delta_K$.
\item Let $K=2$ and $\alpha=0.25$, and let both policies always diagnose, each wrong on 15\% of episodes. At $w=(\frac12,\frac12)$, $I_R(w)=\kl(0.15\|0.25)=0.02976$ whatever the dependence between the two errors, while $\bar I_R(w)=0.07974$ if the errors never coincide and $0.05680$ if they are independent. These are $2.68$ and $1.91$ times the information of either component.
\end{thmparts}
\end{proposition}

\begin{proof}
(a) Given the episode, the realized outcome equals $(D_k,W_k)$ with probability $w_k$, so $P(D{=}1)=c(w)$ and $P(W{=}1)=e(w)$, and the outcomes of successive episodes are i.i.d.
For positive coverage, maximizing the two concave expected log-wealths as in Theorem~\ref{thm:single} gives the stated rates. The risk optimum is zero for $R\ge\alpha$ and the coverage optimum is zero for $C\le\gamma$, since the respective derivatives at zero are nonpositive. With $c(w)=0$ the risk increment is identically zero. For $R=0$ or $C=1$ take the corresponding one-sided limit of the Kelly bet. These endpoints can have positive rates.
The function $\phi_\alpha$ is convex on $[0,1]$: it equals $\kl(\cdot\|\alpha)$ on $[0,\alpha]$, where it is convex and decreasing with derivative $0$ at $\alpha$, and it vanishes on $[\alpha,1]$, so its derivative is nondecreasing.
Its perspective $(c,e)\mapsto c\,\phi_\alpha(e/c)$, extended by $0$ at $c=e=0$, is jointly convex \citep[Section~3.2.6]{boyd2004}.
Since $(c(w),e(w))$ is linear in $w$, $I_R(w)$ is convex.
Likewise $\psi_\gamma$ is convex and $c(w)$ is linear.
The two inequalities are Jensen's inequality on the simplex, whose vertices are the components.

(b) Let $\Theta=\{\theta\in[0,\infty)^K:\sum_k\theta_k<1/(1-\alpha)\}$.
Since $X_k\ge-(1-\alpha)$, the variable $1+\sum_k\theta_kX_k$ lies in $[1-(1-\alpha)\sum_k\theta_k,\,1+\alpha\sum_k\theta_k]$ and is positive on $\Theta$, so $f(\theta)=\Ex\log(1+\sum_k\theta_kX_k)$ is finite and concave on the convex set $\Theta$.
For $w\in\Delta_K$, $\bar I_R(w)=\sup\{f(\lambda w):0\le\lambda<1/(1-\alpha)\}$.
Fix $t\in\mathbb R$ and let $U_t=\{\theta\in\Theta:f(\theta)>t\}$, which is convex.
If $t<0$, then $f(0)=0>t$ and $\{w:\bar I_R(w)>t\}=\Delta_K$.
If $t\ge0$, then $0\notin U_t$, and $w\in\Delta_K$ satisfies $\bar I_R(w)>t$ if and only if $\lambda w\in U_t$ for some $\lambda>0$, that is, if and only if $w\in\mathrm{cone}(U_t)=\{\lambda\theta:\lambda>0,\theta\in U_t\}$; any $\theta=w/\lambda\in U_t$ has $1/\lambda=\sum_k\theta_k<1/(1-\alpha)$.
The cone generated by a convex set is convex: $t'\lambda_1\theta_1+(1-t')\lambda_2\theta_2=\nu(s\theta_1+(1-s)\theta_2)$ with $\nu=t'\lambda_1+(1-t')\lambda_2$ and $s=t'\lambda_1/\nu$.
So every strict superlevel set of $\bar I_R$ on $\Delta_K$ is convex, and $\bar I_R$ is quasi-concave.
The coverage side is the same with $Y_k\ge-\gamma$ and $\sum_k\theta_k<1/\gamma$.
A minimum of quasi-concave functions is quasi-concave.

(c) With outcomes, each case is a wrong diagnosis with probability $0.15$, so $I_R(w)=\kl(0.15\|0.25)$.
If the errors never coincide, $\bar W=\frac12(W_1+W_2)$ is $0$ on 70\% of episodes and $\frac12$ on 30\%, so $\alpha-\bar W$ takes the values $0.25$ and $-0.25$.
The derivative of $0.7\log(1+0.25\lambda)+0.3\log(1-0.25\lambda)$ is positive on $[0,4/3)$, so the supremum is its value at $\lambda=4/3$, $0.7\log\frac43+0.3\log\frac23=0.07974$.
If the errors are independent, $\bar W$ is $0$, $\frac12$ and $1$ with probabilities $0.7225$, $0.255$ and $0.0225$, and numerical maximization gives $0.05680$.
For each deterministic component the realized and averaged risk increments coincide, giving $I_R=0.02976$ directly.
\end{proof}

The bet ranges in (b) are those that are valid for every policy.
If no episode can make every component diagnose wrongly, $b_R<1-\alpha$ in Theorem~\ref{thm:rand} and larger bets are valid, which can only raise $\bar I_R$.
In the cohort of Section~\ref{sec:experiments}, every two-policy mixture has an episode on which all its components diagnose wrongly and one on which all defer, so the two ranges coincide.
The size of the gain follows from an expansion of the growth rate at small margins.

\begin{lemma}[Small margins]\label{lem:smallmargin}
Let $Y$ take values in $[-b,a]$ with $a,b>0$, let $M=\max\{a,b\}$, $m=\Ex Y>0$ and $v=\Ex Y^2$, and let $G(\lambda)=\Ex\log(1+\lambda Y)$ for $0\le\lambda<1/b$.
If $m\le v/(4M)$, then
\begin{equation*}
\sup_{0\le\lambda<1/b}G(\lambda)=\frac{m^2}{2v}(1+r),\qquad |r|\le\frac{128}{3}\,\frac{Mm}{v}.
\end{equation*}
\end{lemma}

\begin{proof}
For $|u|\le\frac12$, $\log(1+u)=u-u^2/2+u^3/(3(1+\xi)^3)$ for some $\xi$ between $0$ and $u$, so the remainder is at most $\frac83|u|^3$ in absolute value.
For $0\le\lambda\le1/(2M)$ we have $|\lambda Y|\le\frac12$ and $\Ex|Y|^3\le Mv$, hence
\begin{equation*}
\Bigl|G(\lambda)-\lambda m+\tfrac12\lambda^2v\Bigr|\le\tfrac83\lambda^3Mv.
\end{equation*}
\emph{Lower bound.} At $\lambda_0=m/v\le1/(4M)$, $G(\lambda_0)\ge\frac{m^2}{2v}-\frac83\frac{Mm^3}{v^2}=\frac{m^2}{2v}\bigl(1-\frac{16}{3}\frac{Mm}{v}\bigr)$.
\emph{Upper bound.} $G$ is concave with $G'(\lambda)=\Ex[Y/(1+\lambda Y)]=m-\lambda\Ex[Y^2/(1+\lambda Y)]$.
Since $0<1+\lambda Y\le1+\lambda M$, $G'(\lambda)\le m-\lambda v/(1+\lambda M)$.
At $\lambda_1=2m/v\le1/(2M)$ this gives $G'(\lambda_1)\le m-2m/\frac32<0$, so by concavity the supremum of $G$ is attained on $[0,\lambda_1]$.
There, $G(\lambda)\le\lambda m-\frac12\lambda^2v+\frac83\lambda_1^3Mv\le\frac{m^2}{2v}+\frac{64}{3}\frac{Mm^3}{v^2}=\frac{m^2}{2v}\bigl(1+\frac{128}{3}\frac{Mm}{v}\bigr)$.
\end{proof}

The constant is loose: for the risk side of a policy with $C=0.8$ at $R=0.24$, $0.22$ and $0.20$ the exact supremum lies 1.8\%, 5.4\% and 9.0\% below $m^2/(2v)$.

\begin{proposition}[Size of the gain]\label{prop:share}
Let a randomized frozen policy be observed with complete episodes, and fix one side: on the risk side $X=\alpha D-W$, $a=\alpha$ and $b=1-\alpha$; on the coverage side $X=D-\gamma$, $a=1-\gamma$ and $b=\gamma$.
Let $\bar X=\Ex[X\mid Z]$ and $0<\bar b\le b$ the supremum of $-\bar X$ over admissible episodes; let $m=\Ex X>0$, $\sigma^2=\mathrm{Var}(X)$, $\bar\sigma^2=\mathrm{Var}(\bar X)>0$ and $s=\Ex\,\mathrm{Var}(X\mid Z)/\sigma^2=1-\bar\sigma^2/\sigma^2$.
Let $I=\sup_{0\le\lambda<1/b}\Ex\log(1+\lambda X)$ be the rate on outcomes and $\bar I=\sup_{0\le\lambda<1/\bar b}\Ex\log(1+\lambda\bar X)$ the rate on complete episodes.
If $m\le\bar\sigma^2/4$, then
\begin{equation*}
\frac{\bar I}{I}=\frac{\sigma^2+m^2}{\bar\sigma^2+m^2}\cdot\frac{1+\bar r}{1+r},\qquad |r|,\,|\bar r|\le\frac{43\,m}{\bar\sigma^2+m^2}.
\end{equation*}
Hence $\bar I/I=(1+o(1))/(1-s)$ as $m\downarrow0$ with $\bar\sigma^2$ bounded away from zero.
For a mixture of two deterministic policies with weights $\frac12$ whose increments have variances $\tau^2$, correlation $\rho$ and means $m_1$ and $m_2$,
\begin{equation*}
\frac{1}{1-s}=\frac{2}{1+\rho}\Bigl(1+\frac{(m_1-m_2)^2}{4\tau^2}\Bigr).
\end{equation*}
\end{proposition}

\begin{proof}
$X$ takes values in $[-b,a]$ and $\bar X$ in $[-\bar b,a]$, with $M=\max\{a,b\}<1$.
Both have mean $m$, and their second moments are $v=\sigma^2+m^2$ and $\bar v=\bar\sigma^2+m^2\le v$.
Since $m\le\bar\sigma^2/4\le\bar v/(4M)\le v/(4M)$, Lemma~\ref{lem:smallmargin} applies to both, with $|r|\le\frac{128}{3}Mm/v\le43m/\bar v$ and $|\bar r|\le43m/\bar v$.
Dividing the two expansions gives the identity, and $v/\bar v\to\sigma^2/\bar\sigma^2=1/(1-s)$ as $m\to0$.
For the two-component mixture, $X$ equals $X_1$ or $X_2$ with probability $\frac12$ each, independently of $Z$, and $\bar X=\frac12(X_1+X_2)$.
So $\sigma^2=\frac12(\Ex X_1^2+\Ex X_2^2)-m^2=\tau^2+\frac14(m_1-m_2)^2$ and $\bar\sigma^2=\frac14(2\tau^2+2\rho\tau^2)=\frac12\tau^2(1+\rho)$.
\end{proof}

The rate on outcomes $I$ is $I_R=C\,\kl(R\|\alpha)$ or $I_C=\kl(C\|\gamma)$ of the mixture, by the Kelly computation of Theorem~\ref{thm:single}, and $\bar I$ is $\bar I_R$ or $\bar I_C$ of Theorem~\ref{thm:rand}.
The certification time depends on the smaller of the two rates, and complete episodes can change which side is smaller.
So Figure~\ref{fig:levers} predicts $\bar I_{\min}$ by the smaller of the two predicted rates $I_R/(1-s_R)$ and $I_C/(1-s_C)$.
Predicting with the side that binds on outcomes instead misses the 1,388 mixtures of the cohort whose bottleneck switches, with errors of up to 16\%.
On the coverage side, whose margin can be large, the prediction is off by a median of 0.06\% at margins below 0.03 but overstates the gain by a median of 6.5\% at margins above 0.2, as the expansion suggests.

\section{Experimental Details and Supporting Results}\label{app:experiments}

\subsection{Data, Policies and Provenance}\label{app:exp-data}

The clinical replay uses MIMIC-IV-ED v2.2 \citep{johnson2023mimicived} and MIMIC-IV-Ext-CDS v1.0.2 \citep{gaber2025cds,gaber2025workflows}, distributed through PhysioNet \citep{pollard2026physionet}.
The cohort of \citet{wu2026cros} has 1,834 emergency-department episodes, one per patient, split into 935 episodes for training the ranker, 165 for selecting policies, 367 for calibration and 367 for testing.
Each episode carries a reference diagnosis among nine abdominal classes.
The agent runs along a common path of 12 test groups, so every episode has 13 stages, $t=0,\dots,12$.
At each stage it records a probability vector over the nine classes, whose maximum is the current diagnosis, and the cumulative cost of the tests run so far.
The full workup costs 51.9, and deferral adds 10.

A gradient-boosted classifier predicts, from features of the stage-$t$ state, whether the current diagnosis is wrong.
It is trained on the 935 training episodes.
Its scores on those episodes are five-fold out-of-fold scores; the other episodes are scored by the model fitted on all 935.
Policy $(h,\theta)$ diagnoses at the first stage $t\le h$ whose score is at most $\theta$, and defers at stage $h$ otherwise.
The family has 130 such policies, with thresholds taken as quantiles of the selection-split scores.
The order of 12 policies and the mixture CROS-Mix were chosen on the selection split.
CROS-Mix has weights 0.322, 0.044 and 0.633 on $(h,\theta)=(1,0.3805)$, $(1,0.4506)$ and $(3,0.3286)$.
DET is $(3,0.3286)$, and SINGLE, the first policy of the order, is $(10,0.2113)$.

We rebuilt the ranker, the candidate family, the order and the mixture of \citet{wu2026cros} with its released code, and reproduced its published results:
\begin{itemize}
\item SINGLE: 282 autonomous diagnoses with 48 errors, exact $p=0.0021$;
\item the realized draw of CROS-Mix: 280 autonomous diagnoses with 51 errors, $p=0.0044$;
\item DET on the test split: risk 0.175, coverage 0.809, cost 6.47.
\end{itemize}

The primary population consists of all 1,834 episodes.
As a robustness check, a second population consists of the 899 episodes scored by the final ranker.
Within a population, the risk, coverage and information of each policy are exact averages.
Figure~\ref{fig:range} compares fixed policies on P1834. The cheapest safe rule in the 130-rule grid has $h=0$, $\theta\simeq0.69587$, $C=0.87186$ and $R=0.23952$. At $n=367$, summing the binomial probabilities in Lemma~\ref{lem:exact} gives powers 0.09929 for this rule, 0.85083 for DET and 0.86005 for CROS-Mix. The cheapest rule is a population benchmark. The separate selection replay in Appendix~\ref{app:exp-e11} uses P899.

The cohort is derived from credentialed PhysioNet data.
All computation on clinical episode-level data ran on a secure institutional server.
Only policy-level and population-level aggregates, such as those in this appendix, were copied off the server.
No per-episode values, identifiers or texts left it.

\subsection{Procedures and Simulation Design}\label{app:exp-design}

All tests use $\alpha=0.25$, $\gamma=0.70$ and $\delta=0.05$.
\begin{itemize}
\item \emph{Oracle} bets are the Kelly bets of Appendix~\ref{app:single}, computed from the population values.
\item \emph{Mixture} integrates uniformly over bets in closed form for realized outcomes (Appendix~\ref{app:second-order}). For episode averages we approximate the integral with 200 equally weighted bets. This finite grid preserves validity. The first-order optimality proof for complete episodes uses a dense set of bets.
\item \emph{Plug-in} bets are $\lambda_i=\mathrm{clip}((\alpha-\hat R)/(\alpha(1-\alpha)),0,0.9/(1-\alpha))$ and $\mu_i=\mathrm{clip}((\hat C-\gamma)/(\gamma(1-\gamma)),0,0.9/\gamma)$, computed from the episodes before $i$ and shrunk toward the policy's selection-split values with the weight of 30 episodes.
\item The \emph{exact} test is Lemma~\ref{lem:exact}.
\item The \emph{planned looks} come at 367 and 734 episodes, each at level $\delta/2$ (Corollary~\ref{cor:looks}).
\item \emph{Boundary laws} reweight the episodes of a population exponentially, with weights proportional to $\exp(\nu(\bar W_i-\alpha\bar D_i))$ for the risk boundary and to $\exp(-\nu\bar D_i)$ for the coverage boundary. The tilt $\nu>0$ is chosen so that $R=\alpha$ or $C=\gamma$ holds exactly. Among the laws on its boundary, each minimizes $\KL(Q\,\|\,P)$, the divergence of the law $Q$ from the population $P$. The lower bounds minimize $\KL(P\,\|\,Q)$ (Theorem~\ref{thm:rand}(d)). Each tilt puts its corresponding constraint at equality and supplies a null law for that test.
\item \emph{Hoeffding--Bentkus and Hoeffding tests} use the losses $W-\alpha D+\alpha$ and $1-D$, whose means are at most $\alpha$ and $1-\gamma$ exactly when the policy is safe. For a loss with sample mean $\hat\ell$ and level $a$, the Hoeffding--Bentkus $p$-value of Learn then Test is $\min\{\exp(-n\,\kl(\min\{\hat\ell,a\}\,\|\,a)),\ e\,P(\mathrm{Bin}(n,a)\le\lceil n\hat\ell\,\rceil)\}$, and Hoeffding's $p$-value is $\exp(-2n(a-\hat\ell)_+^2)$. Each test certifies when the $p$-values of both losses are at most $\delta$.
\end{itemize}
For CROS-Mix on labels, every draw receives a fresh component.
In the timing experiments (Figure~\ref{fig:scaling} and Table~\ref{tab:key}), sequential runs draw episodes uniformly with replacement until certification, up to at least $\max\{5{,}000,\ 10L/I_{\min}\}$ draws.
Every such run certified within that limit.
Runs at boundary laws stop at 10,000 episodes.
Simulated powers use 20,000 draws per sample size, and the exact and two-look tests at boundary laws use 100,000; the exact one-look test's power at 367 and its $n_{90}$ in Tables~\ref{tab:key} and~\ref{tab:app-loss} are computed exactly, at every integer $n$.
For a deterministic policy, every test above sees the episodes only through $D$ and $W$, which are i.i.d.\ with $P(D=1)=C$ and $P(W=1)=CR$ when episodes are drawn from a population.
So the powers of the one-look tests in Table~\ref{tab:app-loss} were computed exactly from $R$ and $C$, and the sweep over $\delta$ was simulated from $R$ and $C$ alone, with 10,000 paths per policy, shared across values of $\delta$ and run to 12,000 episodes; every path certified.
These computations need only the population values of $R$ and $C$, so they ran outside the secure server.
On synthetic benchmarks at $(R,C)=(0.169,0.788)$, oracle and mixture tests reproduced mean times of 244 and 310, with boundary certification rates between 0.036 and 0.047.

\subsection{Test Regimes and Boundary Checks}\label{app:exp-results}

Table~\ref{tab:key} reports the clinical stopping times and one-look powers, and Table~\ref{tab:test-budget} gives the three budget regimes. For DET, two looks at cases 367 and 734, each at $\delta/2$, attain power 0.975 by 734 and use 455 cases on average, including unsuccessful runs. Anytime outcome betting certifies by that deadline with probability 0.874 in a separate replay. A deadline probability and a mean stopping time answer different budget questions.

On the same outcomes, the exact one-look test is substantially more powerful than generic loss-based tests (Table~\ref{tab:app-loss}). Across the 40 clinical policies, Hoeffding--Bentkus needs a median 1.43 times the exact test's $n_{90}$, with range 1.32--1.54. Its first-order ratio approaches the exponent ratio of Proposition~\ref{prop:hb} as $\delta$ decreases. For DET and SINGLE the ratios at $\delta=10^{-12}$ are 1.27 and 1.03.

\begin{table}[!htbp]
\caption{One-look tests at $\delta=0.05$, computed exactly from $R$ and $C$: the exact test of Lemma~\ref{lem:exact}, and Learn then Test with Hoeffding--Bentkus (H--B) or Hoeffding $p$-values. First order: $L$ divided by the test's rate, which is $I_{\min}$ for the exact test, $\min\{\kl((1-C)\alpha+CR\,\|\,\alpha),\ \kl(C\,\|\,\gamma)\}$ for H--B and $\min\{2C^2(\alpha-R)^2,\ 2(C-\gamma)^2\}$ for Hoeffding. $n_{90}$ is the smallest integer sample size reaching 90\% power.}
\label{tab:app-loss}

\centering\small
\begin{tabular}{@{}lrrrrrrrrr@{}}
\toprule
& \multicolumn{3}{c}{First order} & \multicolumn{3}{c}{Power at 367} & \multicolumn{3}{c}{$n_{90}$}\\
\cmidrule(lr){2-4}\cmidrule(lr){5-7}\cmidrule(l){8-10}
Policy & Exact & H--B & Hoeffding & Exact & H--B & Hoeffding & Exact & H--B & Hoeffding\\
\midrule
DET & 297 & 377 & 530 & 0.85 & 0.61 & 0.27 & 431 & 658 & 986\\
SINGLE & 347 & 347 & 430 & 0.77 & 0.54 & 0.22 & 508 & 681 & 935\\
\bottomrule
\end{tabular}
\end{table}

We tilted P1834 separately to each policy's risk and coverage boundary. With 4,000 runs of the sequential tests and 100,000 of the fixed-look tests, the largest observed certification probability was 0.046 (SE 0.003), for the complete-episode mixture at CROS-Mix's coverage boundary. The exact and two-look tests also stayed below 0.05. These simulations check the implementations alongside the uniform validity proofs.

The original 367-case calibration file is sorted by diagnosis and presentation. Its first 88 cases are appendicitis cases, and every file-order crossing occurred within 52 cases. These crossings arise under a nonexchangeable ordering. Permuting this fixed file assesses order sensitivity, while the reported i.i.d. replays draw fresh cases with replacement.

\FloatBarrier
\subsection{Development Data and the Ratio \texorpdfstring{$S/n$}{S/n}}\label{app:exp-e10}\label{app:exp-e11}

P899 consists of the 899 episodes outside ranker training, scored by the frozen ranker. The 130 candidate policies, whose thresholds were set using the original 165 development cases, remain fixed. Each selection rule chooses at most one policy using development data alone. Ties use lower estimated cost, then higher coverage, then name. No pick counts as an unsuccessful certification.

For each $n\in\{367,734,1{,}468\}$, 10,000 replays draw five nested development sets with $S/n\in\{1/4,1/2,1,2,4\}$ and an independent calibration set, all i.i.d. with replacement. Calibration uses the exact one-look test at $\delta=0.05$. The information rule chooses the cheapest policy with $\hat I_{\min}\ge\kappa L/n$ using the one-sided estimates of Section~\ref{sec:policy}, for $\kappa\in\{0.75,1,1.25,1.5,2\}$. Its conservative version evaluates information at one-sided 80\% Clopper--Pearson bounds, taking risk from above and coverage from below. The 64 margin rules choose the cheapest policy satisfying $\hat R\le\alpha-m_R$ and $\hat C\ge\gamma+m_C$, with each margin in $\{0,0.0125,0.025,0.0375,0.05,0.075,0.10,0.125\}$. All choices are frozen before calibration.

Certification rate is the average exact conditional power of the chosen policy, with Monte Carlo error over development draws. Cost is mean population cost among certified picks. The smaller of two comparable information estimates can be less variable than the single-side approximation. Table~\ref{tab:app-e11} reports the observed-to-predicted SD ratio for the three policies nearest the threshold at each $n$.

At the original $S=165$ and $n=367$, the information rule with $\kappa=1$ certifies in 0.436 of i.i.d. replays at mean cost 5.32. Margins $(0.05,0.05)$ certify in 0.437 at cost 4.43. The cheapest safe policy has exact power only 0.047. These results show the selection error caused by a noisy information estimate. Resplitting P899 without replacement gives the same comparison at $S=165$ (0.445 at cost 5.93 versus 0.455 at 4.87), while shifting fixed-policy powers by up to 11 points because a 367-case calibration set occupies 41\% of this finite cohort.

Once $S\ge n$, the median observed relative SD is 0.95--1.02 times $\sqrt{2/(SI_{\min})}$. At $S=n$, the gaps between the information rule ($\kappa=1$) and the best single margin rule within its cost cap are $+1.4$, $-1.1$ and $+6.9$ percentage points in order of increasing $n$. At $S=2n$ and $4n$, all six simultaneous intervals on P899 favor the information rule. Allowing the margin rule to randomize matters. For example, at $n=734$ and $S=1{,}468$, the estimated gain falls from 5.32 to 0.23 points, with a simultaneous interval of $[-0.42,0.88]$ for the latter (Table~\ref{tab:app-frontier}). The zero-margin rule becomes less likely to certify as development data grow because it approaches the cheapest safe policy.

Exact powers were checked against 200,000 simulated calibration sets for four $(R,C)$ pairs per $n$. The implementation also reproduced the original $S=165$ replay on the shared rules and draws. The aggregate outputs are \path{figures/E10r_*} and \path{figures/E11_*}.

\begin{table}[!t]
\caption{Policy selection on P899 with 10,000 i.i.d.\ replays per $n$ and one exact test at $n$. The first block gives the highest certification rate among all 64 margin rules and its cost. The gap for $\kappa=1$ uses the best single margin rule within the information rule's cost cap. Its paired SE holds that comparator fixed. Table~\ref{tab:app-frontier} reselects it in each resample. The remaining columns give the best information rule by rate (plain or conservative), the zero-margin rate and the median observed-to-predicted SD ratio for the three policies nearest the threshold.}
\label{tab:app-e11}

\centering\footnotesize
\setlength{\tabcolsep}{3pt}
\begin{tabular}{@{}rrr lrr rrr lrr rr@{}}
\toprule
& & & \multicolumn{3}{c}{Best margin rule} & \multicolumn{3}{c}{Information, $\kappa=1$} & \multicolumn{3}{c}{Best information rule} & Zero & SD\\
\cmidrule(lr){4-6}\cmidrule(lr){7-9}\cmidrule(lr){10-12}
$n$ & $S/n$ & $S$ & Margins & Rate & Cost & Rate & Cost & Gap (SE) & Rule & Rate & Cost & margins & ratio\\
\midrule
367 & $1/4$ & 92 & $(0.075,0.05)$ & 0.366 & 5.55 & 0.359 & 5.24 & +0.001 (0.002) & $\kappa=1$ & 0.359 & 5.24 & 0.177 & 0.83\\
 & $1/2$ & 184 & $(0.05,0.05)$ & 0.447 & 4.45 & 0.452 & 5.30 & +0.005 (0.003) & $\kappa=1$ & 0.452 & 5.30 & 0.159 & 0.89\\
 & 1 & 367 & $(0.05,0.075)$ & 0.538 & 4.58 & 0.552 & 5.25 & +0.014 (0.002) & $\kappa=1$ & 0.552 & 5.25 & 0.140 & 0.95\\
 & 2 & 734 & $(0.05,0.075)$ & 0.613 & 4.08 & 0.646 & 5.10 & +0.033 (0.002) & $\kappa=1$ & 0.646 & 5.10 & 0.117 & 0.97\\
 & 4 & 1{,}468 & $(0.075,0.05)$ & 0.658 & 8.36 & 0.708 & 4.75 & +0.055 (0.001) & cons.\ $\kappa=0.75$ & 0.720 & 5.46 & 0.101 & 0.98\\
\addlinespace
734 & $1/4$ & 184 & $(0.05,0.05)$ & 0.626 & 4.08 & 0.579 & 3.74 & $-$0.041 (0.002) & $\kappa=2$ & 0.619 & 4.87 & 0.241 & 1.15\\
 & $1/2$ & 367 & $(0.05,0.05)$ & 0.743 & 3.77 & 0.673 & 3.16 & $-$0.012 (0.003) & $\kappa=2$ & 0.749 & 4.98 & 0.209 & 1.07\\
 & 1 & 734 & $(0.05,0.05)$ & 0.832 & 3.20 & 0.748 & 2.61 & $-$0.011 (0.002) & $\kappa=2$ & 0.858 & 4.80 & 0.172 & 1.02\\
 & 2 & 1{,}468 & $(0.05,0.075)$ & 0.877 & 3.31 & 0.800 & 2.30 & +0.053 (0.001) & $\kappa=2$ & 0.926 & 4.46 & 0.146 & 1.00\\
 & 4 & 2{,}936 & $(0.075,0.05)$ & 0.919 & 8.52 & 0.827 & 2.17 & +0.056 (0.001) & $\kappa=2$ & 0.955 & 4.02 & 0.126 & 0.99\\
\addlinespace
1{,}468 & $1/4$ & 367 & $(0.05,0.0375)$ & 0.863 & 3.35 & 0.694 & 2.34 & $-$0.071 (0.002) & cons.\ $\kappa=1.25$ & 0.854 & 4.36 & 0.292 & 1.14\\
 & $1/2$ & 734 & $(0.05,0.05)$ & 0.945 & 3.10 & 0.761 & 2.02 & +0.062 (0.001) & cons.\ $\kappa=1.5$ & 0.942 & 3.51 & 0.256 & 1.07\\
 & 1 & 1{,}468 & $(0.05,0.05)$ & 0.979 & 2.71 & 0.813 & 1.92 & +0.069 (0.001) & cons.\ $\kappa=2$ & 0.981 & 3.18 & 0.219 & 1.02\\
 & 2 & 2{,}936 & $(0.05,0.05)$ & 0.990 & 2.48 & 0.846 & 1.90 & +0.074 (0.001) & cons.\ $\kappa=2$ & 0.989 & 2.51 & 0.185 & 1.01\\
 & 4 & 5{,}872 & $(0.05,0.1)$ & 0.993 & 3.61 & 0.875 & 1.91 & +0.092 (0.001) & cons.\ $\kappa=2$ & 0.989 & 2.29 & 0.144 & 1.00\\
\bottomrule
\end{tabular}
\end{table}

\FloatBarrier
\subsection{Information from Complete Episodes for Mixtures}\label{app:exp-pilot}

For all 8,385 pairs of the 130 policies and the weights $w=0.05,0.10,\dots,0.95$ on the first policy, 159,315 mixtures in all, we computed on the 1,834-episode population the rates on outcomes, $I_R$ and $I_C$, and on complete episodes, $\bar I_R$ and $\bar I_C$ with bets in $[0,1/(1-\alpha))$ and $[0,1/\gamma)$ as in Proposition~\ref{prop:pool}(b).
Every pair has a case on which both rules are wrong and one on which both defer. Hence these ranges agree with Theorem~\ref{thm:rand}, and $I^\ast_{\min}=I_{\min}$ by Proposition~\ref{prop:outcomes}(c). Knowing the possible joint outcomes alone adds no information to the outcome log. The ratio $\bar I_{\min}/I_{\min}$ still includes two contributions, from observing the selected rule's ID and from replaying the other rules (Remark~\ref{rem:decomposition}). Appendix~\ref{app:stage0} separates them for nested rules.
We also computed the coins' variance shares $s_R$ and $s_C$ and the predictions $1/(1-s)$ of Proposition~\ref{prop:share}.
The suprema were found by bisection on the derivative, vectorized over mixtures.
On synthetic data the code reproduced the example of Proposition~\ref{prop:pool}(c), and on the cohort it reproduced $I_{\min}=0.01112$ and $\bar I_{\min}=0.01162$ for CROS-Mix and $\bar I=I$ for every deterministic policy.

No mixture had $\bar I<I$ on either side, $s$ outside $[0,1]$, or a violation of the convexity of Proposition~\ref{prop:pool}(a).
On outcomes alone, 41,350 mixtures exceeded both components in minimum information. On complete episodes the count rose to 49,586, an additional 8,236 mixtures. Both counts require the gain in rate over the better component to exceed $10^{-12}$.
Table~\ref{tab:app-pilot} gives the distribution of the gain over the 155,258 mixtures that are strictly interior, with $0<R<\alpha$ and $\gamma<C<1$; four mixtures with $C=\gamma$ exactly are left out.
Taking the smaller of $I_R/(1-s_R)$ and $I_C/(1-s_C)$ predicts $\bar I_{\min}$ with a median relative error of 0.11\%, a 90th percentile of 0.52\%, a 99th percentile of 1.0\% and a maximum of 2.0\%.
Predicting with the side that binds on outcomes gives the same median but a maximum error of 16\%, because in 1,388 mixtures complete episodes change which side binds.
On each side separately the median errors are 0.13\% (risk) and 1.0\% (coverage); the larger coverage errors come from mixtures far from the coverage boundary, where that side does not bind.

\begin{table}[!htbp]
\caption{Gain from complete episodes over the 155,258 strictly interior two-policy mixtures on the 1,834-episode population (quantiles, and the percentage of mixtures with a gain of at least 1.1 and 1.3), and the median gain $\bar I_{\min}/I_{\min}$ by decile of the agreement of the two components, the fraction of episodes on which their outcomes coincide.}
\label{tab:app-pilot}

\centering\footnotesize
\setlength{\tabcolsep}{4.5pt}
\begin{tabular}{@{}lrrrrrrrrr@{}}
\toprule
Gain & 5\% & 25\% & 50\% & 75\% & 95\% & 99\% & Max & $\ge1.1$ (\%) & $\ge1.3$ (\%)\\
\midrule
$\bar I_{\min}/I_{\min}$ & 1.011 & 1.033 & 1.065 & 1.109 & 1.197 & 1.288 & 1.459 & 29.4 & 0.78\\
$\bar I_R/I_R$ & 1.010 & 1.028 & 1.055 & 1.091 & 1.156 & 1.206 & 1.317 & 20.9 & 0.01\\
$\bar I_C/I_C$ & 1.021 & 1.060 & 1.121 & 1.211 & 1.371 & 1.498 & 1.776 & 58.0 & 10.84\\
\bottomrule
\end{tabular}

\vskip 0.15in
\setlength{\tabcolsep}{3.2pt}
\begin{tabular}{@{}lrrrrrrrrrr@{}}
\toprule
Agreement & 0.68--0.79 & 0.79--0.82 & 0.82--0.84 & 0.84--0.86 & 0.86--0.88 & 0.88--0.89 & 0.89--0.91 & 0.91--0.93 & 0.93--0.95 & 0.95--1.00\\
\midrule
Median gain & 1.158 & 1.121 & 1.101 & 1.088 & 1.077 & 1.067 & 1.057 & 1.046 & 1.033 & 1.015\\
\bottomrule
\end{tabular}
\end{table}

At 20 design targets $\alpha'\in\{0.15,0.175,0.20,0.225\}$ and $\gamma'\in\{0.70,0.725,0.75,0.775,0.80\}$ we solved the linear programme of Section~\ref{sec:policy} over all 130 policies.
Fifteen targets are feasible, and the 14 optima that are interior at $(\alpha,\gamma)=(0.25,0.70)$ gain between 1.013 and 1.131 from complete episodes.
For each target we then took the pair mixture with the largest $\bar I_{\min}$ among those that meet the target at no more than 1.1 times the optimal cost.
Against the cost-optimal mixture, this choice lowers the first-order budget on outcomes by factors of 1.06 to 1.98, and complete episodes lower it by a further 1.01 to 1.10: the policy matters more than the observation model on this cohort.
Table~\ref{tab:app-pilot-seq} checks the predicted savings by simulation.

For this comparison, a candidate is dominated if another costs no more and has at least as large a rate, with one strict improvement. Among the pair mixtures and deterministic policies with $L/\bar I_{\min}\le3{,}000$ (143,194 mixtures and 102 policies on P1834; 32,867 and 29 on P40k, Appendix~\ref{app:imagenet}), 147 and 444 mixtures lie on this frontier of cost against $\bar I_{\min}$. Their median gain $\bar I_{\min}/I_{\min}$ is 1.027 on P1834 and 1.024 on P40k, against 1.064 and 1.121 over all eligible mixtures; the 90th percentiles are 1.12 and 1.07, and the largest gains 1.22 and 1.11. The script \texttt{analysis/frontier\_gain.py} computes these values from the aggregate tables and writes \texttt{analysis/frontier\_gain.csv}.

\begin{table}[!htbp]
\caption{Sequential certification of four mixtures on the 1,834-episode population, 2,000 runs each with the mixture of bets: CROS-Mix and the three certifiability-aware choices with the largest predicted saving. $L/I_{\min}$ and $L/\bar I_{\min}$ are first-order values on outcomes and on complete episodes; the last two columns give the ratio of mean certification times, complete episodes over outcomes, as predicted ($I_{\min}/\bar I_{\min}$) and as observed. These runs use new seeds, so the times for CROS-Mix differ slightly from Table~\ref{tab:key}.}
\label{tab:app-pilot-seq}

\centering\footnotesize
\setlength{\tabcolsep}{4.5pt}
\begin{tabular}{@{}lrrrrrrrrr@{}}
\toprule
Mixture & $R$ & $C$ & Cost & $L/I_{\min}$ & $L/\bar I_{\min}$ & Outcomes & Episodes & Predicted & Observed\\
\midrule
CROS-Mix & 0.180 & 0.782 & 5.80 & 269 & 258 & 413 & 383 & 0.957 & 0.929\\
P3 choice 1 & 0.175 & 0.730 & 3.02 & 1,402 & 1,295 & 2,167 & 1,961 & 0.924 & 0.905\\
P3 choice 2 & 0.217 & 0.827 & 1.73 & 1,242 & 1,227 & 1,689 & 1,661 & 0.989 & 0.984\\
P3 choice 3 & 0.174 & 0.731 & 3.08 & 1,313 & 1,196 & 2,030 & 1,819 & 0.911 & 0.896\\
\bottomrule
\end{tabular}
\end{table}

For CROS-Mix the aggregate component moments identify the weights $(29,4,57)/90$ to within $5\times10^{-15}$. We computed $I_j^{\mathrm{ID}}$ by projecting the component outcome laws onto the unsafe set with these weights fixed, allowing every joint profile. The resulting rates are conservative when additional structural restrictions are justified. Enforcing nesting of the two horizon-one components leaves these projections unchanged. Risk binds for every record in both populations. The rule ID raises the rate by 0.027\% on P1834 and 0.020\% on P899, while complete episodes raise it by 4.47\% and 4.36\% (Table~\ref{tab:tagged-clinical}). The script \path{analysis/tagged_support_checks.py} checks the null-vertex expectations of the fitted likelihood factors.

\begin{table}[!htbp]
\caption{Population information for three record formats under frozen CROS-Mix. The calculation with selected rule IDs allows all joint profiles. Rates are in nats per episode and $L/I_{\min}$ is the first-order benchmark at $\delta=0.05$ for each record format.}
\label{tab:tagged-clinical}
\centering\small
\begin{tabular}{@{}llrrrr@{}}
\toprule
Population & Record & Risk rate & Coverage rate & Minimum rate & $L/I_{\min}$\\
\midrule
P1834 & Outcome only & 0.01111841 & 0.01700030 & 0.01111841 & 269.44\\
 & Outcome + rule ID & 0.01112142 & 0.01707043 & 0.01112142 & 269.37\\
 & Complete episode & 0.01161509 & 0.01889460 & 0.01161509 & 257.92\\
\addlinespace
P899 & Outcome only & 0.01089708 & 0.01597769 & 0.01089708 & 274.91\\
 & Outcome + rule ID & 0.01089926 & 0.01604274 & 0.01089926 & 274.86\\
 & Complete episode & 0.01137195 & 0.01770882 & 0.01137195 & 263.43\\
\bottomrule
\end{tabular}
\end{table}

\FloatBarrier
\subsection{Controlled Comparison of Four Certification Procedures}\label{app:controlled-logs}

We compare three records under the same known restrictions on joint outcomes, and also test the ordinary outcome log without those restrictions. Tables~\ref{tab:controlled-safe} and~\ref{tab:controlled-one-look} report mean times and one-look powers. Appendix~\ref{app:support-sensitivity} relaxes the restrictions.

Consider a binary task. Rule A always predicts class 1. Rule B predicts class 1 only when a marker confirms class 1 and otherwise defers. The marker implies class 1 by construction. Thus the two rules have exactly three possible joint outcomes, in the order $(+,+)$, $(-,0)$, $(+,0)$, where $+$ denotes a correct prediction, $-$ an error and $0$ a deferral. Write $u=(a,b,1-a-b)$ for their probabilities. The certifier knows these three possibilities and that A and B are equally likely to be selected. The probabilities $u$ are unknown. The generic outcome test uses only the definition of risk and coverage.

The resulting coverage and risk are $C=(1+a)/2$ and $R=b/(1+a)$. We use the same targets $(\alpha,\gamma)=(0.25,0.70)$ as in the clinical replay. The primary population has $u=(0.700,0.255,0.045)$, giving $(R,C)=(0.15,0.85)$. Both constraints can fail separately within the model. At $(a,b)=(0.55,0.40)$ coverage is $0.775$ but risk exceeds $0.25$. At $(0.38,0.14)$ risk is about $0.101$ but coverage is $0.69$.

The first two tests see the same selected outcome. The generic test allows all ternary outcome laws. The structured test uses the known triangle of feasible $(C,CR)$ with vertices $(1,0)$, $(1/2,1/2)$ and $(1/2,0)$. At the primary population the nearest generic risk-null law has $(C,CR)=(0.85,0.2125)$. It lies outside the triangle because the error mass exceeds the deferred mass $0.15$. The nearest feasible risk-null law is $(0.8,0.2)$, which raises the risk-side divergence from $0.02530$ to $0.03368$ nats per episode.

The third test also sees the selected rule ID $k$. Let $m_k(u)$ be the outcome distribution of rule $k$ under $u$. Since the selection probabilities are fixed, the divergence between the laws of $(k,o)$ under $u$ and $v$ is $\tfrac12\sum_{k\in\{\mathrm{A},\mathrm{B}\}}\KL(m_k(u)\|m_k(v))$. The fourth test sees the complete joint outcome and uses $\KL(u\|v)$. For each side, minimize the corresponding divergence over the closure of its unsafe laws. On the primary population, the risk-side divergences for the four tests in order are $0.02530$, $0.03368$, $0.03403$ and $0.04192$. The coverage-side values are $0.06106$, $0.06106$, $0.09189$ and $0.18379$, so risk determines all four joint rates. Recording the rule ID adds little risk information in this example. A complete record also reveals how the unselected rule would have acted on the same case.

All four procedures use the same fitting and stopping rule. Before observing case $n+1$, at $n=0,5,10,20,40,\ldots$, we add a half count to each observable category and normalize the counts to obtain $h$. We fit a predictive law $p$ by minimizing $\KL(h\|p)$ over the feasible observable laws of that procedure. For each side $j$ whose fitted margin is positive, we minimize $\KL(p\|q)$ over its closed null polygon $\mathcal Q_j$. Denote the minimizer by $q_j$ and set $r(o)=p(o)/q_j(o)$. We multiply that side's wealth on outcome $o$ by
\[
  f_j(o)=\frac{r(o)}{\max\{1,\max_{v\in\operatorname{vert}(\mathcal Q_j)} \sum_{o'}v(o')r(o')\}}.
\]
The denominator guards against numerical projection error. In floating-point arithmetic we further divide each nonconstant factor by $1+8\epsilon_{\rm mach}$ and keep the factor at one whenever the fitted margin is at most $10^{-12}$. The factor is held fixed until the next update, and wealth is checked after every case. Its expectation under any law in the side's null is at most one because the expectation is linear in that law. Each side starts at wealth one. We certify once both sides have each reached $1/\delta=20$, possibly at different times. This gives the same anytime error guarantee in every comparison. Only past records in the specified format enter each fit.

In each repetition we draw i.i.d.\ joint outcomes and choose a rule uniformly and independently on each case. All four procedures are evaluated on the corresponding records of this one sequence. Repetitions are independent. For a second safe population we set $u=(0.53,0.10,0.37)$, so $(R,C)=(0.0654,0.765)$ and coverage binds for all four procedures. In this setting both outcome-only tests have the same information rate, $0.01054$. With the selected rule ID the rate rises to $0.01719$, and with a complete record it doubles to $0.03438$. Rule A always diagnoses, so only B's decision informs this coverage comparison. A complete record reveals that decision on every case. With the selected rule ID and outcome, B's decision is observed on the cases assigned to B.

We ran 20,000 paired repetitions per population with a horizon of 3,000 and recorded whether the joint certificate had been issued by cases 150 and 250. All four procedures certified in every repetition on both safe populations before the horizon. Table~\ref{tab:controlled-safe} therefore reports means and quantiles over all repetitions. Monte Carlo standard errors for differences use the within-repetition differences. On the risk-limited population, structure alone saved a mean 40.0 cases (paired SE 0.61). At 150 cases, the structured test alone had certified in 3,205 repetitions and the generic test alone in 456, so using the three possible joint outcomes raised the certification rate by 13.7 percentage points (paired 95\% Monte Carlo interval 13.2--14.3). On the coverage-limited population their certification rates differed by just $0.53$ percentage points (paired SE $0.079$), while recording the selected rule ID added $14.60$ points (SE $0.31$). These finite-budget differences depend on how quickly the tests learn their bets and cross both thresholds, as well as on their limiting information rates.

\begin{table}[!htbp]
\caption{Paired results on the two safe populations. The first-order benchmark $L/I$ uses the smaller of the two population divergences. $P_{150}$ and $P_{250}$ are joint certification probabilities in percent. The last two columns give unconditional stopping-time quantiles in episodes. Parentheses give the Monte Carlo SE of the mean.}
\label{tab:controlled-safe}
\centering\small
\begin{tabular}{@{}llrrrrrr@{}}
\toprule
Limiting side & Record and test & $L/I$ & $P_{150}$ & $P_{250}$ & Mean $N$ (SE) & Median & 90th percentile\\
\midrule
Risk & Outcome, generic & 118.4 & 45.81 & 75.59 & 190.3 (0.88) & 162 & 356\\
 & Outcome, structured & 89.0 & 59.56 & 85.20 & 150.3 (0.74) & 126 & 289\\
 & Outcome + rule ID & 88.0 & 63.62 & 86.66 & 140.5 (0.73) & 114 & 278\\
 & Complete episode & 71.5 & 74.25 & 93.61 & 110.6 (0.58) & 91 & 219\\
\addlinespace
Coverage & Outcome, generic & 284.2 & 19.63 & 33.40 & 468.4 (2.59) & 383 & 966\\
 & Outcome, structured & 284.2 & 20.16 & 34.29 & 456.5 (2.52) & 373 & 939\\
 & Outcome + rule ID & 174.3 & 34.75 & 55.34 & 272.9 (1.50) & 221 & 564\\
 & Complete episode & 87.1 & 64.06 & 87.28 & 136.5 (0.72) & 112 & 275\\
\bottomrule
\end{tabular}
\end{table}

Table~\ref{tab:controlled-null} holds evaluation fixed and changes only the profile probabilities. At a boundary the affected constraint holds with equality. Each strictly unsafe law violates one constraint while satisfying the other. The highest observed probability of issuing a certificate by 3,000 cases was $3.07\%$ across the two boundaries and $1.50\%$ across the two strict violations. The finite-horizon simulations complement the anytime guarantee from the null-vertex bound above.

\begin{table}[!htbp]
\caption{Probability (\%) of issuing a joint certificate by 3,000 cases, with 20,000 repetitions per population. In each row $(a,b)$ gives the probabilities of $(+,+)$ and $(-,0)$. Binomial Monte Carlo standard errors are at most $0.13$ percentage points.}
\label{tab:controlled-null}
\centering\small
\begin{tabular}{@{}lrrrrrr@{}}
\toprule
Population $(a,b)$ & $R$ & $C$ & Generic & Structured & With rule ID & Complete\\
\midrule
Risk boundary $(0.56,0.39)$ & .2500 & .780 & 2.885 & 2.525 & 2.475 & 3.070\\
Risk violation $(0.55,0.40)$ & .2581 & .775 & 1.490 & 1.440 & 1.415 & 1.500\\
Coverage boundary $(0.40,0.14)$ & .1000 & .700 & 2.845 & 2.840 & 2.755 & 2.555\\
Coverage violation $(0.38,0.14)$ & .1014 & .690 & 1.480 & 1.435 & 1.140 & 0.575\\
\bottomrule
\end{tabular}
\end{table}

The four records also support one-look tests at a fixed budget $n$, each certifying when both sides reject at level $\delta=0.05$. With outcomes only we use the exact test of Lemma~\ref{lem:exact}. The other three tests reject on the risk side when a score sum reaches a threshold $k$. With structured outcomes and with the rule ID the sum is $N_+-3N_-$, four times the sum of $\alpha D-W$, where $N_+$ and $N_-$ count correct and wrong diagnoses. With complete episodes it is $2N_{++}-3N_{-0}+N_{+0}$, where the counts are of the three joint outcomes; each case contributes eight times the policy's expected score $\tfrac12\sum_{k}(\alpha D_k-W_k)$ over the two rules. Coverage is at least $\gamma$ exactly when B diagnoses with probability at least $2\gamma-1=0.4$. The structured outcome test checks coverage as Lemma~\ref{lem:exact} does. The rule-ID test uses a binomial test of B's diagnoses among the cases assigned to B, given their number, and the complete-episode test a binomial test of the number of cases on which B diagnoses, here $N_{++}$.

Each $k$ is the smallest integer whose rejection probability is at most $\delta$ under every risk-null law on these three joint outcomes. Moving mass from $(-,0)$ to $(+,+)$ raises every case's score stochastically, so the largest rejection probability is attained where $R=\alpha$, on the segment $q(t)=(t,(1+t)/4,(3-5t)/4)$ with $0\le t\le 0.6$. There the rejection probability is a polynomial $g(t)$. If the law that the statistic depends on moves with derivative $v$ along the segment, then $|g''|\le n(n-1)\|v\|_1^2/2$, so the maximum over a grid of step $h$ plus $n(n-1)\|v\|_1^2h^2/16$ bounds the maximum over the segment. With that term at most $10^{-4}$, the resulting bounds on the size are at most 0.0453 at $n=150$ and 0.0468 at $n=250$, and every $k-1$ exceeds $\delta$ at some grid law. The coverage tests are exact. For example, at $n=150$ the complete-episode risk statistic is $150+N_{++}-4N_{-0}$. At threshold 51 a grid of step $10^{-4}$ on the boundary gives a maximum rejection probability of 0.04435 or less, and the interpolation error is below 0.00009. Threshold 50 gives 0.05554 at $t=0.6$. For coverage, 71 is the first count whose upper tail under $\mathrm{Bin}(150,0.4)$ is at most 0.05.

For each record and side we also computed the power of the randomized most powerful level-$\delta$ test of the reverse-KL projection $Q^*$ of the record's law onto that side's null against the true law. Every valid test of that side has at most this power, so the smaller of the two sides bounds the joint certificate. At $n=150$, complete episodes certify in 97.2\% of samples on the risk-limited population and in 92.9\% on the coverage-limited one, against 85.7\% and 52.6\% for the exact outcome test (Table~\ref{tab:controlled-one-look}). Each of these two tests is within 2.7 points of its bound, while the structured score sum falls 6.4 points short of its bound on the risk-limited population. Without the anytime guarantee, every record certifies far more often by the same budget than its sequential counterpart in Table~\ref{tab:controlled-safe}.

\begin{table}[!htbp]
\caption{One-look certification probability (\%) on the two safe populations, computed exactly. ``Bound'' is the Neyman--Pearson bound on the joint certificate, the smaller of the two sides' bounds. The rule-ID test uses the structured score sum for risk, so it differs from the structured test only on coverage.}
\label{tab:controlled-one-look}
\centering\small
\begin{tabular}{@{}llrrrr@{}}
\toprule
 & & \multicolumn{2}{c}{$n=150$} & \multicolumn{2}{c@{}}{$n=250$}\\
\cmidrule(lr){3-4}\cmidrule(l){5-6}
Limiting side & Record and test & One look & Bound & One look & Bound\\
\midrule
Risk & Outcome, exact test & 85.7 & 88.3 & 97.5 & 98.0\\
 & Outcome, structured score sum & 88.1 & 94.5 & 98.0 & 99.5\\
 & Outcome + rule ID & 88.3 & 94.6 & 98.0 & 99.5\\
 & Complete episode & 97.2 & 97.6 & 99.9 & 99.9\\
\addlinespace
Coverage & Outcome, exact test & 52.6 & 55.3 & 71.5 & 74.7\\
 & Outcome, structured score sum & 52.6 & 55.3 & 71.5 & 74.7\\
 & Outcome + rule ID & 69.7 & 73.3 & 88.4 & 90.0\\
 & Complete episode & 92.9 & 94.0 & 99.2 & 99.4\\
\bottomrule
\end{tabular}
\end{table}

Allowing both rules to err together weakens the risk test and leaves the coverage test unchanged. If the model also allows both rules to err (Appendix~\ref{app:support-sensitivity}), the structured outcome test must hold at every outcome law with deferral probability at most $1/2$. Its threshold then equals that of the score sum calibrated over all outcome laws, and at $n=150$ it certifies in 84.3\% of samples on the risk-limited population, below the exact test. The enlarged null also contains the law with mass 0.75 on $(+,+)$ and 0.25 on $(-,-)$, and every threshold on the complete-episode score sum that is valid there certifies in at most 89.5\% of samples. The complete-episode risk rate stays 0.04192, because the projection onto the enlarged null is the original one and puts no mass on $(-,-)$, and the bound in Table~\ref{tab:controlled-one-look} still applies, since it is computed against that projection. The loss therefore comes from calibrating the score sum against laws with mass on $(-,-)$; we have not constructed a one-look statistic that recovers it with a bounded size. The coverage tests are unchanged, since they count the cases on which B diagnoses.

\noindent The script \texttt{analysis/controlled\_logs.py} reproduces the population divergences, stopping summaries and paired contrasts using NumPy. Its default configuration uses seed 75216 and a separate random stream for each population. The script \texttt{analysis/controlled\_one\_look.py} computes the one-look tests, their size bounds and the Neyman--Pearson bounds exactly with NumPy and SciPy, and writes \texttt{analysis/controlled\_one\_look.csv}. All inputs to this experiment are synthetic.

\FloatBarrier
\subsection{Sensitivity to Joint-Profile Assumptions}\label{app:support-sensitivity}

Keep the primary controlled population fixed at $(C_0,R_0)=(0.85,0.15)$. Enlarge the certifier's profile family to allow a total mass of at most $\varepsilon$ outside $\{(+,+),(-,0),(+,0)\}$. If only the marker can make an error, $(-,-)$ is the only new profile. The same rates below hold if the extra mass can have any joint profile.

Write $q_{-}$ and $q_0$ for the probabilities of a wrong diagnosis and a deferral in the outcome-only law. The difference $q_{-}-q_0$ is nonpositive on each original profile and is at most one on every profile. Hence the enlarged family satisfies $q_{-}-q_0\le\varepsilon$, and $(-,-)$ alone can attain the upper bound. On the risk boundary, $q_{-}=\alpha C$ and $q_0=1-C$, so $C\le (1+\varepsilon)/(1+\alpha)$. For $c\in[0.8,0.85]$ satisfying this bound, the risk-boundary law with $C=c$ is attainable with masses $2(1-c)$ on $(-,0)$, $(1+\alpha)c-1$ on $(-,-)$ and the remainder on $(+,+)$.

The risk-side projection lies on the boundary by convexity, since the true law lies on the safe side. There the divergence is $C_0\kl(R_0\|\alpha)+\kl(C_0\|C)$, which is minimized at the attainable coverage $C^*=\min\{C_0,(1+\varepsilon)/(1+\alpha)\}$. The resulting rate is
\begin{equation*}
I_R^{(\varepsilon)}=C_0\kl(R_0\|\alpha)
  +\kl\!\left(C_0\,\middle\|\,\min\{C_0,0.8(1+\varepsilon)\}\right).
\end{equation*}
The generic coverage projection $(C,R)=(0.70,0.15)$ already lies in the original profile triangle, so the coverage rate remains $0.06106$ and risk continues to bind. Table~\ref{tab:support-sensitivity} shows how the structural gain vanishes at $\varepsilon=0.0625$, where the enlarged family first contains the generic risk projection.

\begin{table}[!htbp]
\caption{Sensitivity to the maximum mass on extra joint profiles in the controlled risk-limited population. Rate gain is relative to the generic outcome-only rate $0.02530$.}
\label{tab:support-sensitivity}
\centering\small
\begin{tabular}{@{}rrrr@{}}
\toprule
Extra profile mass bound & Minimum rate & Rate gain & $L/I_{\min}$\\
\midrule
$0\%$ & 0.03368 & 33.12\% & 88.95\\
$1\%$ & 0.03134 & 23.89\% & 95.58\\
$2\%$ & 0.02935 & 16.02\% & 102.06\\
$4\%$ & 0.02649 & 4.72\% & 113.07\\
$6.25\%$ & 0.02530 & 0.00\% & 118.41\\
\bottomrule
\end{tabular}
\end{table}

The bound $\varepsilon$ is part of the certifier's model and needs justification before calibration. The script \path{analysis/tagged_support_checks.py} verifies the formula by optimizing over the clipped outcome polygon and writes \path{analysis/structured_support_sensitivity.csv}.

\FloatBarrier
\subsection{Recording Costs for Nested Threshold Pairs}\label{app:stage0}

The ten stage-zero rules threshold one score and use the same proposed diagnosis. For thresholds $i<j$, whenever $i$ diagnoses, $j$ makes the same diagnosis. Write $d,c,e$ for defer, correct and erroneous, $C_k$ for coverage and $E_k=C_kR_k$. The joint law in the order $(d,d),(d,c),(d,e),(c,c),(e,e)$ is
\[
1-C_j,\quad (C_j-E_j)-(C_i-E_i),\quad E_j-E_i,\quad C_i-E_i,\quad E_i.
\]
The marginal count tables therefore determine the joint record. All five cells are positive in each pair on P1834 and P899. For interior mixtures with positive weights, both record upgrades strictly improve the side rates. The conditions in Proposition~\ref{prop:tagged} reduce to distinct component risks on the risk side and distinct coverages on the coverage side. The selected rule and its deferred outcome leave the other rule's outcome unresolved.

For record $f$, let $J_f$ be its minimum side rate and $c_f$ its cost per case. The first-order expected recording cost is $c_fL/J_f$, giving a break-even premium $J_b/J_a-1$ for upgrading $a$ to $b$. We compare illustrative relative prices 1, 1.01 and 1.0605 for outcomes (O), outcomes with rule ID (ID), and full records (F). These prices exclude clinical test costs and the common development sample. Among the 39 interior equal-weight pairs, the median premiums are 0.38\% and 0.31\% for ID over O, and 7.84\% and 6.59\% for F over ID, on P1834 and P899 respectively.

For every pair, 64 independent development samples of 1,024 full profiles fit the record-specific bets, with half-count smoothing. Each factor is scaled so its maximum expectation over the null vertices is at most one. Bets are frozen before calibration. Each development sample supplies 64 independent shared calibration paths, giving 4,096 repetitions per pair. Uncertified runs remain in the estimates. At a common recording budget of 734, O, ID and F observe 734, 726 and 692 cases. Monte Carlo errors use the 64 development samples as independent clusters.

Where the population rates select F, it raises budget-734 certification over O by 0.87 and 1.10 percentage points on P1834 and P899 (paired SE 0.08 each). Where they select O, F lowers it by 0.79 and 0.69 points (SE 0.09 each). On P1834, the pair $(0.4431,0.7181)$ improves from 30.7\% to 34.0\%, while the nearby pair $(0.5455,0.5541)$ falls from 75.1\% to 72.4\%. Extra information pays only if it offsets the assumed recording premium at the available budget.

Four further pairs per population select ID at weight 0.95 on the lower threshold. ID saves 6.97 and 7.31 cases in restricted mean time relative to O, but its equal-cost power differences are $-0.10$ and $+0.06$ points (SE 0.11 each). The first-order preference is too small to give a resolved power advantage here. Among noninterior pairs, the largest observed certification probability by 2,400 cases is 0.29\%. The scripts \path{analysis/stage0_design.py} and \path{analysis/stage0_replay.py} reproduce these comparisons from aggregate counts.

\FloatBarrier
\subsection{A Public Replication on ImageNet}\label{app:imagenet}

The sizes of Section~\ref{sec:experiments} carry over to a public stopping problem. Mean certification time again follows $L/I_{\min}$, Hoeffding--Bentkus again costs about 1.45 times the exact test, and complete episodes gain twice as much as on the clinical cohort. Table~\ref{tab:imagenet-compare} sets the two populations side by side. Appendix~\ref{app:imagenet-policy} repeats policy selection on P40k, and Appendix~\ref{app:fixed-budget} compares the records at a fixed budget on both populations.

The cases are the 50,000 ILSVRC2012 validation images \citep{russakovsky2015imagenet}, used under the ImageNet terms of access. Three pretrained classifiers from TorchVision \citep{torchvision2016} form the stages, in increasing cost: MobileNetV3-Small \citep{howard2019mobilenetv3}, ResNet-50 \citep{he2016resnet} with TorchVision's second set of weights, and ConvNeXt-Base \citep{liu2022convnext}. Each preprocesses an image with its own published transform. Their costs are 0.057, 4.089 and 15.355 GFLOPs per image. Their top-1 accuracies on all 50,000 images are 67.668\%, 80.854\% and 84.062\%, within 0.004 percentage points of the published values, checking preprocessing and label order.

A fixed random permutation splits the images into 10,000 development images and a population P40k of 40,000. On the development images, an isotonic regression of each stage's error on its largest softmax probability gives a score, the estimated probability that the stage's prediction is wrong. The development images serve only for these fits and for the priors of plug-in bets. Policy $(h,\theta)$, with $h\in\{1,2,3\}$ and $\theta\in\{0.01,0.02,\dots,0.50\}$, answers at the first stage $t\le h$ whose score is at most $\theta$, and otherwise defers after stage $h$. Removing policies with identical outcomes on P40k leaves 124 of the 150. A complete episode runs all three models on an image, so on a calibration set it costs only computation.

Before any certification result, we fixed $\alpha=0.10$, $\gamma=0.70$ and $\delta=0.05$, and required at least 15 interior policies with $L/I_{\min}\le3{,}000$. At $\alpha=0.10$ only 6 qualified. A rule then fixed, also before any certification result, kept $\gamma$ at its clinical value and took the smallest $\alpha$ in $\{0.05,0.10,0.15\}$ that qualified. That is $\alpha=0.15$. The choice used only policy counts and first-order times. At $\alpha=0.15$, 41 policies are interior, 23 with $h=3$ and 18 with $h=2$, and 29 of them have $L/I_{\min}\le3{,}000$, from 201 to 1,962.

All tests, run counts and checks are those of the clinical experiments at $\alpha=0.15$, with images drawn i.i.d.\ with replacement from P40k. Before use, the code reproduced the clinical one-look tests, $\delta$ sweep and rule-ID rates to within $10^{-12}$ relative. The key policies IMG-A $=(3,0.18)$ and IMG-B $=(3,0.19)$ are the interior policies whose $L/I_{\min}$ is closest to that of DET and of SINGLE.

\begin{table}[!htbp]
\caption{P1834 against P40k. Times are at $\delta=0.05$ unless stated. Gains are over all interior pair mixtures. P1834 values are those of Section~\ref{sec:experiments} and Appendix~\ref{app:exp-pilot}.}
\label{tab:imagenet-compare}
\centering\small
\begin{tabular}{@{}lll@{}}
\toprule
Quantity & P1834 & P40k\\
\midrule
Policies in the time scatter & 40 & 29\\
Log--log slope of mean time on $L/I_{\min}$, mixture / plug-in bets & 1.01 / 0.98 & 0.98 / 0.97\\
Mixture of bets, mean time over $L/I_{\min}$ & 1.25--1.73 & 1.11--1.69\\
\quad at $\delta=10^{-6}$, key policies & 1.13 (DET) & 1.10, 1.11\\
Hoeffding--Bentkus over exact test, $n_{90}$, median (range) & 1.43 (1.32--1.54) & 1.46 (1.32--1.56)\\
\quad at $\delta=10^{-6}$, key policies & 1.29 (DET), 1.07 (SINGLE) & 1.29, 1.26\\
Certification rate on boundary laws & 2.9--4.6\% & 3.9--5.0\%\\
Interior pair mixtures & 155,258 & 49,555\\
Complete-episode gain $\bar I_{\min}/I_{\min}-1$, median / 95th percentile & 6.5\% / 19.7\% & 13.0\% / 45.6\%\\
\quad share of mixtures gaining at least 10\% & 29.4\% & 60.1\%\\
Relative error of the $1/(1-s)$ prediction, median / 99th percentile & 0.11\% / 1.0\% & 0.18\% / 3.2\%\\
Rule-ID gain $I^{\mathrm{ID}}_{\min}/I_{\min}-1$, median & 0.38\% (39 stage-zero pairs) & 0.39\%\\
Pairs with a both-wrong and a both-defer profile & all & all\\
\bottomrule
\end{tabular}
\end{table}

Table~\ref{tab:imagenet-key} gives the key policies. On both, risk binds. The Hoeffding--Bentkus sample-size ratio falls with $\delta$ towards the exponent ratio $I_R/\kl(\bar\ell\|\alpha)$ of Proposition~\ref{main:hb}: at $\delta=10^{-12}$ it is 1.27 and 1.23, against limits of 1.28 and 1.23. Hoeffding's $p$-values need a median of 2.93 times as many cases as the exact test. On exponentially tilted boundary laws for IMG-A, IMG-B and their equal-weight mixture, the eight simulated certification rates range from 3.9\% to 5.0\%, each below $\delta$ plus three standard errors.

\begin{table}[!htbp]
\caption{Key policies on P40k. Sequential times are means over 2,000 runs (SE at most 7.1). The one-look columns give exact power at $n=367$ and the smallest $n$ reaching 90\% power.}
\label{tab:imagenet-key}
\centering\small
\begin{tabular}{@{}lrrrrrrrr@{}}
\toprule
& & & \multicolumn{3}{c}{Sequential tests} & \multicolumn{3}{c}{One-look tests}\\
\cmidrule(lr){4-6}\cmidrule(l){7-9}
Policy & $(R,C)$ & $L/I_{\min}$ & Oracle & Mixture & Plug-in & Exact at 367 & Exact $n_{90}$ & H--B $n_{90}$\\
\midrule
IMG-A & (0.095, 0.804) & 283 & 290 & 349 & 345 & 0.87 & 404 & 625\\
IMG-B & (0.101, 0.831) & 348 & 342 & 420 & 418 & 0.80 & 498 & 743\\
\bottomrule
\end{tabular}
\end{table}

Over the 49,555 interior pair mixtures, the median gain from complete episodes is 13.0\% and the maximum is 259\%. Restricted to the 36,285 mixtures with $L/\bar I_{\min}\le5{,}000$, the median is 12.5\% and the maximum 172\%. Proposition~\ref{main:share} predicts the gain with median relative error 0.18\% and 99th percentile 3.2\% (Figure~\ref{fig:levers}). Each of the 26 mixtures with a predicted ratio $\bar I_{\min}/I_{\min}$ above 3 mixes a component that answers on 13--39\% of the images with one that answers on 90--96\%, close to the coin example of Appendix~\ref{app:randomized}. The rule ID raises the rate by a median of 0.39\% and recovers a median of 3.4\% of the complete-episode gain. The ID at least doubles the outcome-only rate in 20 mixtures, each with a component that answers on at most 22\% of the images. Every pair has a both-wrong and a both-defer profile on P40k, so knowing the profile set adds nothing (Proposition~\ref{prop:outcomes}(c)).

Table~\ref{tab:imagenet-seq} replays three mixtures sequentially. The ratio of mean times on complete episodes and on outcomes tracks the first-order ratio $I_{\min}/\bar I_{\min}$ to within 3\%.

\begin{table}[!htbp]
\caption{Sequential certification of three mixtures on P40k, chosen among interior mixtures with $L/\bar I_{\min}\le3{,}000$: the mixture of bets on outcomes against the grid mixture on complete episodes, 2,000 runs each. Mean times, with standard errors in parentheses; Ratio divides the second by the first. Components are $(h,\theta)$ with weights.}
\label{tab:imagenet-seq}
\centering\small
\setlength{\tabcolsep}{5pt}
\renewcommand{\arraystretch}{1.15}
\begin{tabularx}{\linewidth}{@{}>{\raggedright\arraybackslash}Xrrrrrr@{}}
\toprule
Mixture & $L/I_{\min}$ & $L/\bar I_{\min}$ & Outcomes & Complete episodes & Ratio & $I_{\min}/\bar I_{\min}$\\
\midrule
$0.2\,(1,0.01)+0.8\,(3,0.30)$\newline largest predicted gain & 5,215 & 1,922 & 9,747 (145) & 3,535 (45) & 0.363 & 0.369\\
$0.7\,(2,0.35)+0.3\,(3,0.18)$\newline median predicted gain & 2,226 & 1,978 & 3,234 (56) & 2,792 (50) & 0.863 & 0.889\\
$0.5\,$IMG-A$\,+\,0.5\,$IMG-B & 313 & 308 & 386 (6) & 376 (6) & 0.974 & 0.981\\
\bottomrule
\end{tabularx}
\end{table}

The aggregate tables are the files \texttt{figures/E12\_*}. Per-image predictions and scores were kept on the computing server and are not needed to reproduce any table or figure.

\FloatBarrier
\subsection{Policy Selection on ImageNet and Paired Comparisons on Both Populations}\label{app:imagenet-policy}

We repeated the selection replay of Appendix~\ref{app:exp-e11} on P40k, with the family and levels of Appendix~\ref{app:imagenet}. A policy's cost is the GFLOPs of the stages it runs plus 100 when it defers. It was fixed before any result of Appendix~\ref{app:imagenet}, and only the selection rules depend on it.

Each calibration size $n\in\{367,734,1{,}468\}$ has 10,000 replays, each with five nested development sets of sizes $S=n/4$ to $4n$ and one calibration set, drawn i.i.d.\ with replacement from P40k. The rules, margins and metrics are those of Appendix~\ref{app:exp-e11}. On the draws of that replay, the same code reproduced every row of Table~\ref{tab:app-e11} exactly. Rebuilt from cached predictions, the 124 policies matched those of Appendix~\ref{app:imagenet} to within $10^{-13}$. Exact powers matched 200,000 simulated calibration sets for four $(R,C)$ pairs at each $n$ (exact binomial $p\ge0.067$). Against the exact distribution of certified counts, the smallest $p$-value was 0.0017 over the 2,160 pairs of a rule and a cell, and 0.0015 over the 372 pairs of a policy and an $n$.

The cheapest safe policy is $(3,0.32)$, at cost 13.38. It is not at the boundary: its risk is 0.144 against $\alpha=0.15$, so $L/I_{\min}=25{,}315$, and its exact power at $n=367$ is only 0.076. The cheapest policies that clear the information threshold in population values are $(3,0.19)$, $(3,0.24)$ and $(3,0.29)$ for the three values of $n$, at costs 23.46, 19.62 and 17.07 and with exact powers 0.799, 0.787 and 0.786.

Table~\ref{tab:app-e13} has the layout of Table~\ref{tab:app-e11}. At $S/n=2$ and 4, the information rule at $\kappa=1$ is certified more often than the best single margin rule of no higher mean cost by 11.1 to 33.6 points. At $S=n$ the gaps are 4.4, 16.3 and 29.1 points, and at $S\le n/2$ they range from $-2.5$ to $+8.8$. The error formula holds as on P899: once $S\ge n$, the median relative SD of $\hat I_{\min}$ near the information threshold is 0.97 to 1.02 times $\sqrt{2/(SI_{\min})}$.

A single margin rule can miss the cost cap by a small amount. We therefore also let an oracle draw one margin rule before each replay. Let $p_i$ be rule $i$'s mean exact conditional power, $c_i$ its mean cost among certified picks and $c_0$ the information rule's corresponding cost. For draw probabilities $w_i$, the mean certified cost is $\sum_i w_i p_i c_i/\sum_i w_i p_i$. We estimate the best attainable rate under this cap by solving
\[
 \max_{w_i\ge0}\ \sum_i w_i p_i
 \qquad\text{subject to}\qquad
 \sum_i w_i=1,\qquad \sum_i w_i p_i(c_i-c_0)\le0.
\]
An optimum uses at most two rules since an extreme point has at most two positive weights. We check all feasible single rules and all pairs straddling $c_0$. Both comparisons use the rules with observed certified costs (64 on P899 and 46--64 on P40k). The oracle optimizes its weights separately for each population and $(n,S)$ using aggregate replay results. On P40k at $n=367$ and $S=734$, drawing margins $(0.0375,0.05)$ with probability 0.261916 and $(0.05,0.0375)$ otherwise yields 70.73\% at cost 24.80, compared with 70.71\% for selection by information. The gap of $-0.02$ percentage points has a simultaneous 95\% interval of $[-0.46,0.42]$ (Table~\ref{tab:app-frontier}).

The information rule adapts to $n$ with $\kappa$ fixed. With $S=2n$, as $n$ grows from 367 to 1,468, its mean certified cost falls from 24.8 to 18.1 on P40k and from 5.1 to 1.9 on P899, at rates of 0.65 to 0.85. A fixed margin rule keeps roughly its cost and turns the extra cases into rate: on P40k, $(0.05,0.05)$ costs 25.2 to 25.4 at every $n$, with rates from 0.74 to 1.00. Among the best single rules within the cost cap, the risk margin shrinks from 0.0375 to 0.0125 on P40k and from 0.05 to 0.025 on P899, roughly as the margins of Corollary~\ref{cor:design}(b), which shrink like $1/\sqrt n$.

CROS's SINGLE rule and its fixed order, which tests 12 policies ordered on the development set and keeps the cheapest certified one, are certified in 0.70 to 1.00 of replays on both populations. On P899 they cost 11.2 to 15.0 and 7.5 to 10.3, well above the information rule. On P40k SINGLE costs 27.0 to 29.4 and the fixed order 22.2 to 24.1. Because it uses the calibration set to choose, the fixed order is then both cheaper and certified more often than the information rule at $n=367$: 0.90 at cost 23.9, against 0.71 at 24.8, when $S=2n$. At $n=1{,}468$ it costs 22.2, against the information rule's 18.1.

\begin{table}[!htbp]
\caption{Policy selection on P40k, with the layout of Table~\ref{tab:app-e11}. Each $n$ uses 10,000 i.i.d.\ replays and one exact test at $n$. Costs are in GFLOPs plus 100 per deferral. The paired SE treats the selected margin rule as fixed. Table~\ref{tab:app-frontier} accounts for reselection.}
\label{tab:app-e13}

\centering\footnotesize
\setlength{\tabcolsep}{3pt}
\begin{tabular}{@{}rrr lrr rrr lrr rr@{}}
\toprule
& & & \multicolumn{3}{c}{Best margin rule} & \multicolumn{3}{c}{Information, $\kappa=1$} & \multicolumn{3}{c}{Best information rule} & Zero & SD\\
\cmidrule(lr){4-6}\cmidrule(lr){7-9}\cmidrule(lr){10-12}
$n$ & $S/n$ & $S$ & Margins & Rate & Cost & Rate & Cost & Gap (SE) & Rule & Rate & Cost & margins & ratio\\
\midrule
367 & $1/4$ & 92 & $(0.05,0)$ & 0.401 & 25.19 & 0.338 & 24.24 & $-$0.025 (0.003) & $\kappa=1$ & 0.338 & 24.24 & 0.167 & 1.00\\
 & $1/2$ & 184 & $(0.05,0)$ & 0.527 & 25.35 & 0.453 & 24.29 & $-$0.011 (0.004) & $\kappa=1$ & 0.453 & 24.29 & 0.144 & 1.01\\
 & 1 & 367 & $(0.05,0.0125)$ & 0.651 & 25.46 & 0.590 & 24.62 & +0.044 (0.003) & $\kappa=1$ & 0.590 & 24.62 & 0.115 & 1.00\\
 & 2 & 734 & $(0.05,0.0375)$ & 0.747 & 25.44 & 0.707 & 24.80 & +0.111 (0.002) & $\kappa=1$ & 0.707 & 24.80 & 0.094 & 0.98\\
 & 4 & 1{,}468 & $(0.05,0.05)$ & 0.807 & 25.40 & 0.778 & 24.74 & +0.151 (0.001) & cons.\ $\kappa=0.75$ & 0.794 & 25.32 & 0.080 & 0.97\\
\addlinespace
734 & $1/4$ & 184 & $(0.05,0)$ & 0.692 & 25.12 & 0.562 & 22.71 & +0.019 (0.003) & $\kappa=1.5$ & 0.595 & 23.46 & 0.210 & 1.13\\
 & $1/2$ & 367 & $(0.05,0)$ & 0.825 & 25.25 & 0.675 & 22.11 & +0.088 (0.004) & $\kappa=2$ & 0.742 & 24.24 & 0.177 & 1.05\\
 & 1 & 734 & $(0.05,0.0125)$ & 0.912 & 25.27 & 0.745 & 21.43 & +0.163 (0.001) & $\kappa=2$ & 0.867 & 24.41 & 0.144 & 1.01\\
 & 2 & 1{,}468 & $(0.05,0.0375)$ & 0.958 & 25.26 & 0.788 & 20.91 & +0.183 (0.001) & cons.\ $\kappa=1.5$ & 0.942 & 25.12 & 0.116 & 0.98\\
 & 4 & 2{,}936 & $(0.05,0.05)$ & 0.977 & 25.26 & 0.816 & 20.71 & +0.202 (0.001) & cons.\ $\kappa=2$ & 0.971 & 26.42 & 0.101 & 0.98\\
\addlinespace
1{,}468 & $1/4$ & 367 & $(0.05,0)$ & 0.907 & 24.97 & 0.658 & 20.06 & +0.001 (0.002) & cons.\ $\kappa=1$ & 0.831 & 22.93 & 0.246 & 1.14\\
 & $1/2$ & 734 & $(0.05,0.0125)$ & 0.974 & 25.11 & 0.722 & 19.08 & $-$0.008 (0.002) & cons.\ $\kappa=1.5$ & 0.936 & 22.79 & 0.208 & 1.05\\
 & 1 & 1{,}468 & $(0.05,0.025)$ & 0.994 & 25.19 & 0.772 & 18.53 & +0.291 (0.002) & cons.\ $\kappa=2$ & 0.981 & 22.89 & 0.173 & 1.02\\
 & 2 & 2{,}936 & $(0.05,0.05)$ & 0.999 & 25.20 & 0.804 & 18.14 & +0.318 (0.001) & cons.\ $\kappa=2$ & 0.988 & 22.05 & 0.143 & 0.99\\
 & 4 & 5{,}872 & $(0.05,0.05)$ & 1.000 & 25.21 & 0.824 & 17.93 & +0.336 (0.001) & cons.\ $\kappa=2$ & 0.989 & 21.67 & 0.122 & 0.98\\
\bottomrule
\end{tabular}
\end{table}

\FloatBarrier
\paragraph{Paired bootstrap for Tables~\ref{tab:dev} and~\ref{tab:app-frontier}.}
For each population and $n$, we drew 2,000 bootstrap samples of 10,000 replays with replacement. Each replay kept its calibration draw and all five nested development sets together across the information rule ($\kappa=1$) and the 64 margin rules. The six population--budget combinations were resampled independently.

In each resample we averaged the exact powers of the selected policies, assigning zero when no policy qualified. We estimated each rule's cost by averaging population costs over its certified picks on the simulated calibration draws. We recomputed $c_0$, excluded margin rules with no certified picks, selected the best feasible single rule and reoptimized the randomized choice. Every resample had a feasible rule. This reoptimization captures a source of variation that the paired standard errors in Tables~\ref{tab:app-e11} and~\ref{tab:app-e13} omit. A different rule can become optimal when the estimated costs change.

\noindent For setting $k$, let $\widehat\Delta_k$ denote the gap in percentage points and $s_k$ its bootstrap standard deviation. The pointwise 95\% interval uses the 2.5th and 97.5th percentiles of the resampled gaps $\widehat\Delta_k^{*(b)}$. For each benchmark separately, we computed approximate simultaneous 95\% intervals over all 30 settings using
\[
 \widehat\Delta_k \ \pm\ q\,s_k,\qquad
 q=\operatorname{quantile}_{0.95}\!\left(
 \left\{\max_{1\le j\le30}
 \frac{\bigl|\widehat\Delta_j^{*(b)}-\widehat\Delta_j\bigr|}{s_j}
 \right\}_{b=1}^{2{,}000}\right).
\]
The critical values were 5.07 for the best single rule and 3.22 for randomized margins. The intervals quantify Monte Carlo uncertainty for fixed populations and candidates. A small shift in the cap can change the best single rule abruptly, making the approximation sensitive near a cost boundary. On P40k at $n=S=734$, the gain over the best single rule was 16.28 points with a simultaneous interval of $[-14.11,46.67]$.

\begin{table}[!htbp]
\caption{Certification gains over margin rules in percentage points, with pointwise and simultaneous 95\% paired bootstrap intervals. Positive gaps favor the information rule. We imposed the same cost cap on both benchmarks and adjusted for 30 comparisons separately for each.}
\label{tab:app-frontier}

\centering\small
\setlength{\tabcolsep}{0pt}
\begin{tabular*}{\linewidth}{@{\extracolsep{\fill}}lrrrrrrrr@{}}
\toprule
 & & & \multicolumn{3}{c}{Best single margin rule} & \multicolumn{3}{c}{Best randomized choice}\\
\cmidrule(lr){4-6}\cmidrule(lr){7-9}
Data & $n$ & $S/n$ & Gap & Pointwise & Simultaneous & Gap & Pointwise & Simultaneous\\
\midrule
P899 & 367 & $1/4$ & $+0.09$ & $[-0.38, 0.56]$ & $[-1.13, 1.32]$ & $-0.43$ & $[-0.85, -0.01]$ & $[-1.11, 0.25]$\\
 &  & $1/2$ & $+0.51$ & $[-0.003, 1.07]$ & $[-0.86, 1.89]$ & $+0.51$ & $[-0.003, 1.07]$ & $[-0.36, 1.38]$\\
 &  & 1 & $+1.37$ & $[0.91, 1.80]$ & $[0.23, 2.51]$ & $+1.37$ & $[0.91, 1.80]$ & $[0.65, 2.10]$\\
 &  & 2 & $+3.35$ & $[2.96, 3.73]$ & $[2.35, 4.35]$ & $+3.35$ & $[2.96, 3.73]$ & $[2.71, 3.98]$\\
 &  & 4 & $+5.48$ & $[5.19, 5.77]$ & $[4.74, 6.22]$ & $+5.38$ & $[5.12, 5.61]$ & $[4.97, 5.78]$\\
\addlinespace[3pt]
 & 734 & $1/4$ & $-4.05$ & $[-4.44, -2.69]$ & $[-6.66, -1.45]$ & $-4.11$ & $[-4.55, -3.59]$ & $[-4.90, -3.32]$\\
 &  & $1/2$ & $-1.17$ & $[-1.67, -0.67]$ & $[-2.46, 0.12]$ & $-3.00$ & $[-3.53, -2.47]$ & $[-3.89, -2.12]$\\
 &  & 1 & $-1.14$ & $[-1.61, -0.68]$ & $[-2.35, 0.07]$ & $-2.24$ & $[-2.75, -1.72]$ & $[-3.07, -1.41]$\\
 &  & 2 & $+5.32$ & $[0.16, 5.53]$ & $[0.12, 10.52]$ & $+0.23$ & $[-0.21, 0.60]$ & $[-0.42, 0.88]$\\
 &  & 4 & $+5.58$ & $[5.41, 5.74]$ & $[5.13, 6.02]$ & $+1.57$ & $[1.41, 1.73]$ & $[1.30, 1.83]$\\
\addlinespace[3pt]
 & 1{,}468 & $1/4$ & $-7.14$ & $[-7.55, 5.01]$ & $[-22.03, 7.75]$ & $-7.37$ & $[-7.88, -6.76]$ & $[-8.28, -6.47]$\\
 &  & $1/2$ & $+6.21$ & $[5.93, 6.49]$ & $[5.48, 6.94]$ & $-1.95$ & $[-2.68, -1.29]$ & $[-3.07, -0.83]$\\
 &  & 1 & $+6.89$ & $[6.63, 7.16]$ & $[6.19, 7.59]$ & $+0.89$ & $[0.59, 1.17]$ & $[0.41, 1.36]$\\
 &  & 2 & $+7.41$ & $[7.16, 7.65]$ & $[6.76, 8.06]$ & $+1.02$ & $[0.81, 1.22]$ & $[0.68, 1.37]$\\
 &  & 4 & $+9.18$ & $[8.90, 9.47]$ & $[8.46, 9.91]$ & $+0.95$ & $[0.74, 1.16]$ & $[0.61, 1.30]$\\
\midrule
P40k & 367 & $1/4$ & $-2.47$ & $[-3.44, -1.69]$ & $[-4.75, -0.20]$ & $-3.01$ & $[-3.62, -2.18]$ & $[-4.18, -1.85]$\\
 &  & $1/2$ & $-1.09$ & $[-1.81, -0.44]$ & $[-2.90, 0.72]$ & $-2.72$ & $[-3.24, -2.19]$ & $[-3.59, -1.85]$\\
 &  & 1 & $+4.41$ & $[3.74, 5.06]$ & $[2.70, 6.11]$ & $-1.88$ & $[-2.27, -1.49]$ & $[-2.52, -1.23]$\\
 &  & 2 & $+11.11$ & $[10.60, 11.56]$ & $[9.86, 12.37]$ & $-0.02$ & $[-0.29, 0.24]$ & $[-0.46, 0.42]$\\
 &  & 4 & $+15.08$ & $[14.79, 15.37]$ & $[14.32, 15.83]$ & $+1.38$ & $[1.20, 1.56]$ & $[1.09, 1.67]$\\
\addlinespace[3pt]
 & 734 & $1/4$ & $+1.86$ & $[1.26, 2.43]$ & $[0.37, 3.36]$ & $-0.11$ & $[-0.64, 0.34]$ & $[-0.90, 0.68]$\\
 &  & $1/2$ & $+8.84$ & $[8.02, 9.61]$ & $[5.36, 12.32]$ & $+0.76$ & $[0.28, 1.20]$ & $[-0.02, 1.54]$\\
 &  & 1 & $+16.28$ & $[3.40, 16.43]$ & $[-14.11, 46.67]$ & $+2.07$ & $[1.75, 2.41]$ & $[1.52, 2.62]$\\
 &  & 2 & $+18.32$ & $[18.09, 18.55]$ & $[17.72, 18.91]$ & $+3.32$ & $[3.05, 3.56]$ & $[2.90, 3.74]$\\
 &  & 4 & $+20.18$ & $[19.98, 20.38]$ & $[19.65, 20.71]$ & $+3.68$ & $[3.46, 3.89]$ & $[3.33, 4.03]$\\
\addlinespace[3pt]
 & 1{,}468 & $1/4$ & $+0.11$ & $[-1.45, 0.42]$ & $[-2.19, 2.41]$ & $-1.28$ & $[-1.54, -1.04]$ & $[-1.70, -0.86]$\\
 &  & $1/2$ & $-0.79$ & $[-1.06, -0.11]$ & $[-4.29, 2.72]$ & $-1.11$ & $[-1.36, -0.87]$ & $[-1.51, -0.71]$\\
 &  & 1 & $+29.07$ & $[28.76, 29.36]$ & $[28.28, 29.86]$ & $+1.77$ & $[1.35, 2.11]$ & $[1.14, 2.39]$\\
 &  & 2 & $+31.85$ & $[31.62, 32.10]$ & $[31.23, 32.47]$ & $+2.80$ & $[2.53, 3.09]$ & $[2.34, 3.27]$\\
 &  & 4 & $+33.62$ & $[33.43, 33.83]$ & $[33.11, 34.14]$ & $+3.11$ & $[2.86, 3.35]$ & $[2.71, 3.51]$\\
\bottomrule
\end{tabular*}
\end{table}

Of the 30 simultaneous intervals for the single rule, 19 favor selection by information, 2 favor the margin rule and 9 include zero. For randomized margins the counts are 14, 10 and 6. At $S=2n$ the two intervals that include zero are for P899 at $n=734$ and P40k at $n=367$. Neither establishes equivalence. Adjustment changes the conclusion for P40k at $n=734$ and $S=n/2$. The gain over randomized margins is 0.76 points with a pointwise interval of $[0.28,1.20]$ and a simultaneous interval of $[-0.02,1.54]$.

The script \path{analysis/recompute_comparisons.py} reproduces the point estimates in Table~\ref{tab:app-frontier} from the E11 and E13 rule summaries and the policy panel of Figure~\ref{fig:range} from the T1 population summaries. The paired bootstrap results are in \path{analysis/paired_bootstrap.csv}.

\FloatBarrier
\subsection{Complete Episodes at a Fixed Budget}\label{app:fixed-budget}

The rates of Appendix~\ref{app:record} govern sequential tests. With a calibration set of fixed size $n$, a certifier can instead run the exact one-look test on outcomes (Lemma~\ref{lem:exact}), while a general exact counterpart for complete episodes remains open beyond the controlled model of Appendix~\ref{app:controlled-logs}. This experiment asks when complete episodes still pay at a fixed $n$.

On P40k and P1834 we sampled interior pair mixtures from Appendices~\ref{app:imagenet} and~\ref{app:exp-pilot} with $L/I_{\min}\le3{,}000$: 40 from each of seven bins of the gain $g=\bar I_{\min}/I_{\min}$, or all of a bin if it had fewer. That gave 276 mixtures on P40k, 36 of them with $g\ge2$, and 200 on P1834, where no mixture gains 1.5. Each mixture has its own budgets $n_{50}$ and $n_{80}$, the smallest $n$ at which the exact outcome test has power 0.5 and 0.8, and the fixed budgets 367, 734 and 1,468. With 2,000 runs on common draws, we estimated for each budget the probability of certifying by $n$ with three tests: the mixture of bets on outcomes (OUT-MIX), the mixture of 200 bets on complete episodes (EP-MIX, as in Table~\ref{tab:key}), and fixed growth-optimal bets on complete episodes (EP-ORACLE, a benchmark that knows the population). The exact outcome test's power was computed exactly. Four anchors used 4,000 runs. A synthetic family isolates the gain. Two rules have the same marginal law and are mixed half and half, and their joint law moves mass from agreeing to disagreeing profiles. This keeps $(R,C)$ and $I_{\min}$ fixed while $g$ grows from 1 to 3.3, at $(R,C)=(0.175,0.74)$, where coverage binds, and at $(0.20,0.80)$, where risk binds. A plug-in variant on complete episodes approximated the growth-optimal bet by the ratio of the first two moments; it over-bet away from the boundary, and we do not report it.

In 72 synthetic and 120 real boundary checks, the largest simulated certification rate was 4.8\% and the largest exact power was 4.9\%. With the original seeds, the code reproduced the archived sequential rates of CROS-Mix and of the IMG-A/B mixture exactly. On the common draws, the simulated exact test agreed with its exact power in all 2,532 cells (smallest binomial $p$, $1.7\times10^{-4}$). When the two synthetic rules always agree, complete episodes carry no more than outcomes, and EP-MIX and OUT-MIX certified at the same rates.

We first compare the two implementations of mixture betting at the same deadline. EP-MIX certified more often by $n_{80}$ than OUT-MIX in 99\% of the 476 mixtures, by a median that grows with $g$ from 1.5 to 41.7 points on P40k and from 1.7 to 16.2 on P1834 (Table~\ref{tab:app-fb-bins}). Against the exact outcome test they help only when $g$ is large. Of the 476 mixtures, EP-MIX was ahead of it in one, by 0.05 points (SE 0.9) at $n_{80}$, and in none at $n_{50}$, 367, 734 or 1,468, counting at the fixed budgets only the mixtures whose exact power lies in $[0.1,0.9]$. Its median shortfall at $n_{80}$ shrinks from 30.9 points at $g\approx1.03$ to 2.6 at $g\approx2.07$ on P40k, and on P1834 it stays between 23 and 34 points. Isotonic fits of the shortfall on $\log g$ never reach zero within the observed gains; weighted linear fits reach it at $g=2.07$ on P40k and 1.98 on P1834 at $n_{80}$. The largest-gain anchor, with $g=2.71$, is ahead at its $n_{80}=5{,}474$, by 83.8\% to 80.0\% (Table~\ref{tab:app-fb-anchors}). EP-ORACLE breaks even at $g\approx1.4$ on P40k.

\begin{table}[!htbp]
\caption{Anchor mixtures: probability (\%) of certifying by $n$, 4,000 runs (standard errors at most 0.8 points). The exact outcome test is computed exactly. CROS-Mix is on P1834, the others on P40k.}
\label{tab:app-fb-anchors}

\centering\small
\begin{tabular}{@{}lrlrrrrr@{}}
\toprule
Mixture & $g$ & Budget & $n$ & Exact, outcomes & OUT-MIX & EP-MIX & EP-ORACLE\\
\midrule
CROS-Mix & 1.045 & 367 & 367 & 86.0 & 50.4 & 55.3 & 74.0\\
 & & $n_{50}$ & 186 & 50.4 & 17.5 & 21.6 & 33.9\\
 & & $n_{80}$ & 320 & 80.2 & 42.1 & 47.4 & 67.4\\
\addlinespace
IMG-A/B, equal weights & 1.019 & 367 & 367 & 83.7 & 56.4 & 57.9 & 72.8\\
 & & $n_{50}$ & 170 & 50.1 & 24.2 & 25.3 & 28.2\\
 & & $n_{80}$ & 334 & 80.1 & 51.9 & 53.6 & 67.6\\
\addlinespace
Median predicted gain & 1.125 & 367 & 367 & 22.8 & 10.8 & 12.1 & 1.3\\
 & & $n_{50}$ & 1{,}066 & 50.0 & 22.6 & 25.4 & 31.0\\
 & & $n_{80}$ & 2{,}332 & 80.0 & 43.8 & 49.2 & 72.4\\
\addlinespace
Largest predicted gain & 2.713 & 367 & 367 & 3.7 & 0.8 & 1.7 & 0.0\\
 & & $n_{50}$ & 2{,}818 & 50.2 & 10.4 & 41.1 & 68.6\\
 & & $n_{80}$ & 5{,}474 & 80.0 & 29.1 & 83.8 & 94.2\\
\bottomrule
\end{tabular}
\end{table}

\begin{table}[!htbp]
\caption{Sampled mixtures by gain bin at $n_{80}$: median differences in the probability of certifying by $n_{80}$, in percentage points. The first two columns of differences are against the exact outcome test, whose power is about 80\%; the last compares the two records under the mixture of bets. Eligible counts are of mixtures with $L/I_{\min}\le3{,}000$.}
\label{tab:app-fb-bins}

\centering\small
\begin{tabular}{@{}llrrrrrr@{}}
\toprule
Population & Gain bin & Eligible & Sampled & Median $g$ & EP-MIX & EP-ORACLE & EP-MIX $-$ OUT-MIX\\
\midrule
P40k & $[1,1.05)$ & 7{,}037 & 40 & 1.031 & $-$30.9 & $-$12.5 & +1.5\\
 & $[1.05,1.1)$ & 6{,}837 & 40 & 1.069 & $-$30.3 & $-$10.9 & +4.1\\
 & $[1.1,1.2)$ & 9{,}068 & 40 & 1.147 & $-$25.9 & $-$7.1 & +8.5\\
 & $[1.2,1.3)$ & 4{,}852 & 40 & 1.241 & $-$22.4 & $-$4.3 & +13.2\\
 & $[1.3,1.5)$ & 2{,}901 & 40 & 1.356 & $-$17.8 & $-$0.4 & +18.7\\
 & $[1.5,2)$ & 690 & 40 & 1.601 & $-$14.2 & +4.4 & +28.3\\
 & $[2,\infty)$ & 36 & 36 & 2.067 & $-$2.6 & +10.6 & +41.7\\
\addlinespace
P1834 & $[1,1.05)$ & 55{,}794 & 40 & 1.024 & $-$33.5 & $-$12.8 & +1.7\\
 & $[1.05,1.1)$ & 45{,}627 & 40 & 1.071 & $-$31.7 & $-$11.3 & +4.2\\
 & $[1.1,1.2)$ & 34{,}198 & 40 & 1.120 & $-$26.4 & $-$8.4 & +7.2\\
 & $[1.2,1.3)$ & 5{,}633 & 40 & 1.235 & $-$26.1 & $-$5.4 & +12.6\\
 & $[1.3,1.5)$ & 1{,}110 & 40 & 1.338 & $-$23.3 & $-$3.0 & +16.2\\
\bottomrule
\end{tabular}
\end{table}

The synthetic family locates the break-even gain (Table~\ref{tab:app-fb-delta}, computed by \path{analysis/fixed_budget_delta.py} with 4,000 runs per point). At $\delta=0.05$, EP-MIX matches the exact outcome test at $n_{80}$ when $g$ is 1.81 to 1.99, in line with the experiment's 1.80 to 2.00, and EP-ORACLE does so at 1.34 to 1.43. A randomized horizon also certifies when the wealth at $n$ exceeds $U/\delta$, for an independent uniform $U$; it stays valid by the randomized Ville inequality \citep{ramdas2026randomized}. Against the exact test randomized to size exactly $\delta$, it lowers the thresholds to 1.66 to 1.82 and 1.26. The thresholds fall as $\delta$ shrinks, as the first-order theory predicts: at $\delta=10^{-3}$ they are 1.47 to 1.56 for EP-MIX and 1.20 for EP-ORACLE. No mixture on P1834 gains that much, and on P40k 2.3\% of the eligible mixtures gain 1.5 or more.

\begin{table}[!htbp]
\caption{Break-even gain $g^\ast$ on the synthetic family at the budget $n_{80}$ of the exact outcome test, for three levels $\delta$, with 95\% parametric bootstrap intervals (4,000 runs per point and gain). A randomized test also certifies when the wealth at $n$ exceeds $U/\delta$, and is compared with the exact test randomized to size $\delta$.}
\label{tab:app-fb-delta}

\centering\small
\setlength{\tabcolsep}{5pt}
\begin{tabular}{@{}llrcccc@{}}
\toprule
 & & & \multicolumn{2}{c}{EP-MIX} & \multicolumn{2}{c}{EP-ORACLE}\\
\cmidrule(lr){4-5}\cmidrule(lr){6-7}
Point $(R,C)$ & $\delta$ & $n_{80}$ & Standard & Randomized & Standard & Randomized\\
\midrule
$(0.175,0.74)$ & 0.05 & 792 & 1.99 [1.96, 2.02] & 1.82 [1.78, 1.86] & 1.43 [1.40, 1.47] & 1.26 [1.23, 1.29]\\
 & 0.01 & 1{,}278 & 1.70 [1.66, 1.73] & 1.61 [1.59, 1.63] & 1.29 [1.24, 1.33] & 1.19 [1.17, 1.21]\\
 & 0.001 & 1{,}973 & 1.56 [1.54, 1.58] & 1.50 [1.47, 1.52] & 1.20 [1.18, 1.23] & 1.14 [1.12, 1.15]\\
\addlinespace
$(0.20,0.80)$ & 0.05 & 567 & 1.81 [1.77, 1.86] & 1.66 [1.61, 1.71] & 1.34 [1.31, 1.37] & 1.26 [1.22, 1.28]\\
 & 0.01 & 907 & 1.61 [1.59, 1.65] & 1.55 [1.53, 1.57] & 1.26 [1.22, 1.33] & 1.19 [1.16, 1.21]\\
 & 0.001 & 1{,}389 & 1.47 [1.45, 1.49] & 1.42 [1.40, 1.44] & 1.20 [1.18, 1.22] & 1.16 [1.14, 1.18]\\
\bottomrule
\end{tabular}
\end{table}

EP-MIX averages bets and EP-ORACLE maximizes expected log-growth using the true law. Both monitor at $1/\delta$. For CROS-Mix at 367 cases the oracle raises power from 55.3\% to 74.0\%. The remaining gap to the 90.9\% upper bound cannot be attributed to monitoring alone. The objective changes, and the bound may be loose.

For each record and constraint, E15 computes the power against $P$ of the most powerful level-$\delta$ test of the reverse-KL projection $Q^*$ onto that constraint's null. The complete-episode model allows all joint outcomes. A valid certificate controls size against both projections by continuity from strict violations. Its power cannot exceed the smaller bound. The test optimizing one comparison may fail the other or violate size elsewhere in the null, so the bound need not be attainable.

Outcome bounds are exact. For complete episodes we used $10^6$ draws per law for the anchors and $2\times10^5$ for sampled mixtures. Standard errors, including threshold estimation, were at most 0.1 and 0.25 points, respectively. The projections reproduced the stored rates to relative error $10^{-12}$. Monte Carlo bounds matched Table~\ref{tab:controlled-one-look} within 0.0004 and the exact outcome bounds within three standard errors after one recheck with $10^7$ draws. In 2,400 cells the exact test stayed below its bound. Six EP-ORACLE estimates exceeded the estimated bound by at most 0.0005 percentage points, consistent with Monte Carlo error.

Under a normal approximation, the bounds $B_{\rm ep}$ and $B_{\rm out}$ at a common $n$ predict an information ratio $r=\{(z_\delta+\Phi^{-1}(B_{\rm ep}))/(z_\delta+\Phi^{-1}(B_{\rm out}))\}^2$. Here $z_\delta=\Phi^{-1}(1-\delta)$. In all 2,221 cells with $B_{\rm out}\ge0.1$ and $B_{\rm ep}\le0.999$, $r$ was within 4.5\% of $g$ and in 96\% within 2\% ($g=1.001$--$2.71$, $n=149$--$5{,}474$).

At $n_{80}$ the median gap between bounds rose with $g$ from 1.1 to 16.5 points on P40k and from 0.8 to 8.4 on P1834. The median shortfall of the exact outcome test was at most 2.2 points in each bin. Complete episodes can emulate that test by drawing one rule per case. Thus the estimated room for improvement is at most 4.9 points at $n=367$ for CROS-Mix and 3.2 points at $n=334$ for the equal-weight ImageNet mixture.

\begin{table}[!htbp]
\caption{One-look Neyman--Pearson bounds at $\delta=0.05$ (E15). Top rows show anchor powers and bounds (\%). Bottom rows give medians at $n_{80}$ by gain bin. The bound gap is $B_{\rm ep}-B_{\rm out}$ with 10th and 90th percentiles in brackets. Shortfalls subtract exact and oracle power from their respective bounds. Gaps and shortfalls are in percentage points. The last column gives the median relative error $r/g-1$ in percent.}
\label{tab:app-fb-np}
\centering\footnotesize
\renewcommand{\arraystretch}{0.97}
\setlength{\tabcolsep}{5.5pt}
\begin{tabular}{@{}llrrrrr@{}}
\toprule
Mixture & Budget & $n$ & Exact, outcomes & Bound, outcomes & Bound, complete & EP-ORACLE\\
\midrule
CROS-Mix & 367 & 367 & 86.0 & 89.7 & 90.9 & 74.0\\
 & $n_{50}$ & 186 & 50.4 & 65.8 & 67.4 & 33.9\\
 & $n_{80}$ & 320 & 80.2 & 85.7 & 86.9 & 67.4\\
\addlinespace
IMG-A/B, equal weights & 367 & 367 & 83.7 & 85.7 & 86.3 & 72.8\\
 & $n_{50}$ & 170 & 50.1 & 56.7 & 57.3 & 28.2\\
 & $n_{80}$ & 334 & 80.1 & 82.6 & 83.3 & 67.6\\
\addlinespace
Median predicted gain & 367 & 367 & 22.8 & 25.3 & 27.2 & 1.3\\
 & $n_{50}$ & 1{,}066 & 50.0 & 52.0 & 56.2 & 31.0\\
 & $n_{80}$ & 2{,}332 & 80.0 & 81.0 & 84.9 & 72.4\\
\addlinespace
Largest predicted gain & 367 & 367 & 3.7 & 15.8 & 27.9 & 0.0\\
 & $n_{50}$ & 2{,}818 & 50.2 & 56.2 & 91.1 & 68.6\\
 & $n_{80}$ & 5{,}474 & 80.0 & 80.7 & 99.4 & 94.2\\
\bottomrule
\end{tabular}

\vskip 5pt
\begin{tabular}{@{}llrrrrrr@{}}
\toprule
Population & Gain bin & Sampled & Median $g$ & Bound gap & \multicolumn{2}{c}{Shortfall} & $r/g-1$\\
\cmidrule(lr){6-7}
 & & & & & Exact test & EP-ORACLE & (\%)\\
\midrule
P40k & $[1,1.05)$ & 40 & 1.031 & 1.1 [0.4, 1.4] & 2.2 & 15.2 & +0.09\\
 & $[1.05,1.1)$ & 40 & 1.069 & 2.2 [1.6, 3.0] & 1.5 & 14.6 & +0.14\\
 & $[1.1,1.2)$ & 40 & 1.147 & 4.4 [3.6, 5.6] & 1.6 & 13.7 & +0.44\\
 & $[1.2,1.3)$ & 40 & 1.241 & 6.6 [5.6, 7.4] & 1.6 & 12.7 & +0.66\\
 & $[1.3,1.5)$ & 40 & 1.356 & 8.9 [7.4, 10.6] & 1.7 & 11.4 & +0.85\\
 & $[1.5,2)$ & 40 & 1.601 & 12.7 [10.8, 15.0] & 1.5 & 9.8 & +0.85\\
 & $[2,\infty)$ & 36 & 2.067 & 16.5 [15.3, 17.8] & 1.0 & 7.3 & +1.41\\
\addlinespace
P1834 & $[1,1.05)$ & 40 & 1.024 & 0.8 [0.4, 1.3] & 1.8 & 15.2 & +0.02\\
 & $[1.05,1.1)$ & 40 & 1.071 & 2.2 [1.7, 2.9] & 1.9 & 15.2 & +0.03\\
 & $[1.1,1.2)$ & 40 & 1.120 & 3.7 [3.3, 5.3] & 1.9 & 13.8 & +0.46\\
 & $[1.2,1.3)$ & 40 & 1.235 & 6.3 [5.4, 7.9] & 1.3 & 12.8 & +0.30\\
 & $[1.3,1.5)$ & 40 & 1.338 & 8.4 [7.4, 9.2] & 1.9 & 13.7 & +0.44\\
\bottomrule
\end{tabular}
\par\smallskip
{\footnotesize Outputs are in \path{figures/E14_*}, \path{figures/E15_*} and \path{analysis/fixed_budget_delta_gstar.csv}.\par}
\end{table}

\end{document}